\documentclass{article}
\usepackage{iclr2027_conference,times}
\iclrfinalcopy   

\usepackage{amsmath,amsfonts,bm}

\def\eqref#1{equation~\ref{#1}}

\def\1{\bm{1}}

\DeclareMathAlphabet{\mathsfit}{\encodingdefault}{\sfdefault}{m}{sl}
\SetMathAlphabet{\mathsfit}{bold}{\encodingdefault}{\sfdefault}{bx}{n}

\usepackage{microtype}
\usepackage{graphicx}
\usepackage{amsmath,amssymb}
\usepackage{booktabs}
\usepackage{multirow}
\usepackage{tabularx}
\usepackage{enumitem}
\usepackage{subcaption}
\usepackage{xcolor}
\usepackage{colortbl}
\usepackage{algorithm}
\usepackage{algpseudocode}
\usepackage{tikz}
\usetikzlibrary{arrows.meta, shapes.geometric, fit, backgrounds, calc, positioning}
\usepackage{pgfplots}
\pgfplotsset{compat=1.16}
\usepgfplotslibrary{groupplots}
\usepackage{hyperref}
\hypersetup{hidelinks}
\usepackage{cleveref}
\usepackage{pifont}
\usepackage[normalem]{ulem}   
\newcommand{\finding}[1]{\ding{\the\numexpr181+#1\relax}\,}
\newcommand{\key}[1]{\uline{#1}}

\definecolor{gapopen}{HTML}{2A78D6}
\definecolor{gapmech}{HTML}{EB6834}
\definecolor{gapdead}{HTML}{E34948}
\definecolor{survAmber}{HTML}{B07D10}
\definecolor{armNeutral}{HTML}{8A8F98}   
\definecolor{armOurs}{HTML}{B03030}      
\definecolor{winbg}{HTML}{A9D5AB}
\definecolor{winbg2}{HTML}{E4F2E4}
\definecolor{losebg}{HTML}{F2CFC4}   
\definecolor{tiebg}{HTML}{F5C85A}    

\newcommand{\method}{\textsc{Surveyor}}

\title{\method{}: Training-Free Decomposition for Long-Range Latent World-Model Planning}
\author{%
\makebox[\linewidth][c]{%
\textbf{%
Hasaan Ahmad$^{1,2}$\thanks{Correspondence: \texttt{hasaan2.ahmad@live.uwe.ac.uk}.}
\quad Gaojie Jin$^{2}$
\quad Zeyu Fu$^{2}$
\quad Si-Yuan Lu$^{3}$%
}%
}\\
\makebox[\linewidth][c]{%
\textbf{%
Lu Yin$^{4}$
\quad Lu Liu$^{2}$
\quad Tianjin Huang$^{2}$ \thanks{Correspondence: \texttt{t.huang2@exeter.ac.uk}}
}%
}\\[4pt]
\normalfont\normalsize
\makebox[\linewidth][c]{%
$^{1}$University of the West of England, Bristol
\quad
$^{2}$University of Exeter%
}\\
\makebox[\linewidth][c]{%
$^{3}$Nanjing University of Posts and Telecommunications
\quad
$^{4}$University of Surrey%
}%
}

\begin{document}
\maketitle
\lhead{Preprint.}   

\begin{abstract}
Latent world-model planners succeed at short goal distances but fail at long ones, and
hierarchical variants repair this failure by decomposing a distant goal into a sequence
of latent subgoals. However, existing hierarchical planners make two decisions by fixed
schedule rather than by evidence: they regenerate the subgoal sequence at every
replanning step, even when the previous draft remains consistent with execution, and
they decompose every goal, even when the executor could reach it directly. We introduce
\method{}, a training-free, plug-and-play decomposition layer that sits between an
executor and a frozen world model and makes both decisions from the world model's own
latents and predictions. A \emph{drafter} proposes latent subgoals a fixed number of
steps ahead; an \emph{accept rule} reuses the remaining draft while the achieved latent
state agrees with the subgoal just pursued; and an \emph{arbiter} bypasses or retires
drafting once the goal is predicted to be within the executor's reach. Both decisions
use a tolerance calibrated offline from observation pairs that the benchmark's
success criterion treats as equivalent. Extensive experiments over five executors,
spanning sampling-based, gradient-based and amortized planners, and four environments
show that \method{} raises success at the longest PushT goal distance from below $10\%$ to above $92\%$
for every search-based executor while issuing up to two fifths fewer drafter calls than
every-step drafting, and improves both the average and the worst-case success of all
five executors over the seventeen combinations of environment and goal distance.
Code is available at \url{https://github.com/ssrhaso/surveyor} 
\end{abstract}

\section{Introduction}
\label{sec:intro}

World models let agents anticipate the consequences of their actions and improve behavior
through imagined interaction \citep{ha2018worldmodels,hafner2023mastering,hansen2024tdmpc2}.
Latent world models make this tractable by planning in a learned representation space: a frozen encoder maps observations to latents, a dynamics model
predicts how they evolve, and a controller optimizes actions against imagined futures
\citep{lewm,dinowm,pldm}. Hierarchical variants extend this paradigm to long-horizon tasks by decomposing a distant
goal into a sequence of latent subgoals within the horizon of a short-horizon controller
\citep{ffjepa,janner2022diffuser}.

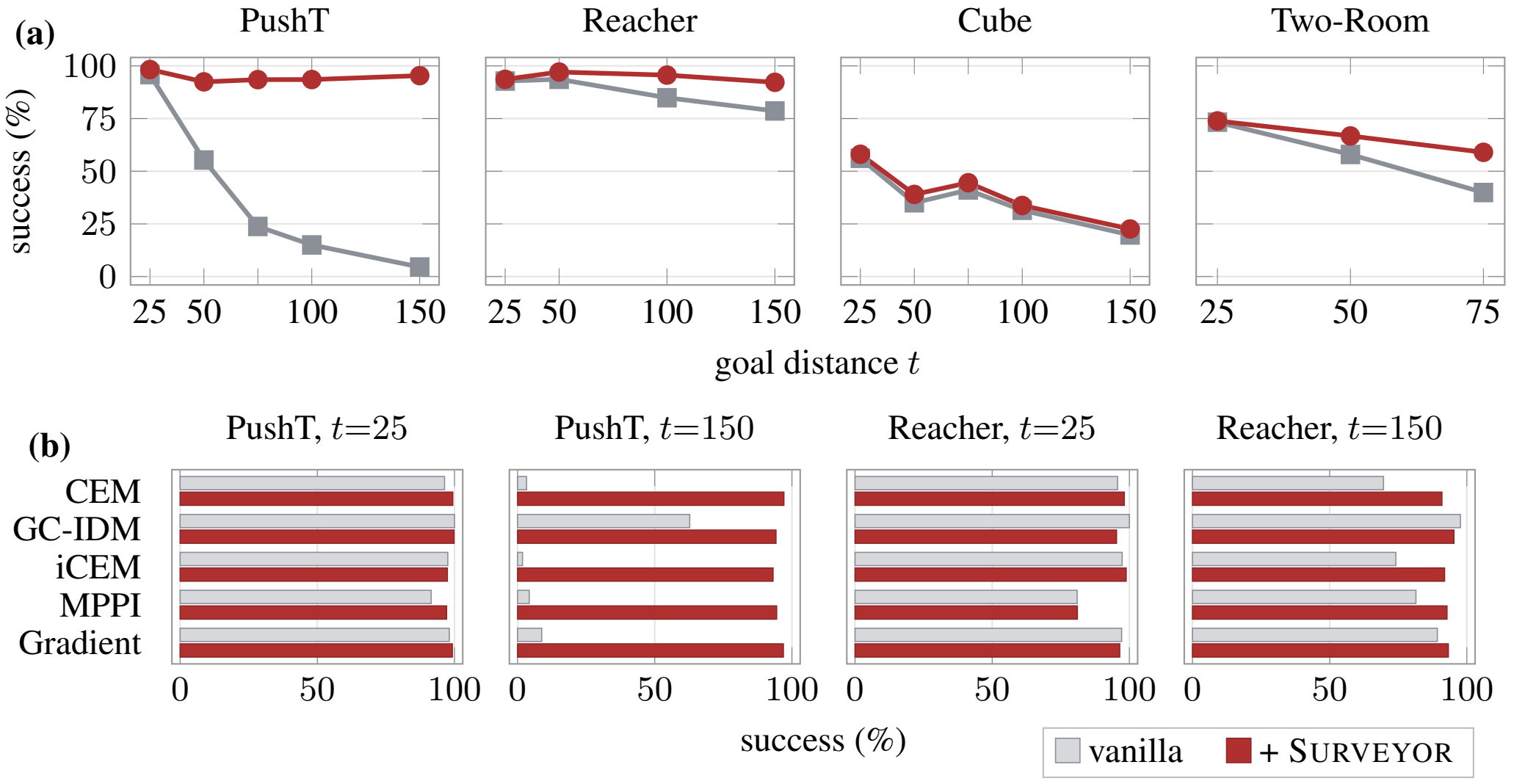
\begin{figure}[t]
\centering
\begin{tikzpicture}
\begin{groupplot}[
  group style={group size=4 by 1, horizontal sep=0.42cm, ylabels at=edge left, yticklabels at=edge left},
  scale only axis, width=2.78cm, height=2.05cm,
  ymin=0, ymax=100, enlarge y limits={upper, abs=4}, ytick={0,25,50,75,100},
  ylabel={success (\%)}, axis line style={black!40}, ymajorgrids, grid style={black!10},
  tick label style={font=\footnotesize}, label style={font=\small}, title style={font=\small, yshift=-3pt},
  every axis plot/.append style={very thick, mark size=1.9pt},
]
\nextgroupplot[title={PushT}, xmin=25, xmax=150, enlarge x limits={abs=9}, xtick={25,50,75,100,150}, xticklabels={25,50,{},100,150}]
\addplot[armNeutral, solid, mark=square*] coordinates {(25,95.88) (50,55.32) (75,23.78) (100,15.02) (150,4.53)};
\addplot[armOurs, solid, mark=*] coordinates {(25,98.28) (50,92.43) (75,93.48) (100,93.52) (150,95.38)};
\nextgroupplot[title={Reacher}, xmin=25, xmax=150, enlarge x limits={abs=9}, xtick={25,50,100,150}, xticklabels={25,50,100,150}, xlabel={goal distance $t$}, xlabel style={xshift=1.6cm}]
\addplot[armNeutral, solid, mark=square*] coordinates {(25,92.80) (50,93.65) (100,84.89) (150,78.62)};
\addplot[armOurs, solid, mark=*] coordinates {(25,93.63) (50,97.09) (100,95.63) (150,92.21)};
\nextgroupplot[title={Cube}, xmin=25, xmax=150, enlarge x limits={abs=9}, xtick={25,50,75,100,150}, xticklabels={25,50,{},100,150}]
\addplot[armNeutral, solid, mark=square*] coordinates {(25,56.15) (50,35.03) (75,41.09) (100,31.47) (150,19.75)};
\addplot[armOurs, solid, mark=*] coordinates {(25,58.06) (50,38.99) (75,44.54) (100,33.74) (150,22.58)};
\nextgroupplot[title={Two-Room}, xmin=25, xmax=75, enlarge x limits={abs=4}, xtick={25,50,75}, xticklabels={25,50,75}]
\addplot[armNeutral, solid, mark=square*] coordinates {(25,73.29) (50,57.96) (75,39.89)};
\addplot[armOurs, solid, mark=*] coordinates {(25,73.88) (50,66.75) (75,58.98)};
\end{groupplot}
\node[anchor=south west, inner sep=0pt, font=\small\bfseries] at ($(group c1r1.north west)+(-1.05cm,0.06cm)$) {(a)};
\end{tikzpicture}
\par\vspace{1pt}
\begin{tikzpicture}
\begin{groupplot}[
  group style={group size=4 by 1, horizontal sep=0.42cm, yticklabels at=edge left},
  scale only axis, width=2.62cm, height=1.75cm,
  symbolic y coords={CEM,GC-IDM,iCEM,MPPI,Gradient}, ytick=data, y dir=reverse, enlarge y limits=0.14,
  axis line style={black!40}, xmajorgrids, grid style={black!10}, ytick style={draw=none},
  tick label style={font=\footnotesize}, label style={font=\small}, title style={font=\small, yshift=-3pt},
  xbar=0.6pt, /pgf/bar width=3.4pt, xmin=0, xmax=100, enlarge x limits={upper, abs=3}, xtick={0,50,100},
  legend columns=2, legend style={draw=black!25, font=\footnotesize, inner ysep=1.5pt, nodes={inner ysep=1pt},
                /tikz/every even column/.append style={column sep=0.9em}},
  reverse legend, legend image code/.code={\draw[#1] (0cm,-0.09cm) rectangle (0.22cm,0.13cm);},
]
\nextgroupplot[title={PushT, $t{=}25$}, legend to name=leg:two-ends]
\addplot[fill=armOurs, draw=armOurs!80!black, line width=0.3pt] coordinates {(99.37,CEM) (99.85,GC-IDM) (97.41,iCEM) (97.12,MPPI) (99.22,Gradient)};
\addlegendentry{+ \method{}}
\addplot[fill=armNeutral!35, draw=armNeutral, line width=0.3pt] coordinates {(96.38,CEM) (100.00,GC-IDM) (97.56,iCEM) (91.50,MPPI) (98.10,Gradient)};
\addlegendentry{vanilla}
\nextgroupplot[title={PushT, $t{=}150$}, xlabel={success (\%)}, xlabel style={xshift=1.52cm}]
\addplot[fill=armOurs, draw=armOurs!80!black, line width=0.3pt] coordinates {(97.07,CEM) (94.19,GC-IDM) (93.12,iCEM) (94.43,MPPI) (96.88,Gradient)};
\addplot[fill=armNeutral!35, draw=armNeutral, line width=0.3pt] coordinates {(3.27,CEM) (62.74,GC-IDM) (1.80,iCEM) (4.25,MPPI) (8.79,Gradient)};
\nextgroupplot[title={Reacher, $t{=}25$}]
\addplot[fill=armOurs, draw=armOurs!80!black, line width=0.3pt] coordinates {(98.15,CEM) (95.31,GC-IDM) (98.83,iCEM) (81.05,MPPI) (96.48,Gradient)};
\addplot[fill=armNeutral!35, draw=armNeutral, line width=0.3pt] coordinates {(95.70,CEM) (100.00,GC-IDM) (97.37,iCEM) (80.96,MPPI) (97.17,Gradient)};
\nextgroupplot[title={Reacher, $t{=}150$}]
\addplot[fill=armOurs, draw=armOurs!80!black, line width=0.3pt] coordinates {(90.92,CEM) (95.31,GC-IDM) (91.89,iCEM) (92.77,MPPI) (93.26,Gradient)};
\addplot[fill=armNeutral!35, draw=armNeutral, line width=0.3pt] coordinates {(69.63,CEM) (97.66,GC-IDM) (74.12,iCEM) (81.45,MPPI) (89.26,Gradient)};
\end{groupplot}
\node[anchor=east, inner sep=0pt] at ($(group c4r1.south east)+(0,-0.80cm)$) {\ref{leg:two-ends}};
\node[anchor=south west, inner sep=0pt, font=\small\bfseries] at ($(group c1r1.north west)+(-1.3cm,0.06cm)$) {(b)};
\end{tikzpicture}
\caption{\textbf{Success against goal distance, and at the two ends of the range.} \textbf{(a)} Mean success of the four search executors: on PushT and Reacher \method{} holds its success as the goal recedes while the vanilla executors fall; on Cube the gain is small, and on Two-Room it matches the vanilla executors at $t{=}25$ and gains beyond. \textbf{(b)} Every executor at the two ends of PushT and Reacher. Means over eight repeated runs; \Cref{app:full} gives every value.}
\label{fig:env-distance}
\end{figure}

The controller that consumes those subgoals, which we call the \emph{executor}, is the part of the stack whose success
degrades with goal distance: as \Cref{fig:env-distance} shows, a sampling or gradient-based search over the world model solves nearly
every PushT episode whose goal lies $25$ steps away and almost none whose goal lies $150$ steps away, and an amortized
goal-conditioned policy degrades more gracefully along the same axis. Decomposition repairs this failure, but it raises
two questions that existing hierarchical planners answer by fixed schedules rather than by evidence. First, a subgoal
sequence regenerated at every replanning step costs one generative call per step, whether or not the previous draft
still describes what the executor is doing \citep{ffjepa,janner2022diffuser,chen2024hierarchical}. Second, an executor
that can already reach the goal gains nothing from subgoals, and at short goal distances subgoals can lower its success. An
adaptive planner should therefore decide when an existing draft can be reused and when decomposition is needed at all.

We propose to make both decisions from the world model's own latents and predictions. At each replanning boundary
the planner can compare the latent of the observation it reached with the waypoint it pursued: agreement motivates
reuse of the remaining draft, deviation motivates re-drafting from the achieved state. At the same boundary a flat plan
toward the goal yields a predicted terminal latent whose discrepancy from the goal estimates whether decomposition is
still required. Both discrepancies are read against a tolerance calibrated offline from observation pairs that the
benchmark's success criterion treats as equivalent.

\begin{figure}[t]
\centering
\definecolor{echInk}{HTML}{2B2D33}
\definecolor{echEnc}{HTML}{3F6FB0}   
\definecolor{echDec}{HTML}{C06A5B}   
\definecolor{echVQ}{HTML}{D9A441}    
\definecolor{echHead}{HTML}{4C907E}  
\definecolor{echLat}{HTML}{8A8F98}   
\begin{tikzpicture}[
  font=\footnotesize,
  >={Latex[length=2mm]},
  flow/.style ={->, echInk!75, line width=0.7pt},
  aflow/.style={->, echHead!85!black, line width=0.9pt},
  rflow/.style={->, echDec!85!black, line width=0.9pt},
  dflow/.style={->, echVQ!75!black, line width=0.7pt, dashed},
  frozen/.style={rounded corners=2pt, draw=echEnc, line width=0.9pt, fill=echEnc!12,
                 text=echEnc!72!black, minimum width=11mm, minimum height=5.5mm},
  trapenc/.style={trapezium, trapezium stretches=true, trapezium angle=68,
                 minimum width=10.5mm, minimum height=5.5mm, draw=echEnc, line width=0.9pt,
                 fill=echEnc!12, text=echEnc!72!black, inner sep=1pt},
  drafter/.style={rounded corners=2pt, draw=echLat!85!black, line width=0.9pt, fill=echLat!14,
                 text=echInk!80, minimum width=12mm, minimum height=5.5mm},
  accept/.style={diamond, aspect=2.3, draw=echVQ!85!black, line width=1.0pt, fill=echVQ!18,
                 text=echVQ!40!black, inner sep=1.2pt},
  arbiter/.style={rounded corners=3pt, draw=echVQ!85!black, densely dashed, line width=0.9pt,
                 fill=echVQ!10, text=echVQ!42!black, minimum height=5mm, inner sep=2.5pt},
  lat/.style  ={circle, draw=echLat, line width=0.8pt, fill=echLat!12, text=echInk,
                 minimum size=6mm, inner sep=0pt},
  latp/.style ={circle, draw=echLat!70, densely dashed, fill=echLat!6,
                 minimum size=3.6mm, inner sep=0pt},
  act/.style  ={rounded corners=1.5pt, draw=echVQ!80!black, line width=0.7pt, fill=echVQ!14,
                 text=echVQ!42!black, minimum size=5mm, inner sep=1pt},
  obox/.style ={draw=echInk!45, line width=0.5pt, fill=echLat!6, minimum size=7mm,
                 inner sep=0pt, text=echInk!70},
  envb/.style ={rounded corners=2pt, draw=echInk!40, line width=0.8pt, fill=echInk!5,
                 text=echInk!70, minimum width=42mm, minimum height=5.5mm},
  probe/.style={diamond, aspect=1.6, draw=echVQ!85!black, densely dashed, line width=0.8pt,
                 fill=echVQ!8, inner sep=1.0pt, text=echVQ!42!black},
  panel/.style={rounded corners=3pt, draw=echInk!22, line width=0.8pt},
  plbl/.style ={font=\small\bfseries, text=echInk!80, anchor=north west},
  lgd/.style  ={text=echInk!62, anchor=west},
]

\begin{scope}[local bounding box=panelA, shift={(0,-0.30)}]
  \node[envb] (env) at (0,0.28) {environment};
  \node[obox] (obs) at (-1.75,1.35) {$o_t$};
  \node[trapenc] (enc) at (-1.75,2.50) {Enc};
  \node[lat]     (z)   at (-1.75,3.65) {$z_t$};
  \node[accept] (v) at (0,4.95) {$\mathrm{rel}(z,w)\!\le\!\tau$};
  \node[drafter] (G) at (0,7.50) {$G(z;k)$};
  \draw[rounded corners=2pt, draw=echLat!70, densely dashed, line width=0.6pt]
        (-0.78,6.03) rectangle (0.78,6.63);
  \node[latp] (b1) at (-0.44,6.33) {};
  \node[latp] (b2) at ( 0.00,6.33) {};
  \node[latp] (b3) at ( 0.44,6.33) {};
  \node[text=echInk!60] at (-1.12,6.33) {$B$};
  \node[lat]    (w)   at (1.8,3.65) {$w$};
  \node[frozen] (cem) at (1.8,2.50) {executor};
  \node[act]    (a)   at (1.8,1.35) {$a_t$};
  \node[arbiter, align=center] (cs) at (3.35,2.50) {arbiter\\$c^{*}\!\le\!\tau$};
  \draw[flow] (-1.75,0.555) -- (obs);
  \draw[flow] (obs) -- (enc);
  \draw[flow] (enc) -- (z);
  \draw[flow] (z) -- (v.south west);
  \draw[aflow] (v.north) -- (0,6.03);
  \draw[->, echVQ!75!black, line width=0.9pt] (v.west) .. controls +(-0.75,0.50) and +(-0.75,-0.35) .. (G.west);
  \draw[flow] (G) -- (0,6.63);
  \draw[flow] (0.78,6.33) .. controls +(1.0,0.0) and +(0.0,1.2) .. (w.north);
  \draw[flow] (w) -- (cem);
  \draw[flow] (cem) -- (a);
  \draw[flow] (a) -- (1.8,0.555);
  \draw[dflow] (cs) -- (cem);
  \path (0,8.65);  
\end{scope}

\begin{scope}[local bounding box=panelB, shift={(4.80,6.85)}]
  \draw[->, echInk!55, line width=0.6pt] (-0.15,0) -- (5.50,0);
  \node[text=echInk!55] at (2.6,-0.50) {replanning boundaries};
  \foreach \xa/\xb in {0.02/2.38, 2.72/5.08}{
    \draw[rounded corners=2pt, draw=echVQ!80!black, densely dashed, line width=0.6pt]
      (\xa,0.40) rectangle (\xb,0.90);}
  \foreach \x in {0.3,1.2,2.1,3.0,3.9,4.8}{
    \node[latp] at (\x,0.65) {};}
  \foreach \x in {1.2, 2.1, 3.9, 4.8}{
    \draw[-{Latex[length=1.4mm]}, echHead!85!black, line width=0.7pt] (\x,0.48) -- (\x,0.14);}
  \foreach \x in {0.3, 3.0}{
    \draw[-{Latex[length=1.4mm]}, echVQ!75!black, line width=0.8pt] (\x,0.14) -- (\x,0.48);}
  \foreach \x in {0.3, 3.0}{
    \fill[echVQ!75] (\x,0) circle (2.4pt);
    \draw[echVQ!42!black, line width=0.7pt] (\x,0) circle (2.4pt);}
  \foreach \x in {1.2, 2.1, 3.9, 4.8}{
    \fill[white] (\x,0) circle (2.4pt);
    \draw[echHead!85!black, line width=0.9pt] (\x,0) circle (2.4pt);}
  \draw[echHead!85!black, line width=0.9pt] (0.30,-1.00) circle (2.0pt);
  \node[lgd] at (0.48,-1.00) {waypoint reused};
  \fill[echVQ!75] (2.95,-1.00) circle (2.0pt);
  \draw[echVQ!42!black, line width=0.6pt] (2.95,-1.00) circle (2.0pt);
  \node[lgd] at (3.13,-1.00) {drafter call};
\end{scope}

\begin{scope}[local bounding box=panelC, shift={(4.80,3.70)}]
  \draw[->, echInk!55, line width=0.6pt] (-0.15,0) -- (5.50,0);
  \node[probe] (g1) at (0.3,0.72) {$c^{*}$};
  \node[probe] (g2) at (3.0,0.72) {$c^{*}$};
  \draw[-{Latex[length=1.4mm]}, echEnc!75, line width=0.7pt]
    (g1.south west) .. controls +(-0.45,-0.35) and +(-0.55,0.00) .. (0.10,-0.50) -- (1.75,-0.50);
  \node[text=echEnc!72!black, anchor=west] at (1.95,-0.50) {route: executor alone};
  \draw[echVQ!85!black, densely dashed, line width=0.7pt] (g2.south) -- (3.0,0.16);
  \foreach \x in {3.9, 4.8}{
    \draw[-{Latex[length=1.4mm]}, echEnc!75, line width=0.7pt] (\x,0.46) -- (\x,0.14);}
  \node[text=echEnc!72!black] at (4.35,0.74) {$z_{\mathrm{goal}}$};
  \fill[echVQ!75] (0.3,0) circle (2.4pt);
  \draw[echVQ!42!black, line width=0.7pt] (0.3,0) circle (2.4pt);
  \foreach \x in {1.2, 2.1}{
    \fill[white] (\x,0) circle (2.4pt);
    \draw[echHead!85!black, line width=0.9pt] (\x,0) circle (2.4pt);}
  \draw[echVQ!42!black, densely dashed, line width=0.9pt] (3.0,0) circle (2.4pt);
  \foreach \x in {3.9, 4.8}{
    \fill[white] (\x,0) circle (2.4pt);
    \draw[echEnc!75, line width=0.9pt] (\x,0) circle (2.4pt);}
  \node[diamond, aspect=1.6, draw=echVQ!85!black, densely dashed, line width=0.7pt,
        fill=echVQ!8, inner sep=1.9pt] at (0.30,-1.00) {};
  \node[lgd] at (0.52,-1.00) {probe computed};
  \draw[echEnc!75, line width=0.9pt] (2.95,-1.00) circle (2.0pt);
  \node[lgd] at (3.13,-1.00) {goal targeted};
\end{scope}

\begin{scope}[local bounding box=panelD, shift={(4.80,-0.25)}]
  \draw[->, echInk!55, line width=0.6pt] (1.10,0) -- (5.68,0)
      node[right, inner sep=1pt, text=echInk!55] {$\mathrm{rel}$};
  \foreach \v in {0, 0.5, 1.0}{
    \draw[echInk!55, line width=0.5pt] ({1.10+3.6*\v},0) -- ({1.10+3.6*\v},-0.08);
    \node[text=echInk!55] at ({1.10+3.6*\v},-0.30) {\v};}
  \foreach \y/\env/\lo/\med/\hi in {1.60/PushT/0.036/0.233/0.843, 1.20/Reacher/0.046/0.106/0.153,
                                     0.80/Cube/0.418/0.794/1.164, 0.40/Two-Room/0.058/0.127/0.235}{
    \node[text=echInk!70, anchor=east] at (0.95,\y) {\env};
    \draw[echHead!60, line width=2.6pt] ({1.10+3.6*\lo},\y) -- ({1.10+3.6*\hi},\y);
    \fill[echVQ!75] ({1.10+3.6*\med},\y) circle (2.0pt);
    \draw[echVQ!42!black, line width=0.6pt] ({1.10+3.6*\med},\y) circle (2.0pt);}
  \node[text=echVQ!42!black, anchor=west] at (4.30,1.60) {dot $=\tau$};
\end{scope}

\begin{scope}[on background layer]
  \node[panel, fit=(panelA)(panelB)(panelC)(panelD), inner sep=7pt] (fr) {};
  \draw[echInk!20, line width=0.6pt] (4.10,0 |- fr.north) -- (4.10,0 |- fr.south);
  \draw[echInk!20, line width=0.6pt] (4.10,5.45) -- (4.10,5.45 -| fr.east);
  \draw[echInk!20, line width=0.6pt] (4.10,2.30) -- (4.10,2.30 -| fr.east);
\end{scope}
\node[plbl] at ($(fr.north west)+(0.25,-0.20)$) {(a) The layer: drafter, accept rule, arbiter};
\node[plbl] at ($(4.10,0 |- fr.north)+(0.25,-0.20)$) {(b) The accept rule: one draft, many boundaries};
\node[plbl] at (4.40,5.25) {(c) The arbiter ($c^{*}$): route, then retire};
\node[plbl] at (4.40,2.10) {(d) Calibration: $\tau$ per environment};

\end{tikzpicture}
\caption{\textbf{Overview of \method{}.} Colour marks provenance: the frozen world-model stack (blue), the drafter $G$
(grey) and the layer's additions (amber).
\textbf{(a)} At each replanning boundary the accept rule compares the achieved latent $z_t$ with the waypoint $w$ just
pursued; within the tolerance $\tau$ the next waypoint of the block $B$ is used at no drafter cost (teal), and otherwise
$B$ is re-drafted from the achieved state (amber).
\textbf{(b)} One draft of $N$ waypoints is consumed across several boundaries.
\textbf{(c)} The arbiter compares the reachability probe $c^{*}$ of a flat plan toward the goal with $\tau$: it may
route the episode to the executor alone at the first boundary, and it retires the drafter at the probe's first later
crossing, after which the executor targets $z_{\mathrm{goal}}$.
\textbf{(d)} In each environment $\tau$ (dot) is the median latent distance among states that the success criterion
treats as equivalent (bar: p10 to p90).}
\label{fig:method}
\end{figure}
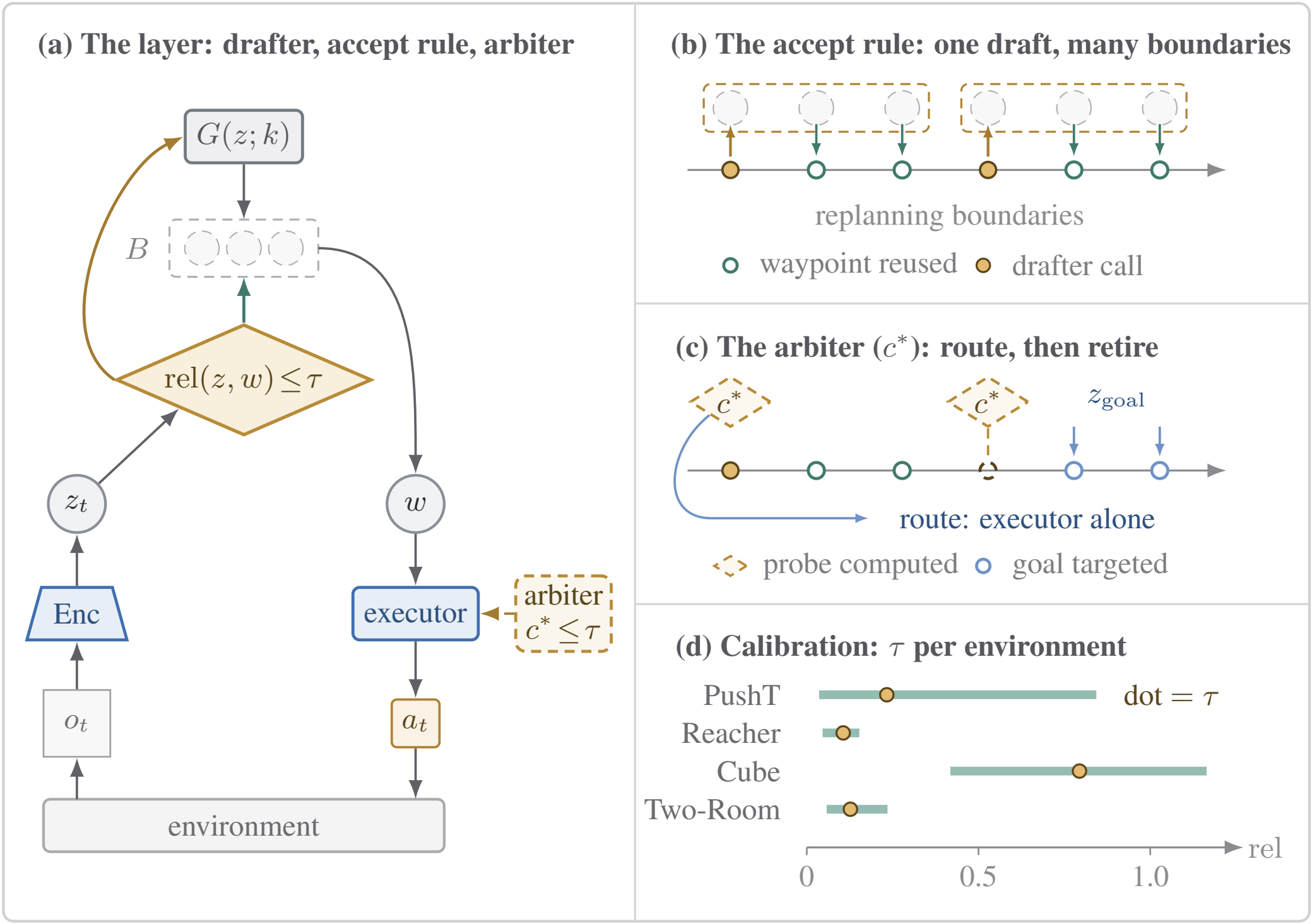

Building on this principle, we introduce \method{}, a training-free decomposition layer
that sits between an executor and the world model, as \Cref{fig:method} illustrates. A
\emph{drafter} proposes latent subgoals a fixed number of steps ahead; an \emph{accept
rule} reuses the remaining draft while the execution--plan consistency check holds and re-drafts when it fails; and
an \emph{arbiter} skips drafting when a flat plan is predicted to reach the goal and retires it once that
prediction holds. The layer changes no executor and trains nothing, so we place it unchanged over sampling solvers, a
gradient solver and an amortized policy and evaluate it by adding one component at a time.

\textbf{Our contributions are fourfold.}
\begin{itemize}[itemsep=1pt,topsep=1pt]
\item We show that decomposition lifts every executor we test at the longest PushT distance, where
success rises from below $10\%$ to above $92\%$ over the sampling solvers CEM, iCEM and MPPI and a gradient solver, and
from $62.7\%$ to $94.2\%$ over the amortized planner GC-IDM (\Cref{sec:results-range}).
\item We introduce execution--plan consistency as an online criterion for reusing a drafted subgoal plan; the resulting
accept rule keeps that success at $0.58$ to $0.73$ of the drafter calls of every-step drafting (\Cref{sec:results-cost}).
\item We introduce an arbiter that reads predicted goal reachability against a tolerance calibrated in the same way;
it recovers most of the short-range success that decomposition gives up, raising the worst success rate over the PushT and Reacher settings
from at most $63.6\%$ under the accept rule alone to at least $81.0\%$ on every executor (\Cref{sec:results-arbiter}).
\item We evaluate the layer unchanged over five executors and four environments, report
where it fails, and release the code and the evaluation episodes behind every table.
\end{itemize}


\section{Related work}
\label{sec:related}

LeWM \citep{lewm} plans with CEM \citep{cem} over a frozen JEPA latent space, DINO-WM
\citep{dinowm} and PLDM \citep{pldm} take the same frozen-encoder route, and FF-JEPA
\citep{ffjepa}, whose diffusion subgoal model is our drafter, adds a subgoal chain on LeWM.
Hierarchical diffusion planners \citep{janner2022diffuser,chen2024hierarchical} fix subgoal
spacing and re-planning schedules in advance.
HWM \citep{zhang2026hierarchical} and Hi-LeWM
\citep{caselli2026mind} plan hierarchically over latent world models, and Fast-LeWM
\citep{gao2026fast} speeds up planning over the same LeWM checkpoints. Hi-LeWM's hierarchy, reproduced with its
released code at its own protocol, does not improve on flat planning on PushT (\Cref{app:hilewm}).

Draft--check--accept decoding \citep{leviathan2023fast,chen2023accelerating} pairs a cheap
drafter with an \emph{exact} acceptance test; our accept rule keeps that structure but
replaces the exact test with an offline-calibrated tolerance, so no guarantee carries over. Concurrent SAGE \citep{sage}
drafts subgoal latents on LeWM consumed open-loop, and concurrent GC-IDM \citep{gcidm}
amortizes goal-reaching on the same frozen latents into an inverse-dynamics policy with no
search and no trust signal; it is both our strongest baseline and an executor inside the
layer. Concurrent LeFlow \citep{huang2026leflowgenerativelatentflow} amortizes the same search into a rectified-flow
latent path checked by imagined rollout through the frozen predictor, whereas the accept rule checks against the
achieved state. \Cref{app:related} discusses further concurrent work. Re-solving only when the state leaves a tube around the prediction
is \emph{event-triggered control} \citep{tabuada2007event,heemels2012introduction}; AdaReP \citep{cheng2026adarep}
applies that trigger to the cached action plan of a world-model MPC with an online-adapted tolerance, RDM
\citep{zhou2023rdm} regenerates a diffusion plan when its likelihood falls, and DreamLedger \citep{li2026dreamledger}
gates imagination by execution-settled credit. The accept rule instead governs a drafted subgoal sequence, tested
against the achieved latent with a tolerance calibrated from the task's success criterion.
\section{Method}
\label{sec:method}

\method{} is a training-free layer that decomposes a distant goal for an unchanged
executor. It has three parts: a drafter that
proposes latent subgoals, an accept rule that decides at each replanning boundary whether
the remaining draft is kept, and an arbiter that decides whether decomposition is needed at
all. The two decisions operate on a frozen planning stack and use tolerances calibrated offline by one rule.

\subsection{Setting}
\label{sec:problem}
\label{sec:method-scale}

An episode starts at an observation $o_0$ and is given a goal observation
$o_{\mathrm{goal}}$ recorded $t$ environment steps ahead of it; we call $t$ the \emph{goal
distance}, since it is the axis along which flat planning fails. Control proceeds in
\emph{replanning intervals} of fixed length, and the time at which one interval ends and
the executor is handed its next target is a \emph{replanning boundary}; let $r$ index these
boundaries and $t_r$ denote the corresponding environment time. A frozen encoder $E$ maps
the current and goal observations to
\begin{equation}
    z_r=E(o_{t_r}),
    \qquad
    z_{\mathrm{goal}}=E(o_{\mathrm{goal}}).
    \label{eq:method-latents}
\end{equation}
Given a target latent, the \emph{executor} selects actions through online search or an
amortized policy and acts for one replanning interval; we treat it as a black box that
returns, in addition to its actions, the predicted terminal latent of the plan it selected.
Every decision of the layer compares two latents through the normalized discrepancy
\begin{equation}
    \operatorname{rel}(a,b)=\frac{\lVert a-b\rVert_2}{\lVert a\rVert_2},
    \label{eq:rel}
\end{equation}
where the reference latent $a$ is nonzero. Normalizing by its norm makes discrepancies comparable across
environments, so that a tolerance $\tau$, calibrated offline as \Cref{sec:calib} describes, can serve every comparison
in the layer.

\subsection{Drafter: proposing latent subgoals}
\label{sec:method-drafter}

A drafter $G(\cdot\,;k)$ maps an anchor latent to a block $B=(w_1,\ldots,w_N)$ of $N$
waypoints spaced $S$ environment steps apart, using $k$ network evaluations per draft;
additional conditioning inputs are omitted for brevity. Each waypoint is a latent the
executor is asked to reach within one replanning interval, so the executor never plans
farther than $S$ steps ahead whatever the goal distance. Accept-rule checks are aligned with the spacing $S$, so that
each achieved latent is compared with the waypoint assigned to the same elapsed time; the executor's replanning
schedule is fixed, and \method{} adapts only the drafting decisions at these boundaries. The simplest consumption
policy, \emph{every-step drafting}, discards the block after one interval and re-drafts from the achieved latent at
every boundary; it is the policy of FF-JEPA \citep{ffjepa} and the reference point for the two decisions below.

\subsection{Accept rule: deciding when to re-draft}
\label{sec:method-accept}

We use execution--plan consistency as an online criterion for continued reuse. At a
replanning boundary $r$, let $B_r$ denote the current draft and $j_r\in\{1,\ldots,N\}$
the index of the waypoint supplied to the executor. After pursuing $w_{r,j_r}$ for one
interval, the planner observes $z_{r+1}$ and computes
$
    \delta_{r+1}
    =\operatorname{rel}(z_{r+1},w_{r,j_r}).
$
If drafting remains active, the block and its index are updated as
\begin{equation}
    (B_{r+1},j_{r+1})=
    \begin{cases}
        (B_r,j_r+1),
        & \delta_{r+1}\le\tau\ \text{and}\ j_r<N,\\
        (G(z_{r+1};k),1),
        & \text{otherwise}.
    \end{cases}
    \label{eq:accept-redraft}
\end{equation}
The next target is $w_{r+1,j_{r+1}}$. An episode assigned to the drafter starts
with $B_0=G(z_0;k)$ and $j_0=1$. Thus, a successful check permits reuse of the next
available waypoint; a failed check or an exhausted block triggers a new draft anchored at
the achieved latent. The check uses only the encoded observation and the pursued waypoint, with no learned confidence
head or ground-truth state, and authorizes only the next waypoint.

\paragraph{Drafting cost.}
Let $R$ be the number of replanning decisions and $D_R$ the number of drafter invocations,
including initialization and drafts triggered by rejection or block exhaustion. We measure
high-level planning cost by the \emph{call ratio}
$\rho_R=\frac{D_R}{R},\label{eq:call-ratio}$
which gives $k\rho_R$ drafter evaluations per replanning decision at fixed $k$, because the
drafter is the only component whose cost the consumption policy controls. Every-step
drafting has $\rho_R=1$ and the executor alone $\rho_R=0$. We count only the boundaries at which drafting is active,
so routed episodes and boundaries after retirement, which call no drafter, do not lower the full layer's ratio. Because the call ratio counts drafter calls
only, excluding the executor's search and the arbiter's probe, we also report the wall-clock time per episode, which
pays both.

\subsection{Arbiter: deciding when the layer is not needed}
\label{sec:method-arbiter}

The arbiter determines when the goal should be pursued directly by the executor. At a
replanning boundary, a probe planner, by default a flat CEM planner, plans toward
$z_{\mathrm{goal}}$ with lookahead $H$, producing a predicted terminal latent
$\widehat z_{r,H}$. We define the \emph{reachability probe} as the predicted terminal
discrepancy
\begin{equation}
    c_r^{*}(H)
    =\operatorname{rel}(\widehat z_{r,H},z_{\mathrm{goal}}).
    \label{eq:arbiter-cost}
\end{equation}
Whereas $\delta_{r+1}$ assesses realized execution, $c_r^{*}(H)$ is a model-based estimate
of goal reachability at lookahead $H$. The probe planner is the same flat CEM planner for
every executor, so that the decision is a property of the goal and the model rather than of
the executor; computing the probe with the executor itself is one of the two settings we vary.

\paragraph{Episode-level routing.}
At the first boundary the probe is computed once, at the executor's own lookahead $H$, and the
episode is routed to the executor alone if
\begin{equation}
    c_0^{*}(H)\le\tau_{\mathrm{r}};
    \label{eq:episode-routing}
\end{equation}
otherwise the drafter is initialized and the executor follows latent waypoints. The routing test is the retirement
test of the next paragraph applied at the first boundary.

\paragraph{Replan-level retirement.}
While the drafter is active, the probe is repeated at subsequent replanning boundaries.
Once the probe first satisfies $c_r^{*}\le\tau_{\mathrm{r}}$, the drafter is
retired and the executor targets $z_{\mathrm{goal}}$ for the remainder of the episode.
The retirement tolerance $\tau_{\mathrm{r}}$ is the reuse tolerance $\tau$ by default;
because retirement is irreversible, a stricter $\tau_{\mathrm{r}}<\tau$ is the second
arbiter setting we vary. Retirement takes precedence over \Cref{eq:accept-redraft}. Disabling the arbiter yields the
accept-rule configuration; disabling both yields every-step drafting.

\subsection{Calibration}
\label{sec:calib}\label{sec:method-config}\label{sec:method-analysis}

The shared tolerance $\tau$ and drafting budget $k$ are selected from offline measurements of the frozen planning
stack, completed before closed-loop evaluation and then fixed; \Cref{sec:results-setup} lists the values used, and no
closed-loop sweep selected them.

\paragraph{Task-calibrated tolerance.}\label{sec:calib-tau}
Let $\mathcal{D}_{\mathrm{eq}}$ denote the empirical distribution of
$\operatorname{rel}(E(o),E(o'))$ for observation pairs from different episodes in which
every body that the encoder observes lies within the success test's tolerance of its
counterpart. The pairs match the whole observed scene rather than only the bodies that the
success test scores, because frames that agree on a scored object and differ elsewhere are
distant in latent space. We set
\begin{equation}
    \tau=Q_{\mathcal{D}_{\mathrm{eq}}}(0.5),
    \label{eq:criterion-floor}
\end{equation}
where $Q_{\mathcal{D}}$ denotes the quantile function, so that $\tau$ is the typical latent
variation among task-equivalent observations. We apply the same tolerance to the execution
discrepancy and to the routing test, and calibrate it in each latent space when the two tests read different spaces. Ground-truth annotations are used only to construct the
offline calibration pairs.

\paragraph{Drafting budget.}\label{sec:calib-k}
For each candidate budget $k$, fixed before evaluation, we generate repeated drafts under
fixed conditioning and measure their dispersion with $\operatorname{rel}$, and we select the
smallest budget at the onset of the dispersion plateau, where further sampler evaluations
no longer change it; if no plateau is observed, the rule does not determine $k$.
\section{Experiments}
\label{sec:results}

We separate the drafter's contribution from that of our two decisions: gains over the \emph{vanilla}
executor at long range come mostly from decomposition, which the drafter provides, whereas gains over \emph{every-step
drafting}, in drafter calls and in short-range success, come from the accept rule and the arbiter.

\subsection{Experimental setup}
\label{sec:results-setup}

\paragraph{Pre-trained models and executors.}
Every experiment instantiates the components of \Cref{sec:problem} on the frozen JEPA encoder released with LeWM
\citep{lewm}. The drafter is FF-JEPA's diffusion subgoal model \citep{ffjepa}, which emits $N{=}3$ subgoal latents
spaced $S{=}10$ steps apart, one checkpoint per environment. The \emph{search executors} are LeWM's
CEM controller \citep{cem}, the iCEM \citep{pinneri2021icem} and MPPI \citep{williams2017mppi} samplers and an AdamW
gradient solver at LeWM's released configuration, all run through the planning interface of stable-worldmodel
\citep{maes2026stable}; GC-IDM \citep{gcidm}, trained with the authors' released code, is the
amortized executor. Under \method{} every search executor plans ten steps ahead, and a routed episode is handed to that
same ten-step planner. An executor run without \method{} is called \emph{vanilla}; for each setting we report the
better of its twenty-five-step and its ten-step planner, and on Two-Room only CEM has both (\Cref{app:full}).

\paragraph{Environments and protocol.}
We evaluate on PushT, Reacher, OGBench-Cube and Two-Room. In every environment the goal is
the hindsight frame $t$ steps ahead, success is the benchmark's shipped criterion, and the step
budget is $2t$. Goal distances run from $t{=}25$, inside the vanilla executor's twenty-five-step lookahead, to $t{=}150$: PushT and Cube use
$t\in\{25,50,75,100,150\}$, Reacher $t\in\{25,50,100,150\}$ and Two-Room $t\in\{25,50,75\}$, since its episodes last
at most $101$ steps. On Cube the block moves at least $8$\,cm between start and goal, so that no episode is solved at
step zero. Every setting is run eight times with different random seeds, which vary the sampling of the solvers and
the drafter. PushT, Reacher and Cube are evaluated on fixed, precomputed episode sets, $256$ episodes on PushT and $128$
on the other two, and on Two-Room each run draws its own $64$ episodes. All configurations of an executor are compared on
the same episodes. We report the mean success rate over the eight runs; its
standard error is at most $3.0$ points in any setting (\Cref{app:full}). A difference between two means with standard
errors $s_1$ and $s_2$ is said to exceed two pooled standard errors when it exceeds $2\sqrt{s_1^2+s_2^2}$.

\paragraph{Calibrated constants.}
The offline rules of \Cref{sec:calib} set the tolerance and the drafting budget per environment. The tolerance, the
median latent distance between task-equivalent observations, is $\tau{=}0.233$ on PushT, $0.106$ on Reacher, $0.794$ on
Cube and $0.127$ on Two-Room, where each drafted waypoint pairs a LeWM latent with a frozen DINOv2 image embedding and the accept rule checks
the DINOv2 part, because
LeWM's Two-Room latents place task-equivalent observations almost as far apart as random ones; the probe, a LeWM
rollout, is read there against $\tau_{\mathrm{r}}{=}1.323$, measured by the same rule in LeWM space. The budget, the onset of the plateau in draft dispersion, is $k{=}3$ on PushT and Cube;
Reacher shows no plateau, and there we use $k{=}8$ for the search executors and $k{=}4$ for GC-IDM; Two-Room uses its
sampler's default, $k{=}50$. \Cref{app:constants} reports the measurements, their bootstrap intervals and the
sensitivity of the results to them. \method{} computes the probe with CEM at the executor's lookahead and, except on Two-Room,
retires at $\tau_{\mathrm{r}}=\tau$; \Cref{app:variants} reports the other arbiter settings.

\paragraph{Configurations.}
For each executor $X$ we compare five configurations, adding one component at a time: vanilla $X$;
every-step drafting over $X$, which is the FF-JEPA setting; a blind chain, which keeps
every draft for its $N$ waypoints without checking; the accept rule; and the full layer,
$X$ + \method{}. \Cref{tab:main} compares the first and the last over all goal distances, \Cref{tab:long} separates
the short distances from the long ones, and \Cref{tab:ablation} in \Cref{app:ablation} reports the three in between.

\begin{table}[t]
  \caption{\textbf{Success and cost of each executor $X$, vanilla and under the full layer ($X$ + \method{}).} Success
  rate (\%) is the mean over eight repeated runs and over all goal distances of an environment: $t{=}25$, $50$, $75$,
  $100$ and $150$ on PushT and Cube, $25$, $50$, $100$ and $150$ on Reacher, and $25$, $50$ and $75$ on Two-Room.
  Seconds per episode are wall-clock at the longest distance ($t{=}150$; Two-Room $75$) on one NVIDIA A100, the vanilla
  executor timed at the lookahead whose success is printed; the call ratio is the number of drafter calls per replanning
  step while drafting at PushT $t{=}150$, one under every-step drafting. In each pair of rows the better
  value (higher success, fewer seconds) is \textbf{bold} on green, and where the two are equal the \method{} value is on amber.}
  \label{tab:main}
  \centering
  \footnotesize\setlength{\tabcolsep}{1.6pt}
\begin{tabular}{@{}lrrrrrrrrr@{}}
\toprule
Executor & \multicolumn{4}{c}{mean success rate (\%)} & \multicolumn{4}{c}{seconds per episode} & call ratio \\
\cmidrule(lr){2-5}\cmidrule(lr){6-9}\cmidrule(lr){10-10}
 & PushT & Reacher & Cube & Two-Room & PushT & Reacher & Cube & Two-Room & PushT \\
\midrule
CEM~\citep{cem} & 36.8 & 85.0 & 39.6 & 60.4 & 14.9 & 4.1 & \cellcolor{winbg!55}\textbf{9.5} & \cellcolor{winbg!55}\textbf{7.0} & 0 \\
\textbf{CEM + \method{}} & \cellcolor{winbg!55}\textbf{95.6} & \cellcolor{winbg!55}\textbf{95.2} & \cellcolor{winbg!55}\textbf{45.8} & \cellcolor{winbg!55}\textbf{69.6} & \cellcolor{winbg!55}\textbf{12.1} & \cellcolor{winbg!55}\textbf{3.2} & 12.8 & 9.1 & 0.58 \\
\midrule
GC-IDM~\citep{gcidm} & 88.7 & \cellcolor{winbg!55}\textbf{98.4} & 49.3 & 100.0 & 2.1 & \cellcolor{winbg!55}\textbf{1.6} & \cellcolor{winbg!55}\textbf{2.6} & \cellcolor{winbg!55}\textbf{0.7} & 0 \\
\textbf{GC-IDM + \method{}} & \cellcolor{winbg!55}\textbf{96.1} & 94.8 & \cellcolor{winbg!55}\textbf{57.8} & \cellcolor{tiebg!60}100.0 & \cellcolor{tiebg!60}2.1 & 1.8 & 2.9 & 2.5 & 0.73 \\
\midrule
iCEM~\citep{pinneri2021icem} & 35.6 & 87.7 & 40.6 & 60.6 & 16.0 & 3.7 & \cellcolor{winbg!55}\textbf{8.5} & \cellcolor{winbg!55}\textbf{7.0} & 0 \\
\textbf{iCEM + \method{}} & \cellcolor{winbg!55}\textbf{92.3} & \cellcolor{winbg!55}\textbf{96.2} & \cellcolor{winbg!55}\textbf{42.7} & \cellcolor{winbg!55}\textbf{81.4} & \cellcolor{winbg!55}\textbf{13.1} & \cellcolor{winbg!55}\textbf{2.9} & 13.0 & 8.0 & 0.64 \\
\midrule
MPPI~\citep{williams2017mppi} & 36.1 & 84.0 & 25.4 & 43.0 & 15.8 & 4.6 & \cellcolor{winbg!55}\textbf{12.9} & \cellcolor{winbg!55}\textbf{8.1} & 0 \\
\textbf{MPPI + \method{}} & \cellcolor{winbg!55}\textbf{94.1} & \cellcolor{winbg!55}\textbf{90.9} & \cellcolor{winbg!55}\textbf{27.2} & \cellcolor{winbg!55}\textbf{43.5} & \cellcolor{winbg!55}\textbf{12.4} & \cellcolor{winbg!55}\textbf{3.6} & 14.1 & 11.4 & 0.67 \\
\midrule
Gradient~\citep{maes2026stable} & 47.2 & 93.3 & 41.1 & 64.1 & 50.4 & \cellcolor{winbg!55}\textbf{9.5} & \cellcolor{winbg!55}\textbf{23.3} & 25.6 & 0 \\
\textbf{Gradient + \method{}} & \cellcolor{winbg!55}\textbf{96.4} & \cellcolor{winbg!55}\textbf{96.2} & \cellcolor{winbg!55}\textbf{42.7} & \cellcolor{winbg!55}\textbf{71.6} & \cellcolor{winbg!55}\textbf{46.3} & 10.3 & 37.0 & \cellcolor{tiebg!60}25.6 & 0.60 \\
\bottomrule
\end{tabular}
\end{table}

\begin{table}[t]
  \caption{\textbf{Short- and long-range success of each executor $X$, vanilla and under the full layer.} Success rate
  (\%), the mean over eight repeated runs and over the short goal distances ($t{=}25$ and $50$) or the long ones
  ($t{=}75$, $100$ and $150$; Reacher $100$ and $150$; Two-Room $75$). In each pair of rows the higher value is
  \textbf{bold} on green, and where the two are equal the \method{} value is on amber.}
  \label{tab:long}
  \centering
  \footnotesize\setlength{\tabcolsep}{5pt}
\begin{tabular}{@{}lrrrrrrrr}
\toprule
Executor & \multicolumn{2}{c}{PushT} & \multicolumn{2}{c}{Reacher} & \multicolumn{2}{c}{Cube} & \multicolumn{2}{c}{Two-Room} \\
\cmidrule(lr){2-3}\cmidrule(lr){4-5}\cmidrule(lr){6-7}\cmidrule(lr){8-9}
 & short & long & short & long & short & long & short & long \\
\midrule
CEM & 73.5 & 12.3 & 94.5 & 75.5 & 49.6 & 33.0 & 69.5 & 42.2 \\
\textbf{CEM + \method{}} & \cellcolor{winbg!55}\textbf{96.2} & \cellcolor{winbg!55}\textbf{95.2} & \cellcolor{winbg!55}\textbf{97.9} & \cellcolor{winbg!55}\textbf{92.5} & \cellcolor{winbg!55}\textbf{55.9} & \cellcolor{winbg!55}\textbf{39.0} & \cellcolor{winbg!55}\textbf{72.4} & \cellcolor{winbg!55}\textbf{64.1} \\
\midrule
GC-IDM & \cellcolor{winbg!55}\textbf{98.7} & 82.0 & \cellcolor{winbg!55}\textbf{99.6} & \cellcolor{winbg!55}\textbf{97.3} & 58.1 & 43.5 & 100.0 & 100.0 \\
\textbf{GC-IDM + \method{}} & 98.0 & \cellcolor{winbg!55}\textbf{94.9} & 94.4 & 95.2 & \cellcolor{winbg!55}\textbf{64.7} & \cellcolor{winbg!55}\textbf{53.2} & \cellcolor{tiebg!60}100.0 & \cellcolor{tiebg!60}100.0 \\
\midrule
iCEM & 72.3 & 11.1 & 97.1 & 78.3 & 50.9 & 33.7 & 70.7 & 40.4 \\
\textbf{iCEM + \method{}} & \cellcolor{winbg!55}\textbf{93.5} & \cellcolor{winbg!55}\textbf{91.5} & \cellcolor{winbg!55}\textbf{98.5} & \cellcolor{winbg!55}\textbf{93.9} & \cellcolor{winbg!55}\textbf{53.2} & \cellcolor{winbg!55}\textbf{35.7} & \cellcolor{winbg!55}\textbf{84.0} & \cellcolor{winbg!55}\textbf{76.4} \\
\midrule
MPPI & 71.4 & 12.6 & 85.7 & 82.2 & 33.5 & 20.1 & \cellcolor{winbg!55}\textbf{48.0} & 33.0 \\
\textbf{MPPI + \method{}} & \cellcolor{winbg!55}\textbf{94.6} & \cellcolor{winbg!55}\textbf{93.8} & \cellcolor{winbg!55}\textbf{87.4} & \cellcolor{winbg!55}\textbf{94.5} & \cellcolor{winbg!55}\textbf{34.6} & \cellcolor{winbg!55}\textbf{22.2} & 47.5 & \cellcolor{winbg!55}\textbf{35.5} \\
\midrule
Gradient & 85.3 & 21.8 & 95.7 & 91.0 & 48.4 & 36.3 & 74.2 & 43.9 \\
\textbf{Gradient + \method{}} & \cellcolor{winbg!55}\textbf{97.0} & \cellcolor{winbg!55}\textbf{95.9} & \cellcolor{winbg!55}\textbf{97.7} & \cellcolor{winbg!55}\textbf{94.8} & \cellcolor{winbg!55}\textbf{50.4} & \cellcolor{winbg!55}\textbf{37.5} & \cellcolor{winbg!55}\textbf{77.4} & \cellcolor{winbg!55}\textbf{60.0} \\
\bottomrule
\end{tabular}
\end{table}

\subsection{Performance across goal distances}
\label{sec:results-range}\label{sec:results-substrates}

\paragraph{All goal distances.}
\finding{1}\key{\method{} raises mean success for eighteen of the twenty executor--environment pairs} (\Cref{tab:main}),
every pair on PushT and on Cube among them. Over GC-IDM the gains are smaller because GC-IDM, which maps the current and
goal latents to actions without searching the world model, degrades little with distance: vanilla, it solves $98.4\%$ of
Reacher episodes and every Two-Room episode, which leaves the layer little to add. Where GC-IDM does fail, the layer
lifts it, from $62.7\%$ to $94.2\%$ at PushT $t{=}150$ and by $8.5$ points on Cube, the largest Cube gain of any
executor. The one pair that falls, GC-IDM on Reacher ($3.6$ points), is explained below. \finding{2}\key{No executor under \method{} falls
below $81.0\%$ on any PushT or Reacher setting}, whereas every vanilla search executor falls below $10\%$ on at least
one, and vanilla GC-IDM falls to $62.7\%$. \finding{3}\key{\method{} makes fewer drafter calls than every-step drafting
on PushT, Reacher and Cube}: at the longest distance its call ratio, the number of drafter calls per replanning step while drafting, is
$0.58$ to $0.73$ on PushT, $0.78$ to $0.99$ on Reacher, $0.48$ to $0.56$ on Cube and $0.86$ to $1.00$ on Two-Room,
against one for every-step drafting, and routed episodes make none (\Cref{sec:results-cost}).

\paragraph{Short horizon ($t{\le}50$).}
Decomposition by itself can cost success at short range: at Reacher $t{=}25$ every-step drafting lowers every executor,
CEM from $95.7\%$ to $65.2\%$ and GC-IDM from $100\%$ to $80.6\%$, because a chain of subgoals can lead an executor away
from a goal it could have reached directly. The arbiter hands such episodes back to the executor
(\Cref{sec:results-arbiter}), and \finding{4}\key{on PushT, Reacher and Cube \method{} raises the short-range success
of every search executor} (\Cref{tab:long}), beyond two pooled standard errors in ten of these twelve pairs; the largest
gains are at PushT $t{=}50$, where the vanilla search executors solve $47.0\%$ to $72.4\%$ of episodes. On Two-Room
the arbiter routes $72\%$ of the $t{=}25$ episodes to the executor (\Cref{tab:arbiter}), where every-step drafting would
lower CEM from $78.3\%$ to $67.4\%$, and short-range success rises over CEM, iCEM and the gradient solver and stays within
a point over MPPI. On Reacher, where vanilla GC-IDM is near $100\%$, the CEM probe hands the
drafter episodes that GC-IDM would have solved directly, and \method{} trails it by $2$ to $6$ points at every distance.

\paragraph{Long horizon ($t{\ge}75$).}
\finding{5}\key{Over the long distances eighteen pairs rise, seventeen beyond two pooled standard errors}
(\Cref{tab:long}), and on PushT and Reacher the gap widens with distance (\Cref{fig:env-distance}): at PushT $t{=}150$ the vanilla search
executors solve $1.8\%$ to $8.8\%$ of episodes and \method{} $93.1\%$ to $97.1\%$, and over GC-IDM success rises from
$62.7\%$ to $94.2\%$. Most of this lift comes from decomposition itself. Every-step drafting, with neither of our
decisions, already solves $92.1\%$ to $96.9\%$ at PushT $t{=}150$ and $91.7\%$ to $93.3\%$ at Reacher $t{=}150$, where
the vanilla search executors solve $69.6\%$ to $89.3\%$ (\Cref{app:full}); \method{} stays within two points of that success with fewer
drafter calls (\Cref{sec:results-cost}). Because the layer turns one long problem into
several short ones, its lift tracks the executor's success at short range. The search executors solve only
$42\%$ to $61\%$ of Cube episodes even at $t{=}25$, and the lift over them is $1.2$ to $6.0$ points; over GC-IDM, the
strongest Cube executor at short range, it is $9.7$. Cutting PushT's CEM to that short-range level leaves every-step
drafting under $1\%$ at $t{=}150$ (\Cref{app:bounded}). On Two-Room \method{} gains $2.5$
to $36.0$ points at $t{=}75$ over the four search executors.

\begin{figure}[t]
\centering
\begin{tikzpicture}
\begin{groupplot}[
  group style={group size=4 by 1, horizontal sep=0.42cm, yticklabels at=edge left},
  scale only axis, width=2.62cm, height=1.75cm,
  symbolic y coords={CEM,GC-IDM,iCEM,MPPI,Gradient}, ytick=data, y dir=reverse, enlarge y limits=0.14,
  axis line style={black!40}, xmajorgrids, grid style={black!10}, ytick style={draw=none},
  tick label style={font=\footnotesize}, label style={font=\small}, title style={font=\small, yshift=-3pt},
  xmode=log, xmin=0.4, xmax=1500, xtick={1,10,100,1000}, log ticks with fixed point, xminorticks=false,
  /pgf/number format/1000 sep={}, ymajorgrids, every axis plot/.append style={mark size=1.9pt},
  legend columns=2, legend style={draw=black!25, font=\footnotesize, inner ysep=1.5pt, nodes={inner ysep=1pt},
                /tikz/every even column/.append style={column sep=0.9em}},
]
\nextgroupplot[title={PushT, $t{=}150$}, legend to name=leg:cost]
\addplot[-{Latex[length=1.5mm, width=1.3mm]}, shorten >=1.0pt, black!45, line width=0.9pt, mark=none, forget plot] coordinates {(456.506,CEM) (12.480,CEM)};
\addplot[black!45, line width=0.9pt, mark=none, forget plot] coordinates {(3.318,GC-IDM) (2.202,GC-IDM)};
\addplot[-{Latex[length=1.5mm, width=1.3mm]}, shorten >=1.0pt, black!45, line width=0.9pt, mark=none, forget plot] coordinates {(887.831,iCEM) (14.108,iCEM)};
\addplot[-{Latex[length=1.5mm, width=1.3mm]}, shorten >=1.0pt, black!45, line width=0.9pt, mark=none, forget plot] coordinates {(370.692,MPPI) (13.086,MPPI)};
\addplot[-{Latex[length=1.5mm, width=1.3mm]}, shorten >=1.0pt, black!45, line width=0.9pt, mark=none, forget plot] coordinates {(573.344,Gradient) (47.778,Gradient)};
\addplot[armNeutral, only marks, mark=square*] coordinates {(456.506,CEM) (3.318,GC-IDM) (887.831,iCEM) (370.692,MPPI) (573.344,Gradient)};
\addlegendentry{vanilla}
\addplot[armOurs, only marks, mark=*] coordinates {(12.480,CEM) (2.202,GC-IDM) (14.108,iCEM) (13.086,MPPI) (47.778,Gradient)};
\addlegendentry{+ \method{}}
\nextgroupplot[title={Reacher, $t{=}150$}, xlabel={seconds per solved episode (log scale)}]
\addplot[black!45, line width=0.9pt, mark=none, forget plot] coordinates {(5.886,CEM) (3.503,CEM)};
\addplot[black!45, line width=0.9pt, mark=none, forget plot] coordinates {(1.602,GC-IDM) (1.862,GC-IDM)};
\addplot[black!45, line width=0.9pt, mark=none, forget plot] coordinates {(4.930,iCEM) (3.200,iCEM)};
\addplot[black!45, line width=0.9pt, mark=none, forget plot] coordinates {(5.672,MPPI) (3.888,MPPI)};
\addplot[black!45, line width=0.9pt, mark=none, forget plot] coordinates {(10.644,Gradient) (11.020,Gradient)};
\addplot[armNeutral, only marks, mark=square*] coordinates {(5.886,CEM) (1.602,GC-IDM) (4.930,iCEM) (5.672,MPPI) (10.644,Gradient)};
\addplot[armOurs, only marks, mark=*] coordinates {(3.503,CEM) (1.862,GC-IDM) (3.200,iCEM) (3.888,MPPI) (11.020,Gradient)};
\nextgroupplot[title={Cube, $t{=}150$}]
\addplot[black!45, line width=0.9pt, mark=none, forget plot] coordinates {(46.674,CEM) (48.922,CEM)};
\addplot[black!45, line width=0.9pt, mark=none, forget plot] coordinates {(8.107,GC-IDM) (6.470,GC-IDM)};
\addplot[black!45, line width=0.9pt, mark=none, forget plot] coordinates {(41.888,iCEM) (53.167,iCEM)};
\addplot[black!45, line width=0.9pt, mark=none, forget plot] coordinates {(113.550,MPPI) (91.099,MPPI)};
\addplot[black!45, line width=0.9pt, mark=none, forget plot] coordinates {(86.470,Gradient) (151.525,Gradient)};
\addplot[armNeutral, only marks, mark=square*] coordinates {(46.674,CEM) (8.107,GC-IDM) (41.888,iCEM) (113.550,MPPI) (86.470,Gradient)};
\addplot[armOurs, only marks, mark=*] coordinates {(48.922,CEM) (6.470,GC-IDM) (53.167,iCEM) (91.099,MPPI) (151.525,Gradient)};
\nextgroupplot[title={Two-Room, $t{=}75$}]
\addplot[black!45, line width=0.9pt, mark=none, forget plot] coordinates {(16.619,CEM) (14.162,CEM)};
\addplot[-{Latex[length=1.5mm, width=1.3mm]}, shorten >=1.0pt, black!45, line width=0.9pt, mark=none, forget plot] coordinates {(0.670,GC-IDM) (2.471,GC-IDM)};
\addplot[black!45, line width=0.9pt, mark=none, forget plot] coordinates {(17.261,iCEM) (10.516,iCEM)};
\addplot[black!45, line width=0.9pt, mark=none, forget plot] coordinates {(24.596,MPPI) (31.937,MPPI)};
\addplot[black!45, line width=0.9pt, mark=none, forget plot] coordinates {(58.300,Gradient) (42.646,Gradient)};
\addplot[armNeutral, only marks, mark=square*] coordinates {(16.619,CEM) (0.670,GC-IDM) (17.261,iCEM) (24.596,MPPI) (58.300,Gradient)};
\addplot[armOurs, only marks, mark=*] coordinates {(14.162,CEM) (2.471,GC-IDM) (10.516,iCEM) (31.937,MPPI) (42.646,Gradient)};
\end{groupplot}
\node[anchor=east, inner sep=0pt] at ($(group c4r1.south east)+(0,-0.80cm)$) {\ref{leg:cost}};
\end{tikzpicture}
\caption{\textbf{Cost per solved episode.} Wall-clock seconds per episode divided by the success rate, at the longest goal distance of each environment on one NVIDIA A100, means over eight repeated runs, with the vanilla executor timed at the lookahead whose success \Cref{tab:main} prints. The layer is cheaper where the circle lies to the left of the square; \Cref{app:cost} gives the values.}
\label{fig:cost}
\end{figure}
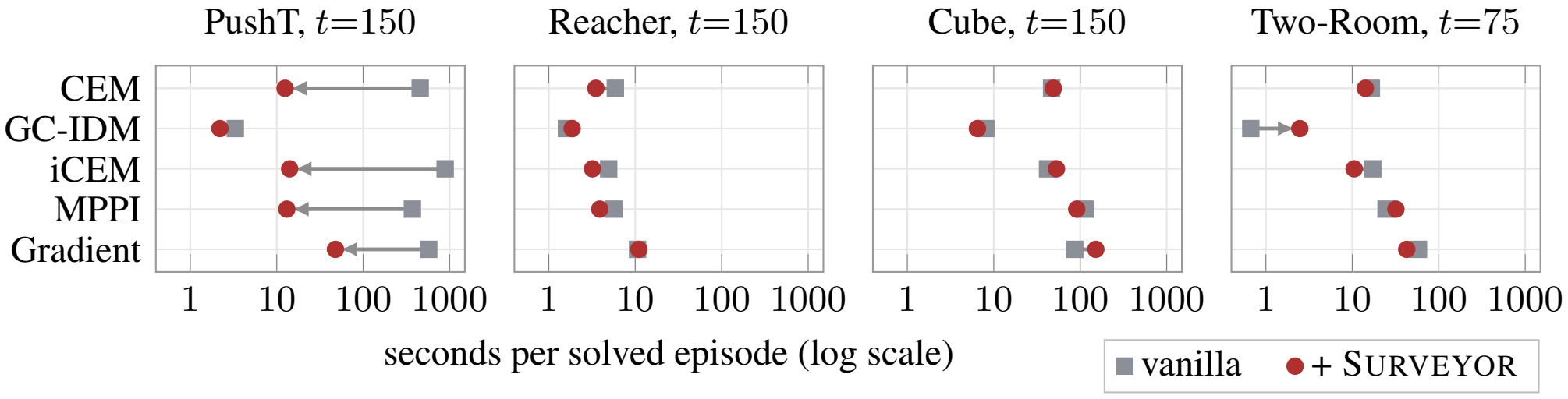

\subsection{Planning efficiency and drafter cost}
\label{sec:results-cost}

We next change only how drafts are consumed (\Cref{tab:ablation}). We observe that
\finding{1}\key{the accept rule keeps the success of every-step drafting with fewer drafter calls}. Over the four
search executors, mean success over PushT and Reacher under the accept rule is within $0.5$ points of
every-step drafting. At PushT $t{=}150$ the accept rule is ahead of
every-step drafting for three of them and within half a point for the fourth,
while making $0.58$ to $0.67$ as many drafter calls. On Reacher at $t{=}25$ and $t{=}50$ the accept rule alone loses
ground to every-step drafting (at $t{=}50$ over CEM, $88.3\%$ to $82.6\%$), which the arbiter recovers
(\Cref{sec:results-arbiter}). \finding{2}\key{On Reacher the check itself matters,
not only the reuse}. A blind chain,
which reuses every draft without checking, makes about a third as many drafter calls as every-step drafting but trails
the accept rule by $3$ to $18$ points on Reacher for every search executor. On PushT it also trails the accept rule
over MPPI, by $4$ to $8$ points beyond $t{=}25$, and on Cube it matches or beats the accept rule (\Cref{app:full}).

\paragraph{End-to-end cost.}
\finding{3}\key{Per solved episode at the longest distance, \method{} is the cheaper of the two in thirteen of the
twenty executor--environment pairs} (\Cref{fig:cost}). Its time per episode is lower than the vanilla executor's for
every search executor on PushT and every sampling solver on Reacher, where solved episodes end early, and higher or
equal elsewhere (\Cref{tab:main}). The added time is the arbiter's probe, a flat CEM plan at each boundary: over CEM on
PushT it raises the time per episode from the accept rule's $8.1$\,s to $12.1$\,s, and it buys the short-range success
of \Cref{sec:results-arbiter}. The drafter takes below $1.5\%$ of the time spent on drafting and search
(\Cref{app:cost}), so with this drafter the accept rule saves drafter calls rather than time.

\subsection{Short-range recovery by the arbiter}
\label{sec:results-arbiter}

We then add the arbiter, which gives \method{}, and report it in \Cref{tab:main,tab:ablation}; at short range it
mostly routes episodes to the executor, and at long range it retires the drafter partway through most Reacher, Cube
and Two-Room episodes (\Cref{tab:arbiter}). We observe
that \finding{1}\key{\method{} recovers most of the short-range success that decomposition had lost}. At Reacher
$t{=}25$ the arbiter routes most episodes to the executor, and success returns to $95.3\%$--$98.8\%$ over CEM, iCEM, the gradient solver
and GC-IDM, against $53.0\%$--$63.6\%$ for the accept rule alone. Over
MPPI, whose flat planner solves $81.0\%$ of those episodes, \method{} reaches that same
$81.0\%$. \finding{2}\key{Routing does more than fall back on the flat planner}. \method{} routes $91\%$ of
these episodes to the ten-step flat planner, yet it solves more of them than that planner alone:
$98.2\%$ against $95.7\%$ over CEM and $98.8\%$ against $97.4\%$ over iCEM, both beyond two pooled standard errors. The
probe routes to the flat planner the episodes that planner can finish and decomposes the rest. Over MPPI and the gradient
solver the two are level. \finding{3}\key{The worst PushT or Reacher setting rises} from $52\%$--$64\%$ for the accept
rule to $81.0\%$--$93.5\%$ on every executor, and the mean to
$92.7\%$--$96.3\%$, at the accept rule's call ratio at PushT $t{=}150$.

\paragraph{What the arbiter costs.}
The arbiter loses success when it routes or retires too early and hands the episode to an executor that cannot
finish it: at PushT $t{=}50$ it costs $3.1$ points over CEM and $4.5$ over iCEM, at Cube $t{=}25$ over iCEM $4.7$,
and at Cube $t{=}50$ and $t{=}75$ over GC-IDM $17.6$ and $13.3$. There it routes $57\%$ and $40\%$ of
episodes to GC-IDM alone, weaker than GC-IDM with the drafter. A stricter retirement tolerance removes the PushT loss
over CEM and moves no Reacher setting by over $1.4$ points, and with GC-IDM's own probe it raises these two
Cube settings to $71.4\%$ and $64.3\%$ (\Cref{app:variants}).
\section{Discussion and limitations}
\label{sec:discussion}

\paragraph{What each component contributes.}
The drafter extends the range: long-range success is already high under every-step drafting. The accept rule cuts
drafter calls at the long-range success of every-step drafting on PushT and Reacher, and the arbiter restores success
at short goal distances, where subgoals hurt. Neither decision uses the executor's internal state: the accept rule compares the
achieved latent with the subgoal and the arbiter a plan computed from the world model, so it routes the same fraction of episodes for
every search executor to within one point (\Cref{app:arbiter}).

\paragraph{Limitations.}
All results are in simulation, with one frozen world model per environment. Over the flow planner LeFlow the layer
lowers success, and LeFlow itself loses $11.5$ to $56.8$ points at $t{=}25$ when its horizon is cut to the ten steps
between subgoals (\Cref{app:leflow}).

\section{Conclusion}
\label{sec:conclusion}
\looseness=-1
We introduced \method{}, a training-free decomposition layer that proposes latent subgoals for an unchanged
executor, reuses drafted plans while they agree with realized execution, and uses predicted goal reachability to
decide when decomposition is not needed. Over five executors and four environments the layer lifts PushT success at the
longest distance from single digits to above $92\%$ on every search executor, at $0.58$ to $0.67$ of the drafter calls of
every-step drafting, and recovers most of the short-range success that decomposition gives up. These findings
support treating high-level plans as reusable objects whose continued use is guided by execution feedback and whose
use at all is guided by predicted reachability.
\clearpage
\subsection*{Reproducibility statement}
Every experiment behind \Cref{tab:main} was pre-registered before it was run, with its predictions, falsifiers and
decision rules written down in advance. The code at \url{https://github.com/ssrhaso/surveyor} contains the layer and
the executor interfaces, the exact command of every run, the fixed evaluation episodes, the calibration measurements
of \Cref{sec:calib}, the per-run results, and the scripts that regenerate every table and figure of this paper from
those results. The datasets, the LeWM world models and the GC-IDM code are public, and the solvers are those of a
public planning library. 

\subsection*{AI use statement}

Large language models were used solely to refine the wording of selected sentences and to check formatting during manuscript preparation. All ideas, methods, experiments, analyses, and conclusions are the authors' own, and the authors take full responsibility for the content of this paper.
\bibliographystyle{iclr2027_conference}
\bibliography{references_iclr}

\clearpage
\appendix
\crefalias{section}{appendix}\crefalias{subsection}{subappendix}

\section{Full results with standard errors}
\label{app:full}
\Cref{tab:full-pusht,tab:full-reacher,tab:full-cube,tab:full-tworoom} report every configuration at every goal
distance, as the mean over eight evaluation seeds with its standard error. The ``vanilla'' row is the executor's
better flat planner per cell, of the twenty-five-step and the ten-step horizon; on Two-Room only CEM has both.
Indented rows are the arbiter variants and controls of \Cref{app:variants}, and ``blind chain (2 waypoints)'' keeps
each draft for two waypoints instead of three. GC-IDM has no sampler of its own, so its seeds differ little and
coincide on Reacher.

\begin{table}[h]
  \caption{\textbf{All configurations on PushT.} Success rate (\%) by goal distance $t$, with the tolerance at its measured value
  $\tau{=}0.233$. Mean over eight evaluation seeds with its standard error. Rows of the full layer are in \textbf{bold}; indented rows are its
  variants and controls (\Cref{app:variants}).}
  \label{tab:full-pusht}
  \centering\footnotesize\setlength{\tabcolsep}{4pt}
\begin{tabular}{@{}llrrrrr@{}}
\toprule
Executor & Configuration & $t=25$ & $t=50$ & $t=75$ & $t=100$ & $t=150$ \\
\midrule
\multirow{10}{*}{CEM (LeWM)} & vanilla & 96.4\,{\scriptsize$\pm$0.3} & 50.6\,{\scriptsize$\pm$0.4} & 19.9\,{\scriptsize$\pm$0.3} & 13.7\,{\scriptsize$\pm$0.5} & 3.3\,{\scriptsize$\pm$0.2} \\
 & drafter, every-step (S=10) & 99.2\,{\scriptsize$\pm$0.2} & 95.3\,{\scriptsize$\pm$0.4} & 94.8\,{\scriptsize$\pm$0.4} & 94.0\,{\scriptsize$\pm$0.5} & 95.8\,{\scriptsize$\pm$0.6} \\
 & drafter, every-step (S=25) & 95.1\,{\scriptsize$\pm$0.2} & 91.2\,{\scriptsize$\pm$0.4} & 89.8\,{\scriptsize$\pm$0.7} & 91.7\,{\scriptsize$\pm$0.4} & 92.8\,{\scriptsize$\pm$0.7} \\
 & blind chain (2 waypoints) & 98.7\,{\scriptsize$\pm$0.1} & 96.9\,{\scriptsize$\pm$0.4} & 95.3\,{\scriptsize$\pm$0.5} & 95.3\,{\scriptsize$\pm$0.3} & 97.2\,{\scriptsize$\pm$0.3} \\
 & blind chain & 98.5\,{\scriptsize$\pm$0.1} & 95.6\,{\scriptsize$\pm$0.4} & 94.8\,{\scriptsize$\pm$0.4} & 94.9\,{\scriptsize$\pm$0.5} & 94.9\,{\scriptsize$\pm$0.5} \\
 & accept rule & 98.8\,{\scriptsize$\pm$0.2} & 96.2\,{\scriptsize$\pm$0.3} & 96.1\,{\scriptsize$\pm$0.4} & 95.3\,{\scriptsize$\pm$0.2} & 97.7\,{\scriptsize$\pm$0.4} \\
 & \textbf{full (accept rule + arbiter)} & \textbf{99.4\,{\scriptsize$\pm$0.1}} & \textbf{93.1\,{\scriptsize$\pm$0.8}} & \textbf{94.9\,{\scriptsize$\pm$0.5}} & \textbf{93.8\,{\scriptsize$\pm$0.5}} & \textbf{97.1\,{\scriptsize$\pm$0.5}} \\
 & \quad $\tau_{\mathrm{r}}{=}0.10$ & 99.1\,{\scriptsize$\pm$0.1} & 96.1\,{\scriptsize$\pm$0.4} & 96.6\,{\scriptsize$\pm$0.2} & 95.1\,{\scriptsize$\pm$0.4} & 97.2\,{\scriptsize$\pm$0.3} \\
 & \quad every-step under the arbiter & 99.6\,{\scriptsize$\pm$0.2} & 91.8\,{\scriptsize$\pm$0.5} & 93.0\,{\scriptsize$\pm$0.3} & 92.2\,{\scriptsize$\pm$0.6} & 96.3\,{\scriptsize$\pm$0.3} \\
 & \quad plan-free router & 99.0\,{\scriptsize$\pm$0.2} & 96.7\,{\scriptsize$\pm$0.3} & 95.9\,{\scriptsize$\pm$0.3} & 95.2\,{\scriptsize$\pm$0.3} & 97.8\,{\scriptsize$\pm$0.3} \\
\midrule
\multirow{8}{*}{GC-IDM} & vanilla & 100.0\,{\scriptsize$\pm$0.0} & 97.3\,{\scriptsize$\pm$0.1} & 92.2\,{\scriptsize$\pm$0.2} & 91.1\,{\scriptsize$\pm$0.2} & 62.7\,{\scriptsize$\pm$0.2} \\
 & drafter, every-step & 99.3\,{\scriptsize$\pm$0.1} & 96.2\,{\scriptsize$\pm$0.3} & 94.2\,{\scriptsize$\pm$0.3} & 94.9\,{\scriptsize$\pm$0.3} & 94.9\,{\scriptsize$\pm$0.3} \\
 & blind chain & 99.2\,{\scriptsize$\pm$0.1} & 94.9\,{\scriptsize$\pm$0.4} & 93.7\,{\scriptsize$\pm$0.3} & 95.2\,{\scriptsize$\pm$0.3} & 95.7\,{\scriptsize$\pm$0.3} \\
 & accept rule & 99.4\,{\scriptsize$\pm$0.1} & 95.5\,{\scriptsize$\pm$0.4} & 95.7\,{\scriptsize$\pm$0.3} & 94.9\,{\scriptsize$\pm$0.3} & 94.0\,{\scriptsize$\pm$0.3} \\
 & \textbf{full (accept rule + arbiter)} & \textbf{99.8\,{\scriptsize$\pm$0.1}} & \textbf{96.1\,{\scriptsize$\pm$0.4}} & \textbf{94.9\,{\scriptsize$\pm$0.3}} & \textbf{95.5\,{\scriptsize$\pm$0.3}} & \textbf{94.2\,{\scriptsize$\pm$0.3}} \\
 & \quad executor as probe & 99.6\,{\scriptsize$\pm$0.1} & 96.6\,{\scriptsize$\pm$0.5} & 94.7\,{\scriptsize$\pm$0.5} & 95.7\,{\scriptsize$\pm$0.3} & 93.7\,{\scriptsize$\pm$0.5} \\
 & \quad $\tau_{\mathrm{r}}{=}0.10$ & 99.4\,{\scriptsize$\pm$0.1} & 96.0\,{\scriptsize$\pm$0.5} & 95.8\,{\scriptsize$\pm$0.3} & 95.0\,{\scriptsize$\pm$0.3} & 93.9\,{\scriptsize$\pm$0.5} \\
 & \quad executor as probe, $\tau_{\mathrm{r}}{=}0.10$ & 99.4\,{\scriptsize$\pm$0.1} & 95.8\,{\scriptsize$\pm$0.3} & 95.0\,{\scriptsize$\pm$0.5} & 95.3\,{\scriptsize$\pm$0.4} & 93.6\,{\scriptsize$\pm$0.3} \\
\midrule
\multirow{11}{*}{iCEM} & vanilla & 97.6\,{\scriptsize$\pm$0.2} & 47.0\,{\scriptsize$\pm$0.5} & 19.5\,{\scriptsize$\pm$0.4} & 11.9\,{\scriptsize$\pm$0.3} & 1.8\,{\scriptsize$\pm$0.1} \\
 & drafter, every-step & 99.0\,{\scriptsize$\pm$0.1} & 92.3\,{\scriptsize$\pm$0.5} & 89.4\,{\scriptsize$\pm$0.4} & 88.0\,{\scriptsize$\pm$0.4} & 92.1\,{\scriptsize$\pm$0.4} \\
 & blind chain (2 waypoints) & 99.1\,{\scriptsize$\pm$0.1} & 95.8\,{\scriptsize$\pm$0.5} & 95.4\,{\scriptsize$\pm$0.5} & 94.4\,{\scriptsize$\pm$0.4} & 95.0\,{\scriptsize$\pm$0.4} \\
 & blind chain & 99.0\,{\scriptsize$\pm$0.1} & 95.3\,{\scriptsize$\pm$0.5} & 95.4\,{\scriptsize$\pm$0.6} & 93.7\,{\scriptsize$\pm$0.5} & 92.6\,{\scriptsize$\pm$0.6} \\
 & accept rule & 99.0\,{\scriptsize$\pm$0.1} & 94.2\,{\scriptsize$\pm$0.2} & 93.4\,{\scriptsize$\pm$0.7} & 92.6\,{\scriptsize$\pm$0.5} & 93.9\,{\scriptsize$\pm$0.4} \\
 & \textbf{full (accept rule + arbiter)} & \textbf{97.4\,{\scriptsize$\pm$0.2}} & \textbf{89.7\,{\scriptsize$\pm$0.8}} & \textbf{91.0\,{\scriptsize$\pm$0.5}} & \textbf{90.4\,{\scriptsize$\pm$0.4}} & \textbf{93.1\,{\scriptsize$\pm$0.4}} \\
 & \quad executor as probe & 99.4\,{\scriptsize$\pm$0.1} & 94.2\,{\scriptsize$\pm$0.5} & 93.7\,{\scriptsize$\pm$0.5} & 92.8\,{\scriptsize$\pm$0.5} & 93.7\,{\scriptsize$\pm$0.5} \\
 & \quad $\tau_{\mathrm{r}}{=}0.10$ & 99.3\,{\scriptsize$\pm$0.1} & 94.0\,{\scriptsize$\pm$0.4} & 93.3\,{\scriptsize$\pm$0.5} & 92.3\,{\scriptsize$\pm$0.4} & 93.8\,{\scriptsize$\pm$0.4} \\
 & \quad executor as probe, $\tau_{\mathrm{r}}{=}0.10$ & 99.3\,{\scriptsize$\pm$0.1} & 94.4\,{\scriptsize$\pm$0.5} & 92.8\,{\scriptsize$\pm$0.3} & 92.4\,{\scriptsize$\pm$0.4} & 94.0\,{\scriptsize$\pm$0.4} \\
 & \quad every-step under the arbiter & 97.8\,{\scriptsize$\pm$0.2} & 86.1\,{\scriptsize$\pm$0.9} & 86.7\,{\scriptsize$\pm$1.1} & 87.2\,{\scriptsize$\pm$0.7} & 90.7\,{\scriptsize$\pm$0.3} \\
 & \quad plan-free router & 98.9\,{\scriptsize$\pm$0.1} & 94.7\,{\scriptsize$\pm$0.3} & 92.9\,{\scriptsize$\pm$0.5} & 92.1\,{\scriptsize$\pm$0.3} & 94.2\,{\scriptsize$\pm$0.5} \\
\midrule
\multirow{9}{*}{MPPI} & vanilla & 91.5\,{\scriptsize$\pm$0.6} & 51.3\,{\scriptsize$\pm$1.2} & 21.1\,{\scriptsize$\pm$0.6} & 12.5\,{\scriptsize$\pm$0.7} & 4.2\,{\scriptsize$\pm$0.4} \\
 & drafter, every-step & 97.6\,{\scriptsize$\pm$0.2} & 93.5\,{\scriptsize$\pm$0.7} & 93.1\,{\scriptsize$\pm$0.5} & 94.3\,{\scriptsize$\pm$0.2} & 94.8\,{\scriptsize$\pm$0.3} \\
 & blind chain (2 waypoints) & 96.8\,{\scriptsize$\pm$0.5} & 93.0\,{\scriptsize$\pm$0.6} & 91.8\,{\scriptsize$\pm$0.7} & 93.2\,{\scriptsize$\pm$0.7} & 93.6\,{\scriptsize$\pm$0.3} \\
 & blind chain & 96.4\,{\scriptsize$\pm$0.4} & 89.5\,{\scriptsize$\pm$0.8} & 88.1\,{\scriptsize$\pm$0.4} & 89.2\,{\scriptsize$\pm$0.5} & 87.1\,{\scriptsize$\pm$0.8} \\
 & accept rule & 97.7\,{\scriptsize$\pm$0.6} & 93.8\,{\scriptsize$\pm$0.6} & 94.4\,{\scriptsize$\pm$0.5} & 95.1\,{\scriptsize$\pm$0.4} & 94.9\,{\scriptsize$\pm$0.5} \\
 & \textbf{full (accept rule + arbiter)} & \textbf{97.1\,{\scriptsize$\pm$0.4}} & \textbf{92.1\,{\scriptsize$\pm$0.5}} & \textbf{92.4\,{\scriptsize$\pm$0.6}} & \textbf{94.5\,{\scriptsize$\pm$0.7}} & \textbf{94.4\,{\scriptsize$\pm$0.4}} \\
 & \quad executor as probe & 97.1\,{\scriptsize$\pm$0.4} & 93.4\,{\scriptsize$\pm$0.6} & 93.2\,{\scriptsize$\pm$0.3} & 95.5\,{\scriptsize$\pm$0.5} & 94.7\,{\scriptsize$\pm$0.3} \\
 & \quad $\tau_{\mathrm{r}}{=}0.10$ & 97.6\,{\scriptsize$\pm$0.3} & 94.7\,{\scriptsize$\pm$0.6} & 95.0\,{\scriptsize$\pm$0.4} & 95.4\,{\scriptsize$\pm$0.4} & 95.4\,{\scriptsize$\pm$0.5} \\
 & \quad executor as probe, $\tau_{\mathrm{r}}{=}0.10$ & 97.9\,{\scriptsize$\pm$0.4} & 93.7\,{\scriptsize$\pm$0.3} & 94.2\,{\scriptsize$\pm$0.6} & 95.7\,{\scriptsize$\pm$0.3} & 95.3\,{\scriptsize$\pm$0.3} \\
\midrule
\multirow{9}{*}{Gradient (AdamW)} & vanilla & 98.1\,{\scriptsize$\pm$0.3} & 72.4\,{\scriptsize$\pm$0.7} & 34.7\,{\scriptsize$\pm$0.9} & 21.9\,{\scriptsize$\pm$0.6} & 8.8\,{\scriptsize$\pm$0.5} \\
 & drafter, every-step & 98.8\,{\scriptsize$\pm$0.2} & 95.9\,{\scriptsize$\pm$0.4} & 94.2\,{\scriptsize$\pm$0.4} & 94.8\,{\scriptsize$\pm$0.3} & 96.9\,{\scriptsize$\pm$0.5} \\
 & blind chain (2 waypoints) & 98.5\,{\scriptsize$\pm$0.1} & 96.6\,{\scriptsize$\pm$0.5} & 95.4\,{\scriptsize$\pm$0.2} & 95.6\,{\scriptsize$\pm$0.5} & 98.0\,{\scriptsize$\pm$0.5} \\
 & blind chain & 98.5\,{\scriptsize$\pm$0.3} & 95.6\,{\scriptsize$\pm$0.4} & 94.9\,{\scriptsize$\pm$0.5} & 94.9\,{\scriptsize$\pm$0.5} & 95.7\,{\scriptsize$\pm$0.4} \\
 & accept rule & 98.7\,{\scriptsize$\pm$0.1} & 96.2\,{\scriptsize$\pm$0.2} & 95.9\,{\scriptsize$\pm$0.3} & 95.8\,{\scriptsize$\pm$0.3} & 96.8\,{\scriptsize$\pm$0.3} \\
 & \textbf{full (accept rule + arbiter)} & \textbf{99.2\,{\scriptsize$\pm$0.2}} & \textbf{94.9\,{\scriptsize$\pm$0.2}} & \textbf{95.6\,{\scriptsize$\pm$0.4}} & \textbf{95.4\,{\scriptsize$\pm$0.3}} & \textbf{96.9\,{\scriptsize$\pm$0.4}} \\
 & \quad executor as probe & 98.8\,{\scriptsize$\pm$0.2} & 96.0\,{\scriptsize$\pm$0.2} & 96.0\,{\scriptsize$\pm$0.4} & 95.8\,{\scriptsize$\pm$0.3} & 97.3\,{\scriptsize$\pm$0.3} \\
 & \quad $\tau_{\mathrm{r}}{=}0.10$ & 99.0\,{\scriptsize$\pm$0.1} & 96.5\,{\scriptsize$\pm$0.4} & 95.8\,{\scriptsize$\pm$0.4} & 96.1\,{\scriptsize$\pm$0.3} & 97.0\,{\scriptsize$\pm$0.3} \\
 & \quad executor as probe, $\tau_{\mathrm{r}}{=}0.10$ & 99.1\,{\scriptsize$\pm$0.2} & 96.2\,{\scriptsize$\pm$0.4} & 96.4\,{\scriptsize$\pm$0.4} & 96.1\,{\scriptsize$\pm$0.3} & 97.5\,{\scriptsize$\pm$0.2} \\
\bottomrule
\end{tabular}
\end{table}

\begin{table}[h]
  \caption{\textbf{All configurations on Reacher.} Success rate (\%) by goal distance $t$, with the tolerance at its measured value
  $\tau{=}0.106$. Mean over eight evaluation seeds with its standard error. Rows of the full layer are in \textbf{bold}; indented rows are its
  variants and controls (\Cref{app:variants}).}
  \label{tab:full-reacher}
  \centering\footnotesize\setlength{\tabcolsep}{4pt}
\begin{tabular}{@{}llrrrr@{}}
\toprule
Executor & Configuration & $t=25$ & $t=50$ & $t=100$ & $t=150$ \\
\midrule
\multirow{10}{*}{CEM (LeWM)} & vanilla & 95.7\,{\scriptsize$\pm$0.3} & 93.3\,{\scriptsize$\pm$0.4} & 81.3\,{\scriptsize$\pm$0.4} & 69.6\,{\scriptsize$\pm$0.5} \\
 & drafter, every-step (S=10) & 65.2\,{\scriptsize$\pm$1.6} & 88.3\,{\scriptsize$\pm$0.9} & 95.2\,{\scriptsize$\pm$0.6} & 92.7\,{\scriptsize$\pm$0.7} \\
 & drafter, every-step (S=25) & 51.9\,{\scriptsize$\pm$1.3} & 79.6\,{\scriptsize$\pm$1.8} & 89.5\,{\scriptsize$\pm$0.9} & 89.7\,{\scriptsize$\pm$1.1} \\
 & blind chain (2 waypoints) & 57.7\,{\scriptsize$\pm$0.7} & 78.7\,{\scriptsize$\pm$0.9} & 91.1\,{\scriptsize$\pm$0.9} & 91.4\,{\scriptsize$\pm$0.5} \\
 & blind chain & 50.5\,{\scriptsize$\pm$1.8} & 67.5\,{\scriptsize$\pm$1.2} & 82.1\,{\scriptsize$\pm$0.9} & 86.2\,{\scriptsize$\pm$0.4} \\
 & accept rule & 62.8\,{\scriptsize$\pm$1.4} & 82.6\,{\scriptsize$\pm$0.8} & 94.5\,{\scriptsize$\pm$0.6} & 93.1\,{\scriptsize$\pm$0.5} \\
 & \textbf{full (accept rule + arbiter)} & \textbf{98.2\,{\scriptsize$\pm$0.4}} & \textbf{97.6\,{\scriptsize$\pm$0.3}} & \textbf{94.0\,{\scriptsize$\pm$0.5}} & \textbf{90.9\,{\scriptsize$\pm$0.6}} \\
 & \quad $\tau_{\mathrm{r}}{=}0.10$ & 98.5\,{\scriptsize$\pm$0.4} & 98.8\,{\scriptsize$\pm$0.3} & 95.4\,{\scriptsize$\pm$0.7} & 90.1\,{\scriptsize$\pm$0.6} \\
 & \quad every-step under the arbiter & 99.0\,{\scriptsize$\pm$0.3} & 97.8\,{\scriptsize$\pm$0.4} & 95.0\,{\scriptsize$\pm$0.6} & 89.5\,{\scriptsize$\pm$0.8} \\
 & \quad plan-free router & 63.0\,{\scriptsize$\pm$1.4} & 82.5\,{\scriptsize$\pm$0.8} & 94.2\,{\scriptsize$\pm$0.7} & 93.0\,{\scriptsize$\pm$0.5} \\
\midrule
\multirow{8}{*}{GC-IDM} & vanilla & 100.0\,{\scriptsize$\pm$0.0} & 99.2\,{\scriptsize$\pm$0.0} & 96.9\,{\scriptsize$\pm$0.0} & 97.7\,{\scriptsize$\pm$0.0} \\
 & drafter, every-step & 80.6\,{\scriptsize$\pm$1.5} & 96.1\,{\scriptsize$\pm$0.4} & 96.5\,{\scriptsize$\pm$0.3} & 95.3\,{\scriptsize$\pm$0.4} \\
 & blind chain & 54.1\,{\scriptsize$\pm$1.3} & 71.9\,{\scriptsize$\pm$1.9} & 90.3\,{\scriptsize$\pm$0.5} & 93.2\,{\scriptsize$\pm$0.5} \\
 & accept rule & 60.7\,{\scriptsize$\pm$1.2} & 82.3\,{\scriptsize$\pm$1.3} & 95.5\,{\scriptsize$\pm$0.6} & 94.6\,{\scriptsize$\pm$0.5} \\
 & \textbf{full (accept rule + arbiter)} & \textbf{95.3\,{\scriptsize$\pm$0.4}} & \textbf{93.5\,{\scriptsize$\pm$0.6}} & \textbf{95.0\,{\scriptsize$\pm$0.4}} & \textbf{95.3\,{\scriptsize$\pm$0.5}} \\
 & \quad executor as probe & 64.3\,{\scriptsize$\pm$1.8} & 85.8\,{\scriptsize$\pm$0.8} & 96.0\,{\scriptsize$\pm$0.4} & 95.2\,{\scriptsize$\pm$0.5} \\
 & \quad $\tau_{\mathrm{r}}{=}0.10$ & 94.0\,{\scriptsize$\pm$0.3} & 93.0\,{\scriptsize$\pm$0.7} & 96.3\,{\scriptsize$\pm$0.4} & 95.1\,{\scriptsize$\pm$0.5} \\
 & \quad executor as probe, $\tau_{\mathrm{r}}{=}0.10$ & 62.0\,{\scriptsize$\pm$1.3} & 85.1\,{\scriptsize$\pm$1.2} & 96.2\,{\scriptsize$\pm$0.5} & 94.8\,{\scriptsize$\pm$0.6} \\
\midrule
\multirow{11}{*}{iCEM} & vanilla & 97.4\,{\scriptsize$\pm$0.1} & 96.8\,{\scriptsize$\pm$0.2} & 82.4\,{\scriptsize$\pm$0.2} & 74.1\,{\scriptsize$\pm$0.4} \\
 & drafter, every-step & 61.5\,{\scriptsize$\pm$2.8} & 83.8\,{\scriptsize$\pm$0.6} & 93.3\,{\scriptsize$\pm$0.4} & 93.1\,{\scriptsize$\pm$0.6} \\
 & blind chain (2 waypoints) & 49.8\,{\scriptsize$\pm$1.8} & 73.4\,{\scriptsize$\pm$0.5} & 89.9\,{\scriptsize$\pm$0.6} & 91.7\,{\scriptsize$\pm$0.6} \\
 & blind chain & 42.8\,{\scriptsize$\pm$1.9} & 61.9\,{\scriptsize$\pm$1.2} & 81.5\,{\scriptsize$\pm$1.1} & 86.9\,{\scriptsize$\pm$0.7} \\
 & accept rule & 53.0\,{\scriptsize$\pm$1.4} & 79.7\,{\scriptsize$\pm$1.7} & 90.3\,{\scriptsize$\pm$0.4} & 93.1\,{\scriptsize$\pm$0.5} \\
 & \textbf{full (accept rule + arbiter)} & \textbf{98.8\,{\scriptsize$\pm$0.3}} & \textbf{98.2\,{\scriptsize$\pm$0.2}} & \textbf{95.9\,{\scriptsize$\pm$0.4}} & \textbf{91.9\,{\scriptsize$\pm$0.6}} \\
 & \quad executor as probe & 97.8\,{\scriptsize$\pm$0.3} & 98.2\,{\scriptsize$\pm$0.2} & 96.1\,{\scriptsize$\pm$0.3} & 94.1\,{\scriptsize$\pm$0.2} \\
 & \quad $\tau_{\mathrm{r}}{=}0.10$ & 99.0\,{\scriptsize$\pm$0.3} & 98.5\,{\scriptsize$\pm$0.3} & 96.4\,{\scriptsize$\pm$0.4} & 93.9\,{\scriptsize$\pm$0.5} \\
 & \quad executor as probe, $\tau_{\mathrm{r}}{=}0.10$ & 97.3\,{\scriptsize$\pm$0.4} & 97.8\,{\scriptsize$\pm$0.7} & 96.4\,{\scriptsize$\pm$0.4} & 93.5\,{\scriptsize$\pm$0.7} \\
 & \quad every-step under the arbiter & 99.0\,{\scriptsize$\pm$0.3} & 98.3\,{\scriptsize$\pm$0.3} & 96.2\,{\scriptsize$\pm$0.5} & 93.5\,{\scriptsize$\pm$0.8} \\
 & \quad plan-free router & 52.5\,{\scriptsize$\pm$1.2} & 80.0\,{\scriptsize$\pm$1.8} & 91.9\,{\scriptsize$\pm$0.8} & 93.2\,{\scriptsize$\pm$0.7} \\
\midrule
\multirow{9}{*}{MPPI} & vanilla & 81.0\,{\scriptsize$\pm$0.8} & 90.4\,{\scriptsize$\pm$0.7} & 83.0\,{\scriptsize$\pm$0.7} & 81.5\,{\scriptsize$\pm$0.8} \\
 & drafter, every-step & 54.2\,{\scriptsize$\pm$1.2} & 76.0\,{\scriptsize$\pm$1.4} & 93.0\,{\scriptsize$\pm$0.5} & 91.7\,{\scriptsize$\pm$0.4} \\
 & blind chain (2 waypoints) & 48.1\,{\scriptsize$\pm$2.0} & 68.7\,{\scriptsize$\pm$1.1} & 89.4\,{\scriptsize$\pm$0.9} & 91.0\,{\scriptsize$\pm$0.8} \\
 & blind chain & 47.8\,{\scriptsize$\pm$2.0} & 64.4\,{\scriptsize$\pm$0.8} & 83.6\,{\scriptsize$\pm$0.8} & 89.2\,{\scriptsize$\pm$0.5} \\
 & accept rule & 52.4\,{\scriptsize$\pm$1.3} & 78.5\,{\scriptsize$\pm$1.2} & 92.7\,{\scriptsize$\pm$0.6} & 92.5\,{\scriptsize$\pm$0.6} \\
 & \textbf{full (accept rule + arbiter)} & \textbf{81.0\,{\scriptsize$\pm$1.1}} & \textbf{93.8\,{\scriptsize$\pm$1.1}} & \textbf{96.2\,{\scriptsize$\pm$0.7}} & \textbf{92.8\,{\scriptsize$\pm$0.8}} \\
 & \quad executor as probe & 82.6\,{\scriptsize$\pm$0.6} & 93.8\,{\scriptsize$\pm$0.5} & 94.4\,{\scriptsize$\pm$0.7} & 92.1\,{\scriptsize$\pm$0.5} \\
 & \quad $\tau_{\mathrm{r}}{=}0.10$ & 79.1\,{\scriptsize$\pm$1.4} & 94.7\,{\scriptsize$\pm$0.6} & 97.0\,{\scriptsize$\pm$0.2} & 93.8\,{\scriptsize$\pm$0.5} \\
 & \quad executor as probe, $\tau_{\mathrm{r}}{=}0.10$ & 80.1\,{\scriptsize$\pm$1.0} & 94.8\,{\scriptsize$\pm$0.6} & 95.4\,{\scriptsize$\pm$0.7} & 92.9\,{\scriptsize$\pm$0.5} \\
\midrule
\multirow{9}{*}{Gradient (AdamW)} & vanilla & 97.2\,{\scriptsize$\pm$0.7} & 94.1\,{\scriptsize$\pm$0.4} & 92.8\,{\scriptsize$\pm$0.6} & 89.3\,{\scriptsize$\pm$0.7} \\
 & drafter, every-step & 66.8\,{\scriptsize$\pm$1.3} & 88.1\,{\scriptsize$\pm$0.6} & 95.3\,{\scriptsize$\pm$0.6} & 93.3\,{\scriptsize$\pm$0.8} \\
 & blind chain (2 waypoints) & 59.7\,{\scriptsize$\pm$2.4} & 80.0\,{\scriptsize$\pm$0.9} & 93.2\,{\scriptsize$\pm$0.5} & 92.9\,{\scriptsize$\pm$0.2} \\
 & blind chain & 52.2\,{\scriptsize$\pm$1.4} & 71.0\,{\scriptsize$\pm$1.0} & 87.8\,{\scriptsize$\pm$0.5} & 89.7\,{\scriptsize$\pm$0.5} \\
 & accept rule & 63.6\,{\scriptsize$\pm$1.1} & 86.6\,{\scriptsize$\pm$1.2} & 95.5\,{\scriptsize$\pm$0.3} & 93.5\,{\scriptsize$\pm$0.6} \\
 & \textbf{full (accept rule + arbiter)} & \textbf{96.5\,{\scriptsize$\pm$0.5}} & \textbf{98.8\,{\scriptsize$\pm$0.1}} & \textbf{96.4\,{\scriptsize$\pm$0.3}} & \textbf{93.3\,{\scriptsize$\pm$1.0}} \\
 & \quad executor as probe & 94.1\,{\scriptsize$\pm$0.6} & 98.5\,{\scriptsize$\pm$0.3} & 96.0\,{\scriptsize$\pm$0.2} & 94.2\,{\scriptsize$\pm$0.7} \\
 & \quad $\tau_{\mathrm{r}}{=}0.10$ & 96.1\,{\scriptsize$\pm$0.6} & 99.0\,{\scriptsize$\pm$0.3} & 97.4\,{\scriptsize$\pm$0.5} & 92.6\,{\scriptsize$\pm$0.7} \\
 & \quad executor as probe, $\tau_{\mathrm{r}}{=}0.10$ & 93.3\,{\scriptsize$\pm$0.8} & 98.8\,{\scriptsize$\pm$0.3} & 96.0\,{\scriptsize$\pm$0.3} & 93.4\,{\scriptsize$\pm$0.5} \\
\bottomrule
\end{tabular}
\end{table}

\begin{table}[h]
  \caption{\textbf{All configurations on Cube.} Success rate (\%) by goal distance $t$, with the tolerance at its measured value
  $\tau{=}0.794$, on fixed populations in which the block moves at least $8$\,cm. Mean over eight evaluation seeds with its standard error. Rows of the full layer are in \textbf{bold}; indented rows are its
  variants and controls (\Cref{app:variants}).}
  \label{tab:full-cube}
  \centering\footnotesize\setlength{\tabcolsep}{2.5pt}
\begin{tabular}{@{}llrrrrr@{}}
\toprule
Executor & Configuration & $t=25$ & $t=50$ & $t=75$ & $t=100$ & $t=150$ \\
\midrule
\multirow{6}{*}{CEM (LeWM)} & vanilla & 60.7\,{\scriptsize$\pm$0.4} & 38.4\,{\scriptsize$\pm$0.7} & 43.8\,{\scriptsize$\pm$0.5} & 35.1\,{\scriptsize$\pm$0.4} & 20.3\,{\scriptsize$\pm$0.7} \\
 & drafter, every-step (S=10) & 59.2\,{\scriptsize$\pm$0.8} & 43.4\,{\scriptsize$\pm$0.7} & 33.6\,{\scriptsize$\pm$1.0} & 36.6\,{\scriptsize$\pm$0.9} & 26.0\,{\scriptsize$\pm$1.6} \\
 & blind chain & 69.4\,{\scriptsize$\pm$1.0} & 50.2\,{\scriptsize$\pm$0.8} & 38.1\,{\scriptsize$\pm$1.0} & 38.2\,{\scriptsize$\pm$0.9} & 32.4\,{\scriptsize$\pm$1.2} \\
 & accept rule & 66.0\,{\scriptsize$\pm$1.8} & 46.9\,{\scriptsize$\pm$0.9} & 34.6\,{\scriptsize$\pm$1.1} & 36.4\,{\scriptsize$\pm$0.8} & 26.8\,{\scriptsize$\pm$1.0} \\
 & \textbf{full (accept rule + arbiter)} & \textbf{66.4\,{\scriptsize$\pm$0.6}} & \textbf{45.4\,{\scriptsize$\pm$1.1}} & \textbf{49.7\,{\scriptsize$\pm$0.8}} & \textbf{41.3\,{\scriptsize$\pm$0.7}} & \textbf{26.1\,{\scriptsize$\pm$0.8}} \\
 & \quad $\tau_{\mathrm{r}}{=}0.10$ & 66.6\,{\scriptsize$\pm$1.1} & 49.9\,{\scriptsize$\pm$0.7} & 48.4\,{\scriptsize$\pm$0.9} & 40.6\,{\scriptsize$\pm$0.9} & 26.7\,{\scriptsize$\pm$1.5} \\
\midrule
\multirow{8}{*}{GC-IDM} & vanilla & 71.5\,{\scriptsize$\pm$0.4} & 44.6\,{\scriptsize$\pm$0.3} & 49.0\,{\scriptsize$\pm$0.3} & 49.9\,{\scriptsize$\pm$0.3} & 31.6\,{\scriptsize$\pm$0.7} \\
 & drafter, every-step & 74.9\,{\scriptsize$\pm$0.9} & 66.1\,{\scriptsize$\pm$1.1} & 62.6\,{\scriptsize$\pm$0.7} & 71.2\,{\scriptsize$\pm$0.8} & 51.2\,{\scriptsize$\pm$0.9} \\
 & blind chain & 80.7\,{\scriptsize$\pm$0.9} & 71.2\,{\scriptsize$\pm$0.6} & 65.0\,{\scriptsize$\pm$0.3} & 70.1\,{\scriptsize$\pm$0.9} & 51.1\,{\scriptsize$\pm$1.0} \\
 & accept rule & 81.4\,{\scriptsize$\pm$0.3} & 70.3\,{\scriptsize$\pm$0.9} & 64.2\,{\scriptsize$\pm$0.7} & 71.7\,{\scriptsize$\pm$0.6} & 49.5\,{\scriptsize$\pm$1.1} \\
 & \textbf{full (accept rule + arbiter)} & \textbf{76.7\,{\scriptsize$\pm$0.6}} & \textbf{52.7\,{\scriptsize$\pm$0.5}} & \textbf{50.9\,{\scriptsize$\pm$0.6}} & \textbf{63.1\,{\scriptsize$\pm$0.8}} & \textbf{45.5\,{\scriptsize$\pm$0.8}} \\
 & \quad executor as probe & 75.2\,{\scriptsize$\pm$0.2} & 48.0\,{\scriptsize$\pm$0.5} & 51.0\,{\scriptsize$\pm$0.1} & 53.2\,{\scriptsize$\pm$0.3} & 33.1\,{\scriptsize$\pm$0.3} \\
 & \quad $\tau_{\mathrm{r}}{=}0.10$ & 80.9\,{\scriptsize$\pm$0.7} & 65.4\,{\scriptsize$\pm$0.9} & 52.5\,{\scriptsize$\pm$0.5} & 66.9\,{\scriptsize$\pm$0.5} & 50.3\,{\scriptsize$\pm$1.3} \\
 & \quad executor as probe, $\tau_{\mathrm{r}}{=}0.10$ & 81.0\,{\scriptsize$\pm$0.7} & 71.4\,{\scriptsize$\pm$1.3} & 64.3\,{\scriptsize$\pm$0.5} & 71.5\,{\scriptsize$\pm$0.8} & 49.8\,{\scriptsize$\pm$0.8} \\
\midrule
\multirow{8}{*}{iCEM} & vanilla & 61.3\,{\scriptsize$\pm$0.4} & 40.4\,{\scriptsize$\pm$0.6} & 46.5\,{\scriptsize$\pm$0.3} & 34.3\,{\scriptsize$\pm$0.5} & 20.4\,{\scriptsize$\pm$0.5} \\
 & drafter, every-step & 65.8\,{\scriptsize$\pm$0.9} & 46.5\,{\scriptsize$\pm$0.8} & 46.3\,{\scriptsize$\pm$0.8} & 35.8\,{\scriptsize$\pm$0.7} & 28.4\,{\scriptsize$\pm$0.7} \\
 & blind chain & 68.0\,{\scriptsize$\pm$0.7} & 48.8\,{\scriptsize$\pm$0.7} & 43.2\,{\scriptsize$\pm$1.0} & 33.8\,{\scriptsize$\pm$0.7} & 31.4\,{\scriptsize$\pm$0.6} \\
 & accept rule & 67.2\,{\scriptsize$\pm$0.6} & 47.9\,{\scriptsize$\pm$0.6} & 41.0\,{\scriptsize$\pm$1.4} & 34.5\,{\scriptsize$\pm$1.1} & 28.6\,{\scriptsize$\pm$0.5} \\
 & \textbf{full (accept rule + arbiter)} & \textbf{62.5\,{\scriptsize$\pm$0.5}} & \textbf{43.9\,{\scriptsize$\pm$0.8}} & \textbf{50.2\,{\scriptsize$\pm$0.5}} & \textbf{32.5\,{\scriptsize$\pm$0.2}} & \textbf{24.4\,{\scriptsize$\pm$0.8}} \\
 & \quad executor as probe & 66.8\,{\scriptsize$\pm$0.5} & 46.2\,{\scriptsize$\pm$0.8} & 51.1\,{\scriptsize$\pm$0.8} & 37.5\,{\scriptsize$\pm$0.8} & 26.2\,{\scriptsize$\pm$0.8} \\
 & \quad $\tau_{\mathrm{r}}{=}0.10$ & 65.6\,{\scriptsize$\pm$0.6} & 49.1\,{\scriptsize$\pm$0.5} & 49.5\,{\scriptsize$\pm$0.4} & 35.9\,{\scriptsize$\pm$0.6} & 27.7\,{\scriptsize$\pm$0.7} \\
 & \quad executor as probe, $\tau_{\mathrm{r}}{=}0.10$ & 72.8\,{\scriptsize$\pm$0.7} & 47.7\,{\scriptsize$\pm$0.6} & 44.1\,{\scriptsize$\pm$0.8} & 33.8\,{\scriptsize$\pm$0.8} & 27.9\,{\scriptsize$\pm$0.9} \\
\midrule
\multirow{8}{*}{MPPI} & vanilla & 41.8\,{\scriptsize$\pm$1.4} & 25.3\,{\scriptsize$\pm$0.7} & 28.1\,{\scriptsize$\pm$1.0} & 20.7\,{\scriptsize$\pm$0.7} & 11.3\,{\scriptsize$\pm$0.6} \\
 & drafter, every-step & 30.4\,{\scriptsize$\pm$1.1} & 25.7\,{\scriptsize$\pm$0.8} & 16.4\,{\scriptsize$\pm$1.1} & 18.5\,{\scriptsize$\pm$1.0} & 11.7\,{\scriptsize$\pm$1.0} \\
 & blind chain & 32.4\,{\scriptsize$\pm$1.1} & 28.1\,{\scriptsize$\pm$1.1} & 16.0\,{\scriptsize$\pm$1.0} & 20.6\,{\scriptsize$\pm$1.2} & 14.1\,{\scriptsize$\pm$0.8} \\
 & accept rule & 32.3\,{\scriptsize$\pm$0.8} & 28.4\,{\scriptsize$\pm$1.2} & 17.0\,{\scriptsize$\pm$0.7} & 20.5\,{\scriptsize$\pm$1.1} & 14.9\,{\scriptsize$\pm$1.2} \\
 & \textbf{full (accept rule + arbiter)} & \textbf{41.8\,{\scriptsize$\pm$1.0}} & \textbf{27.4\,{\scriptsize$\pm$1.4}} & \textbf{29.3\,{\scriptsize$\pm$0.8}} & \textbf{22.0\,{\scriptsize$\pm$0.6}} & \textbf{15.4\,{\scriptsize$\pm$1.2}} \\
 & \quad executor as probe & 42.0\,{\scriptsize$\pm$1.3} & 26.6\,{\scriptsize$\pm$0.8} & 29.1\,{\scriptsize$\pm$1.0} & 21.4\,{\scriptsize$\pm$1.3} & 13.8\,{\scriptsize$\pm$1.1} \\
 & \quad $\tau_{\mathrm{r}}{=}0.10$ & 41.5\,{\scriptsize$\pm$1.1} & 29.3\,{\scriptsize$\pm$0.9} & 28.3\,{\scriptsize$\pm$1.1} & 21.5\,{\scriptsize$\pm$0.7} & 13.5\,{\scriptsize$\pm$0.8} \\
 & \quad executor as probe, $\tau_{\mathrm{r}}{=}0.10$ & 42.2\,{\scriptsize$\pm$1.8} & 27.9\,{\scriptsize$\pm$0.7} & 28.5\,{\scriptsize$\pm$1.2} & 22.2\,{\scriptsize$\pm$0.8} & 14.1\,{\scriptsize$\pm$1.0} \\
\midrule
\multirow{8}{*}{Gradient (AdamW)} & vanilla & 60.7\,{\scriptsize$\pm$0.6} & 36.0\,{\scriptsize$\pm$0.7} & 46.0\,{\scriptsize$\pm$0.6} & 35.8\,{\scriptsize$\pm$0.7} & 26.9\,{\scriptsize$\pm$1.2} \\
 & drafter, every-step & 49.0\,{\scriptsize$\pm$1.6} & 41.7\,{\scriptsize$\pm$1.3} & 32.1\,{\scriptsize$\pm$0.6} & 33.0\,{\scriptsize$\pm$1.1} & 24.5\,{\scriptsize$\pm$1.0} \\
 & blind chain & 56.7\,{\scriptsize$\pm$1.5} & 44.3\,{\scriptsize$\pm$1.3} & 33.6\,{\scriptsize$\pm$0.8} & 33.0\,{\scriptsize$\pm$1.1} & 28.0\,{\scriptsize$\pm$0.8} \\
 & accept rule & 55.0\,{\scriptsize$\pm$1.5} & 43.1\,{\scriptsize$\pm$0.9} & 31.8\,{\scriptsize$\pm$0.9} & 33.5\,{\scriptsize$\pm$0.9} & 26.3\,{\scriptsize$\pm$1.1} \\
 & \textbf{full (accept rule + arbiter)} & \textbf{61.5\,{\scriptsize$\pm$0.8}} & \textbf{39.3\,{\scriptsize$\pm$0.6}} & \textbf{48.9\,{\scriptsize$\pm$0.6}} & \textbf{39.2\,{\scriptsize$\pm$0.6}} & \textbf{24.4\,{\scriptsize$\pm$0.4}} \\
 & \quad executor as probe & 61.6\,{\scriptsize$\pm$0.3} & 39.2\,{\scriptsize$\pm$0.5} & 50.1\,{\scriptsize$\pm$0.6} & 39.9\,{\scriptsize$\pm$0.6} & 25.0\,{\scriptsize$\pm$0.8} \\
 & \quad $\tau_{\mathrm{r}}{=}0.10$ & 61.6\,{\scriptsize$\pm$0.8} & 45.0\,{\scriptsize$\pm$0.6} & 45.8\,{\scriptsize$\pm$1.2} & 38.2\,{\scriptsize$\pm$0.7} & 25.1\,{\scriptsize$\pm$1.4} \\
 & \quad executor as probe, $\tau_{\mathrm{r}}{=}0.10$ & 65.3\,{\scriptsize$\pm$1.5} & 46.0\,{\scriptsize$\pm$0.8} & 45.4\,{\scriptsize$\pm$0.8} & 35.5\,{\scriptsize$\pm$0.7} & 26.9\,{\scriptsize$\pm$0.8} \\
\bottomrule
\end{tabular}
\end{table}

\begin{table}[h]
  \caption{\textbf{All configurations on Two-Room.} Success rate (\%) by goal distance $t$, with the accept rule's tolerance at its
  measured value $\tau{=}0.127$ and the arbiter's at $\tau_{\mathrm{r}}{=}1.323$. Mean over eight evaluation seeds with its standard error. Rows of the full layer are in \textbf{bold}; indented rows are its
  variants and controls (\Cref{app:variants}).}
  \label{tab:full-tworoom}
  \centering\footnotesize\setlength{\tabcolsep}{4pt}
\begin{tabular}{@{}llrrr@{}}
\toprule
Executor & Configuration & $t=25$ & $t=50$ & $t=75$ \\
\midrule
\multirow{6}{*}{CEM (LeWM)} & vanilla & 78.3\,{\scriptsize$\pm$2.5} & 60.7\,{\scriptsize$\pm$1.5} & 42.2\,{\scriptsize$\pm$2.6} \\
 & drafter, every-step (S=10) & 67.4\,{\scriptsize$\pm$1.8} & 68.6\,{\scriptsize$\pm$2.0} & 56.5\,{\scriptsize$\pm$1.1} \\
 & blind chain & 65.4\,{\scriptsize$\pm$1.8} & 55.1\,{\scriptsize$\pm$2.4} & 47.7\,{\scriptsize$\pm$2.4} \\
 & accept rule & 68.2\,{\scriptsize$\pm$1.8} & 61.5\,{\scriptsize$\pm$2.2} & 53.9\,{\scriptsize$\pm$2.4} \\
 & \textbf{full (accept rule + arbiter)} & \textbf{75.2\,{\scriptsize$\pm$3.1}} & \textbf{69.5\,{\scriptsize$\pm$1.4}} & \textbf{64.1\,{\scriptsize$\pm$3.0}} \\
 & \quad $\tau_{\mathrm{r}}{=}0.10$ & 68.2\,{\scriptsize$\pm$1.8} & 61.5\,{\scriptsize$\pm$2.2} & 53.9\,{\scriptsize$\pm$2.4} \\
\midrule
\multirow{8}{*}{GC-IDM} & vanilla & 100.0\,{\scriptsize$\pm$0.0} & 100.0\,{\scriptsize$\pm$0.0} & 100.0\,{\scriptsize$\pm$0.0} \\
 & drafter, every-step & 99.4\,{\scriptsize$\pm$0.4} & 99.8\,{\scriptsize$\pm$0.2} & 100.0\,{\scriptsize$\pm$0.0} \\
 & blind chain & 97.8\,{\scriptsize$\pm$0.7} & 96.7\,{\scriptsize$\pm$0.8} & 96.7\,{\scriptsize$\pm$0.9} \\
 & accept rule & 98.8\,{\scriptsize$\pm$0.3} & 97.7\,{\scriptsize$\pm$0.9} & 98.6\,{\scriptsize$\pm$0.5} \\
 & \textbf{full (accept rule + arbiter)} & \textbf{100.0\,{\scriptsize$\pm$0.0}} & \textbf{100.0\,{\scriptsize$\pm$0.0}} & \textbf{100.0\,{\scriptsize$\pm$0.0}} \\
 & \quad executor as probe & 100.0\,{\scriptsize$\pm$0.0} & 99.8\,{\scriptsize$\pm$0.2} & 100.0\,{\scriptsize$\pm$0.0} \\
 & \quad $\tau_{\mathrm{r}}{=}0.10$ & 99.0\,{\scriptsize$\pm$0.4} & 99.0\,{\scriptsize$\pm$0.4} & 99.0\,{\scriptsize$\pm$0.4} \\
 & \quad executor as probe, $\tau_{\mathrm{r}}{=}0.10$ & 98.8\,{\scriptsize$\pm$0.3} & 97.7\,{\scriptsize$\pm$0.9} & 98.6\,{\scriptsize$\pm$0.5} \\
\midrule
\multirow{8}{*}{iCEM} & vanilla & 80.5\,{\scriptsize$\pm$1.9} & 60.9\,{\scriptsize$\pm$2.0} & 40.4\,{\scriptsize$\pm$2.7} \\
 & drafter, every-step & 79.7\,{\scriptsize$\pm$1.6} & 84.8\,{\scriptsize$\pm$1.9} & 81.8\,{\scriptsize$\pm$1.1} \\
 & blind chain & 70.5\,{\scriptsize$\pm$1.7} & 70.9\,{\scriptsize$\pm$1.5} & 73.6\,{\scriptsize$\pm$1.3} \\
 & accept rule & 76.2\,{\scriptsize$\pm$2.0} & 82.4\,{\scriptsize$\pm$2.2} & 79.9\,{\scriptsize$\pm$1.4} \\
 & \textbf{full (accept rule + arbiter)} & \textbf{85.7\,{\scriptsize$\pm$1.7}} & \textbf{82.2\,{\scriptsize$\pm$1.5}} & \textbf{76.4\,{\scriptsize$\pm$0.8}} \\
 & \quad executor as probe & 85.9\,{\scriptsize$\pm$1.5} & 82.2\,{\scriptsize$\pm$2.2} & 80.7\,{\scriptsize$\pm$1.9} \\
 & \quad $\tau_{\mathrm{r}}{=}0.10$ & 76.2\,{\scriptsize$\pm$2.0} & 82.4\,{\scriptsize$\pm$2.2} & 79.9\,{\scriptsize$\pm$1.4} \\
 & \quad executor as probe, $\tau_{\mathrm{r}}{=}0.10$ & 76.2\,{\scriptsize$\pm$2.0} & 82.4\,{\scriptsize$\pm$2.2} & 79.9\,{\scriptsize$\pm$1.4} \\
\midrule
\multirow{8}{*}{MPPI} & vanilla & 50.2\,{\scriptsize$\pm$1.3} & 45.9\,{\scriptsize$\pm$2.1} & 33.0\,{\scriptsize$\pm$2.0} \\
 & drafter, every-step & 46.7\,{\scriptsize$\pm$1.3} & 35.4\,{\scriptsize$\pm$2.2} & 24.2\,{\scriptsize$\pm$3.0} \\
 & blind chain & 45.9\,{\scriptsize$\pm$2.3} & 28.3\,{\scriptsize$\pm$2.5} & 21.5\,{\scriptsize$\pm$1.6} \\
 & accept rule & 47.5\,{\scriptsize$\pm$1.4} & 32.6\,{\scriptsize$\pm$1.5} & 23.8\,{\scriptsize$\pm$2.5} \\
 & \textbf{full (accept rule + arbiter)} & \textbf{52.5\,{\scriptsize$\pm$2.1}} & \textbf{42.4\,{\scriptsize$\pm$1.4}} & \textbf{35.5\,{\scriptsize$\pm$2.2}} \\
 & \quad executor as probe & 53.1\,{\scriptsize$\pm$2.2} & 44.9\,{\scriptsize$\pm$1.7} & 32.8\,{\scriptsize$\pm$1.1} \\
 & \quad $\tau_{\mathrm{r}}{=}0.10$ & 47.5\,{\scriptsize$\pm$1.4} & 32.6\,{\scriptsize$\pm$1.5} & 23.8\,{\scriptsize$\pm$2.5} \\
 & \quad executor as probe, $\tau_{\mathrm{r}}{=}0.10$ & 47.5\,{\scriptsize$\pm$1.4} & 32.6\,{\scriptsize$\pm$1.5} & 23.8\,{\scriptsize$\pm$2.5} \\
\midrule
\multirow{8}{*}{Gradient (AdamW)} & vanilla & 84.2\,{\scriptsize$\pm$1.2} & 64.3\,{\scriptsize$\pm$2.8} & 43.9\,{\scriptsize$\pm$2.0} \\
 & drafter, every-step & 72.1\,{\scriptsize$\pm$1.8} & 70.3\,{\scriptsize$\pm$1.6} & 64.3\,{\scriptsize$\pm$1.5} \\
 & blind chain & 71.9\,{\scriptsize$\pm$1.5} & 57.8\,{\scriptsize$\pm$2.1} & 53.3\,{\scriptsize$\pm$1.7} \\
 & accept rule & 72.7\,{\scriptsize$\pm$2.1} & 66.4\,{\scriptsize$\pm$1.6} & 60.0\,{\scriptsize$\pm$1.2} \\
 & \textbf{full (accept rule + arbiter)} & \textbf{82.0\,{\scriptsize$\pm$1.8}} & \textbf{72.8\,{\scriptsize$\pm$1.8}} & \textbf{60.0\,{\scriptsize$\pm$2.5}} \\
 & \quad executor as probe & 83.6\,{\scriptsize$\pm$1.2} & 72.5\,{\scriptsize$\pm$1.6} & 56.0\,{\scriptsize$\pm$3.0} \\
 & \quad $\tau_{\mathrm{r}}{=}0.10$ & 72.7\,{\scriptsize$\pm$2.1} & 66.4\,{\scriptsize$\pm$1.6} & 60.0\,{\scriptsize$\pm$1.2} \\
 & \quad executor as probe, $\tau_{\mathrm{r}}{=}0.10$ & 72.7\,{\scriptsize$\pm$2.1} & 66.4\,{\scriptsize$\pm$1.6} & 60.0\,{\scriptsize$\pm$1.2} \\
\bottomrule
\end{tabular}
\end{table}

\clearpage
\section{Calibrated constants}
\label{app:constants}
All constants of this section were fixed by offline measurements before the batteries that use them ran; no
closed-loop result selected any of them.

\subsection{Tolerance}
\Cref{tab:tolerances} reports the measurement of \Cref{eq:criterion-floor}. The pairs come from different episodes of
each environment's offline dataset (held-out episodes on Reacher), Two-Room's accept rule is measured in the DINOv2 half
of its paired space and its arbiter in LeWM space, where task-equivalent pairs lie almost as far apart as random ones
(median $1.323$ against $1.408$), and the interval is a percentile bootstrap of the median. Every result uses the median, rounded to three
decimals.

An earlier version of our experiments used $\tau{=}0.20$, the first value we had measured (on PushT), in PushT, Reacher
and Cube, and $0.098$ on Two-Room. \Cref{tab:transfer} shows that mean success moves by at most $1.9$ points between
the two, except over GC-IDM on Cube ($3.0$) and iCEM on Two-Room ($4.0$), whereas the call ratio follows the tolerance.

\Cref{tab:tolsens} moves the tolerance to either end of its bootstrap interval and to the value of another equivalence
a user could adopt (PushT's $5^\circ$ success test; the scored block alone on Cube). On Two-Room it moves the arbiter's
tolerance to the readings from pairs within one episode ($1.160$) and from the agent alone ($1.364$). Within the
interval no cell moves by more than $1.8$ points. The alternative readings move PushT and Cube cells by at most $1.5$
points and Two-Room cells by at most $5.2$, and at either Two-Room reading the arbiter still routes $72\%$ of the
$t{=}25$ episodes. \Cref{tab:transfer} reads the Two-Room arbiter against the accept rule's tolerance, under which it
does not act, so its Two-Room columns differ from \Cref{tab:main}, which reads it against $1.323$.

\begin{table}[h]
  \caption{\textbf{Measured tolerance per environment.} The distribution of $\operatorname{rel}(E(o),E(o'))$ over pairs of
  observations from different episodes that the stated equivalence treats as the same state. The tolerance is the
  median; the interval is a percentile bootstrap of the median over the pairs.}
  \label{tab:tolerances}
  \centering\footnotesize\setlength{\tabcolsep}{3pt}
\begin{tabular}{@{}llrrrrl@{}}
\toprule
Environment & Equivalent pairs & pairs & $10\%$ & median $=\tau$ & $90\%$ & $95\%$ interval \\
\midrule
PushT & agent, block within $20$\,px; angle within $20^\circ$ & 458 & 0.036 & \textbf{0.233} & 0.843 & $[0.207,\,0.268]$ \\
Reacher & both joints within $0.05$\,rad & 502 & 0.046 & \textbf{0.106} & 0.153 & $[0.102,\,0.111]$ \\
Cube & block and effector within $0.04$\,m & 512 & 0.418 & \textbf{0.794} & 1.164 & $[0.759,\,0.826]$ \\
Two-Room & agent and target within $16$\,px (DINOv2) & 6000 & 0.058 & \textbf{0.127} & 0.235 & $[0.125,\,0.130]$ \\
 & the same pairs, LeWM (arbiter) & 6000 & 0.691 & \textbf{1.323} & 1.543 & $[1.316,\,1.329]$ \\
\bottomrule
\end{tabular}
\end{table}

\begin{table}[h]
  \caption{\textbf{Transferred against measured tolerance, full layer.} In each pair of columns the left value is served at the
  tolerance of the earlier version of the experiments and the right value at the measured tolerance used throughout
  this paper. On Two-Room both columns read the arbiter against the accept rule's tolerance, under which it does not
  act; \Cref{tab:main} reads it against $1.323$.}
  \label{tab:transfer}
  \centering\footnotesize\setlength{\tabcolsep}{4pt}
\begin{tabular}{@{}lrrrrrrrr@{}}
\toprule
Executor & \multicolumn{2}{c}{PushT} & \multicolumn{2}{c}{Reacher} & \multicolumn{2}{c}{Cube} & \multicolumn{2}{c}{Two-Room} \\
\cmidrule(lr){2-3}\cmidrule(lr){4-5}\cmidrule(lr){6-7}\cmidrule(lr){8-9}
 & $\tau{=}0.20$ & $\tau{=}0.233$ & $\tau{=}0.20$ & $\tau{=}0.106$ & $\tau{=}0.20$ & $\tau{=}0.794$ & $\tau{=}0.098$ & $\tau{=}0.127$ \\
\midrule
\multicolumn{9}{@{}l}{\textit{Full layer, mean success rate (\%) over the goal distances}} \\
CEM (LeWM) & 96.0 & 95.6 & 95.1 & 95.2 & 46.3 & 45.8 & 61.9 & 61.2 \\
GC-IDM & 95.7 & 96.1 & 94.4 & 94.8 & 60.8 & 57.8 & 99.2 & 98.6 \\
iCEM & 92.6 & 92.3 & 96.5 & 96.2 & 44.6 & 42.7 & 83.5 & 79.5 \\
MPPI & 94.5 & 94.1 & 91.6 & 90.9 & 27.0 & 27.2 & 35.9 & 34.6 \\
Gradient (AdamW) & 96.7 & 96.4 & 96.6 & 96.2 & 43.5 & 42.7 & 68.2 & 66.3 \\
\midrule
\multicolumn{9}{@{}l}{\textit{Full layer, call ratio at the longest goal distance}} \\
CEM (LeWM) & 0.65 & 0.58 & 0.76 & 0.91 & 0.99 & 0.53 & 0.96 & 0.88 \\
GC-IDM & 0.77 & 0.73 & 0.45 & 0.78 & 0.94 & 0.53 & 0.76 & 0.71 \\
iCEM & 0.72 & 0.64 & 0.73 & 0.89 & 0.99 & 0.48 & 0.93 & 0.84 \\
MPPI & 0.73 & 0.67 & 0.95 & 0.99 & 0.99 & 0.56 & 0.95 & 0.85 \\
Gradient (AdamW) & 0.67 & 0.60 & 0.86 & 0.96 & 0.99 & 0.53 & 0.94 & 0.85 \\
\bottomrule
\end{tabular}
\end{table}

\subsection{Drafting budget}
The rule of \Cref{sec:calib-k} gives $k{=}3$ on PushT and Cube, where the repeat-draw dispersion steps at $k{=}3$. On
Reacher the dispersion shows no step, so the search executors use $k{=}8$ and GC-IDM $k{=}4$; the paired Two-Room
drafter uses its sampler's default, $k{=}50$. \Cref{tab:kbudget} varies the budget around the served value. One step
below the onset of the plateau the layer fails at long range: at $k{=}2$ on PushT every draft is rejected and success
at $t{=}150$ falls from $93\%$--$97\%$ to $53\%$--$67\%$ over the search executors. Above the onset the budget hardly
matters: at $k{=}4$ and $k{=}8$ no PushT or Cube cell moves by more than $3.1$ points, and on Reacher no cell is more
than $4.7$ points from its served value at any budget from $k{=}2$ to $k{=}16$.

\begin{table}[h]
  \caption{\textbf{Drafting budget.} Success rate (\%) of the full layer, with its call ratio in parentheses, at the shortest and the
  longest goal distance, for budgets $k$ around the served one, which is marked $\ast$. Mean over eight evaluation seeds.}
  \label{tab:kbudget}
  \centering\footnotesize\setlength{\tabcolsep}{4pt}
\begin{tabular}{@{}llrrrr@{}}
\toprule
PushT & $t$ & $k{=}2$ & $k{=}3$ & $k{=}4$ & $k{=}8$ \\
\midrule
\multirow{2}{*}{CEM (LeWM)} & 25 & 98.0\,{\scriptsize(1.00)} & 99.4\,{\scriptsize(0.88)}$^{\ast}$ & 99.6\,{\scriptsize(0.89)} & 99.5\,{\scriptsize(0.87)} \\
 & 150 & 60.1\,{\scriptsize(1.00)} & 97.1\,{\scriptsize(0.58)}$^{\ast}$ & 97.3\,{\scriptsize(0.52)} & 97.9\,{\scriptsize(0.50)} \\
\multirow{2}{*}{GC-IDM} & 25 & 93.5\,{\scriptsize(1.00)} & 99.8\,{\scriptsize(0.84)}$^{\ast}$ & 99.8\,{\scriptsize(0.82)} & 99.9\,{\scriptsize(0.81)} \\
 & 150 & 15.9\,{\scriptsize(1.00)} & 94.2\,{\scriptsize(0.73)}$^{\ast}$ & 96.2\,{\scriptsize(0.70)} & 97.2\,{\scriptsize(0.69)} \\
\multirow{2}{*}{iCEM} & 25 & 96.7\,{\scriptsize(1.00)} & 97.4\,{\scriptsize(0.88)}$^{\ast}$ & 97.3\,{\scriptsize(0.88)} & 97.3\,{\scriptsize(0.88)} \\
 & 150 & 53.3\,{\scriptsize(1.00)} & 93.1\,{\scriptsize(0.64)}$^{\ast}$ & 95.1\,{\scriptsize(0.59)} & 96.2\,{\scriptsize(0.57)} \\
\multirow{2}{*}{MPPI} & 25 & 94.0\,{\scriptsize(1.00)} & 97.1\,{\scriptsize(0.91)}$^{\ast}$ & 96.7\,{\scriptsize(0.91)} & 96.8\,{\scriptsize(0.90)} \\
 & 150 & 58.2\,{\scriptsize(1.00)} & 94.4\,{\scriptsize(0.67)}$^{\ast}$ & 96.1\,{\scriptsize(0.60)} & 97.1\,{\scriptsize(0.58)} \\
\multirow{2}{*}{Gradient (AdamW)} & 25 & 98.7\,{\scriptsize(1.00)} & 99.2\,{\scriptsize(0.90)}$^{\ast}$ & 99.4\,{\scriptsize(0.89)} & 99.1\,{\scriptsize(0.88)} \\
 & 150 & 67.0\,{\scriptsize(1.00)} & 96.9\,{\scriptsize(0.60)}$^{\ast}$ & 97.6\,{\scriptsize(0.55)} & 98.4\,{\scriptsize(0.53)} \\
\bottomrule
\end{tabular}
\par\vspace{6pt}
\begin{tabular}{@{}llrrrr@{}}
\toprule
Reacher & $t$ & $k{=}2$ & $k{=}4$ & $k{=}8$ & $k{=}16$ \\
\midrule
\multirow{2}{*}{CEM (LeWM)} & 25 & 98.8\,{\scriptsize(1.00)} & 98.9\,{\scriptsize(0.94)} & 98.2\,{\scriptsize(0.92)}$^{\ast}$ & 98.6\,{\scriptsize(0.90)} \\
 & 150 & 88.7\,{\scriptsize(1.00)} & 91.7\,{\scriptsize(0.94)} & 90.9\,{\scriptsize(0.91)}$^{\ast}$ & 90.0\,{\scriptsize(0.90)} \\
\multirow{2}{*}{GC-IDM} & 25 & 97.8\,{\scriptsize(1.00)} & 95.3\,{\scriptsize(0.64)}$^{\ast}$ & 94.6\,{\scriptsize(0.62)} & 94.5\,{\scriptsize(0.61)} \\
 & 150 & 95.2\,{\scriptsize(1.00)} & 95.3\,{\scriptsize(0.78)}$^{\ast}$ & 94.3\,{\scriptsize(0.76)} & 94.0\,{\scriptsize(0.75)} \\
\multirow{2}{*}{iCEM} & 25 & 99.8\,{\scriptsize(1.00)} & 98.7\,{\scriptsize(0.93)} & 98.8\,{\scriptsize(0.93)}$^{\ast}$ & 98.6\,{\scriptsize(0.92)} \\
 & 150 & 89.8\,{\scriptsize(1.00)} & 93.7\,{\scriptsize(0.93)} & 91.9\,{\scriptsize(0.89)}$^{\ast}$ & 91.9\,{\scriptsize(0.89)} \\
\multirow{2}{*}{MPPI} & 25 & 79.6\,{\scriptsize(1.00)} & 82.6\,{\scriptsize(0.99)} & 81.0\,{\scriptsize(0.99)}$^{\ast}$ & 79.8\,{\scriptsize(0.99)} \\
 & 150 & 90.8\,{\scriptsize(1.00)} & 93.3\,{\scriptsize(0.99)} & 92.8\,{\scriptsize(0.99)}$^{\ast}$ & 93.0\,{\scriptsize(0.99)} \\
\multirow{2}{*}{Gradient (AdamW)} & 25 & 96.8\,{\scriptsize(1.00)} & 96.9\,{\scriptsize(0.99)} & 96.5\,{\scriptsize(0.94)}$^{\ast}$ & 96.5\,{\scriptsize(0.97)} \\
 & 150 & 88.6\,{\scriptsize(1.00)} & 94.2\,{\scriptsize(0.97)} & 93.3\,{\scriptsize(0.96)}$^{\ast}$ & 93.6\,{\scriptsize(0.96)} \\
\bottomrule
\end{tabular}
\par\vspace{6pt}
\begin{tabular}{@{}llrrrr@{}}
\toprule
Cube & $t$ & $k{=}2$ & $k{=}3$ & $k{=}4$ & $k{=}8$ \\
\midrule
\multirow{2}{*}{CEM (LeWM)} & 25 & 60.8\,{\scriptsize(0.99)} & 66.4\,{\scriptsize(0.77)}$^{\ast}$ & 66.2\,{\scriptsize(0.76)} & 66.3\,{\scriptsize(0.74)} \\
 & 150 & 22.4\,{\scriptsize(1.00)} & 26.1\,{\scriptsize(0.53)}$^{\ast}$ & 26.7\,{\scriptsize(0.52)} & 26.7\,{\scriptsize(0.53)} \\
\multirow{2}{*}{GC-IDM} & 25 & 70.1\,{\scriptsize(0.97)} & 76.7\,{\scriptsize(0.55)}$^{\ast}$ & 77.3\,{\scriptsize(0.55)} & 77.2\,{\scriptsize(0.55)} \\
 & 150 & 32.0\,{\scriptsize(0.97)} & 45.5\,{\scriptsize(0.53)}$^{\ast}$ & 45.5\,{\scriptsize(0.55)} & 48.3\,{\scriptsize(0.57)} \\
\multirow{2}{*}{iCEM} & 25 & 60.5\,{\scriptsize(0.98)} & 62.5\,{\scriptsize(0.74)}$^{\ast}$ & 62.4\,{\scriptsize(0.73)} & 62.7\,{\scriptsize(0.74)} \\
 & 150 & 21.7\,{\scriptsize(1.00)} & 24.4\,{\scriptsize(0.48)}$^{\ast}$ & 24.3\,{\scriptsize(0.51)} & 25.4\,{\scriptsize(0.52)} \\
\multirow{2}{*}{MPPI} & 25 & 41.6\,{\scriptsize(0.99)} & 41.8\,{\scriptsize(0.76)}$^{\ast}$ & 43.3\,{\scriptsize(0.77)} & 42.1\,{\scriptsize(0.77)} \\
 & 150 & 11.7\,{\scriptsize(1.00)} & 15.4\,{\scriptsize(0.56)}$^{\ast}$ & 15.0\,{\scriptsize(0.56)} & 14.2\,{\scriptsize(0.57)} \\
\multirow{2}{*}{Gradient (AdamW)} & 25 & 59.0\,{\scriptsize(0.99)} & 61.5\,{\scriptsize(0.78)}$^{\ast}$ & 62.0\,{\scriptsize(0.76)} & 62.9\,{\scriptsize(0.79)} \\
 & 150 & 19.1\,{\scriptsize(1.00)} & 24.4\,{\scriptsize(0.53)}$^{\ast}$ & 26.3\,{\scriptsize(0.53)} & 25.4\,{\scriptsize(0.53)} \\
\bottomrule
\end{tabular}
\end{table}

\subsection{Drafter training seed}
Every table uses one drafter checkpoint per environment, trained with seed $42$. \Cref{tab:dseeds} repeats the full
layer on PushT and Reacher with drafters trained with seeds $1$ and $2$ under the same recipe; Cube and Two-Room have
one checkpoint. No cell moves by more than $2.1$ points.

\begin{table}[h]
  \caption{\textbf{Drafter training seeds.} Success rate (\%) of the full layer with the drafter of every other table (seed
  $42$) and with two further drafters, mean over eight evaluation seeds with its standard error.}
  \label{tab:dseeds}
  \centering\footnotesize\setlength{\tabcolsep}{4pt}
\begin{tabular}{@{}llrrrrr@{}}
\toprule
PushT & drafter seed & $t{=}25$ & $t{=}50$ & $t{=}75$ & $t{=}100$ & $t{=}150$ \\
\midrule
\multirow{3}{*}{CEM (LeWM)} & 42 & 99.4\,{\scriptsize$\pm$0.1} & 93.1\,{\scriptsize$\pm$0.8} & 94.9\,{\scriptsize$\pm$0.5} & 93.8\,{\scriptsize$\pm$0.5} & 97.1\,{\scriptsize$\pm$0.5} \\
 & 1 & 99.3\,{\scriptsize$\pm$0.2} & 93.8\,{\scriptsize$\pm$0.6} & 94.3\,{\scriptsize$\pm$0.5} & 94.9\,{\scriptsize$\pm$0.5} & 98.0\,{\scriptsize$\pm$0.3} \\
 & 2 & 99.2\,{\scriptsize$\pm$0.1} & 93.1\,{\scriptsize$\pm$0.3} & 93.9\,{\scriptsize$\pm$0.3} & 94.8\,{\scriptsize$\pm$0.4} & 97.9\,{\scriptsize$\pm$0.3} \\
\midrule
\multirow{3}{*}{GC-IDM} & 42 & 99.8\,{\scriptsize$\pm$0.1} & 96.1\,{\scriptsize$\pm$0.4} & 94.9\,{\scriptsize$\pm$0.3} & 95.5\,{\scriptsize$\pm$0.3} & 94.2\,{\scriptsize$\pm$0.3} \\
 & 1 & 99.9\,{\scriptsize$\pm$0.1} & 97.0\,{\scriptsize$\pm$0.3} & 96.9\,{\scriptsize$\pm$0.2} & 96.1\,{\scriptsize$\pm$0.4} & 95.2\,{\scriptsize$\pm$0.4} \\
 & 2 & 99.8\,{\scriptsize$\pm$0.1} & 96.0\,{\scriptsize$\pm$0.3} & 95.7\,{\scriptsize$\pm$0.2} & 95.5\,{\scriptsize$\pm$0.2} & 94.6\,{\scriptsize$\pm$0.3} \\
\midrule
\multirow{3}{*}{iCEM} & 42 & 97.4\,{\scriptsize$\pm$0.2} & 89.7\,{\scriptsize$\pm$0.8} & 91.0\,{\scriptsize$\pm$0.5} & 90.4\,{\scriptsize$\pm$0.4} & 93.1\,{\scriptsize$\pm$0.4} \\
 & 1 & 97.3\,{\scriptsize$\pm$0.1} & 90.4\,{\scriptsize$\pm$0.4} & 90.9\,{\scriptsize$\pm$0.4} & 91.9\,{\scriptsize$\pm$0.6} & 94.9\,{\scriptsize$\pm$0.3} \\
 & 2 & 97.3\,{\scriptsize$\pm$0.3} & 91.3\,{\scriptsize$\pm$0.6} & 91.5\,{\scriptsize$\pm$0.5} & 91.9\,{\scriptsize$\pm$0.2} & 94.0\,{\scriptsize$\pm$0.4} \\
\midrule
\multirow{3}{*}{MPPI} & 42 & 97.1\,{\scriptsize$\pm$0.4} & 92.1\,{\scriptsize$\pm$0.5} & 92.4\,{\scriptsize$\pm$0.6} & 94.5\,{\scriptsize$\pm$0.7} & 94.4\,{\scriptsize$\pm$0.4} \\
 & 1 & 96.8\,{\scriptsize$\pm$0.2} & 92.5\,{\scriptsize$\pm$0.4} & 93.6\,{\scriptsize$\pm$0.7} & 95.1\,{\scriptsize$\pm$0.4} & 96.5\,{\scriptsize$\pm$0.3} \\
 & 2 & 97.1\,{\scriptsize$\pm$0.3} & 91.5\,{\scriptsize$\pm$0.4} & 93.1\,{\scriptsize$\pm$0.5} & 95.4\,{\scriptsize$\pm$0.5} & 95.2\,{\scriptsize$\pm$0.4} \\
\midrule
\multirow{3}{*}{Gradient (AdamW)} & 42 & 99.2\,{\scriptsize$\pm$0.2} & 94.9\,{\scriptsize$\pm$0.2} & 95.6\,{\scriptsize$\pm$0.4} & 95.4\,{\scriptsize$\pm$0.3} & 96.9\,{\scriptsize$\pm$0.4} \\
 & 1 & 99.1\,{\scriptsize$\pm$0.2} & 95.2\,{\scriptsize$\pm$0.5} & 94.7\,{\scriptsize$\pm$0.5} & 96.6\,{\scriptsize$\pm$0.5} & 97.9\,{\scriptsize$\pm$0.2} \\
 & 2 & 99.0\,{\scriptsize$\pm$0.2} & 95.4\,{\scriptsize$\pm$0.5} & 95.3\,{\scriptsize$\pm$0.5} & 95.5\,{\scriptsize$\pm$0.4} & 97.4\,{\scriptsize$\pm$0.2} \\
\bottomrule
\end{tabular}
\par\vspace{6pt}
\begin{tabular}{@{}llrrrr@{}}
\toprule
Reacher & drafter seed & $t{=}25$ & $t{=}50$ & $t{=}100$ & $t{=}150$ \\
\midrule
\multirow{3}{*}{CEM (LeWM)} & 42 & 98.2\,{\scriptsize$\pm$0.4} & 97.6\,{\scriptsize$\pm$0.3} & 94.0\,{\scriptsize$\pm$0.5} & 90.9\,{\scriptsize$\pm$0.6} \\
 & 1 & 98.9\,{\scriptsize$\pm$0.3} & 98.6\,{\scriptsize$\pm$0.1} & 94.6\,{\scriptsize$\pm$0.7} & 91.6\,{\scriptsize$\pm$0.8} \\
 & 2 & 98.3\,{\scriptsize$\pm$0.7} & 98.0\,{\scriptsize$\pm$0.7} & 93.8\,{\scriptsize$\pm$0.7} & 89.7\,{\scriptsize$\pm$0.7} \\
\midrule
\multirow{3}{*}{GC-IDM} & 42 & 95.3\,{\scriptsize$\pm$0.4} & 93.5\,{\scriptsize$\pm$0.6} & 95.0\,{\scriptsize$\pm$0.4} & 95.3\,{\scriptsize$\pm$0.5} \\
 & 1 & 95.0\,{\scriptsize$\pm$0.4} & 94.1\,{\scriptsize$\pm$0.7} & 96.6\,{\scriptsize$\pm$0.3} & 94.9\,{\scriptsize$\pm$0.3} \\
 & 2 & 94.2\,{\scriptsize$\pm$0.3} & 92.1\,{\scriptsize$\pm$0.5} & 95.9\,{\scriptsize$\pm$0.4} & 93.9\,{\scriptsize$\pm$0.2} \\
\midrule
\multirow{3}{*}{iCEM} & 42 & 98.8\,{\scriptsize$\pm$0.3} & 98.2\,{\scriptsize$\pm$0.2} & 95.9\,{\scriptsize$\pm$0.4} & 91.9\,{\scriptsize$\pm$0.6} \\
 & 1 & 98.5\,{\scriptsize$\pm$0.4} & 98.5\,{\scriptsize$\pm$0.3} & 96.6\,{\scriptsize$\pm$0.3} & 93.2\,{\scriptsize$\pm$0.4} \\
 & 2 & 98.7\,{\scriptsize$\pm$0.4} & 98.6\,{\scriptsize$\pm$0.2} & 96.6\,{\scriptsize$\pm$0.3} & 91.8\,{\scriptsize$\pm$0.7} \\
\midrule
\multirow{3}{*}{MPPI} & 42 & 81.0\,{\scriptsize$\pm$1.1} & 93.8\,{\scriptsize$\pm$1.1} & 96.2\,{\scriptsize$\pm$0.7} & 92.8\,{\scriptsize$\pm$0.8} \\
 & 1 & 80.1\,{\scriptsize$\pm$1.4} & 95.6\,{\scriptsize$\pm$0.6} & 96.8\,{\scriptsize$\pm$0.6} & 94.0\,{\scriptsize$\pm$0.6} \\
 & 2 & 79.7\,{\scriptsize$\pm$1.8} & 94.5\,{\scriptsize$\pm$0.4} & 95.7\,{\scriptsize$\pm$0.3} & 91.8\,{\scriptsize$\pm$0.6} \\
\midrule
\multirow{3}{*}{Gradient (AdamW)} & 42 & 96.5\,{\scriptsize$\pm$0.5} & 98.8\,{\scriptsize$\pm$0.1} & 96.4\,{\scriptsize$\pm$0.3} & 93.3\,{\scriptsize$\pm$1.0} \\
 & 1 & 96.3\,{\scriptsize$\pm$0.7} & 98.9\,{\scriptsize$\pm$0.3} & 96.8\,{\scriptsize$\pm$0.5} & 93.3\,{\scriptsize$\pm$0.5} \\
 & 2 & 95.1\,{\scriptsize$\pm$0.6} & 99.1\,{\scriptsize$\pm$0.2} & 96.9\,{\scriptsize$\pm$0.7} & 92.3\,{\scriptsize$\pm$0.6} \\
\bottomrule
\end{tabular}
\end{table}

\begin{table}[h]
  \caption{\textbf{Sensitivity of the full layer to the tolerance.} Success rate (\%) with the call ratio in parentheses, at the
  shortest and the longest goal distance. The columns marked lower end and upper end bound the $95\%$ bootstrap
  interval of the measured tolerance; the remaining columns are the other readings of the equivalence described in
  the text. On Two-Room the columns vary the arbiter's tolerance $\tau_{\mathrm{r}}$, measured in LeWM space, with the
  accept rule at $\tau{=}0.127$.}
  \label{tab:tolsens}
  \centering\footnotesize\setlength{\tabcolsep}{4pt}
\begin{tabular}{@{}llrrrr@{}}
\toprule
PushT & $t$ & $\tau{=}0.173$ & $\tau{=}0.207$ & $\tau{=}0.233$ & $\tau{=}0.268$ \\
 & & {\scriptsize $5^\circ$ test} & {\scriptsize lower end} & {\scriptsize measured} & {\scriptsize upper end} \\
\midrule
\multirow{2}{*}{CEM (LeWM)} & 25 & 99.4\,{\scriptsize(0.92)} & 99.3\,{\scriptsize(0.91)} & 99.4\,{\scriptsize(0.88)} & 99.3\,{\scriptsize(0.89)} \\
 & 150 & 96.4\,{\scriptsize(0.73)} & 96.7\,{\scriptsize(0.63)} & 97.1\,{\scriptsize(0.58)} & 96.3\,{\scriptsize(0.53)} \\
\multirow{2}{*}{GC-IDM} & 25 & 99.6\,{\scriptsize(0.91)} & 99.8\,{\scriptsize(0.86)} & 99.8\,{\scriptsize(0.84)} & 100.0\,{\scriptsize(0.82)} \\
 & 150 & 92.9\,{\scriptsize(0.81)} & 93.4\,{\scriptsize(0.76)} & 94.2\,{\scriptsize(0.73)} & 94.4\,{\scriptsize(0.70)} \\
\multirow{2}{*}{iCEM} & 25 & 98.4\,{\scriptsize(0.93)} & 97.8\,{\scriptsize(0.90)} & 97.4\,{\scriptsize(0.88)} & 96.5\,{\scriptsize(0.89)} \\
 & 150 & 92.5\,{\scriptsize(0.81)} & 92.9\,{\scriptsize(0.70)} & 93.1\,{\scriptsize(0.64)} & 93.0\,{\scriptsize(0.57)} \\
\multirow{2}{*}{MPPI} & 25 & 97.1\,{\scriptsize(0.95)} & 97.2\,{\scriptsize(0.92)} & 97.1\,{\scriptsize(0.91)} & 96.9\,{\scriptsize(0.90)} \\
 & 150 & 95.5\,{\scriptsize(0.79)} & 94.4\,{\scriptsize(0.71)} & 94.4\,{\scriptsize(0.67)} & 95.2\,{\scriptsize(0.61)} \\
\multirow{2}{*}{Gradient (AdamW)} & 25 & 99.3\,{\scriptsize(0.93)} & 99.2\,{\scriptsize(0.91)} & 99.2\,{\scriptsize(0.90)} & 99.0\,{\scriptsize(0.89)} \\
 & 150 & 97.5\,{\scriptsize(0.75)} & 97.1\,{\scriptsize(0.66)} & 96.9\,{\scriptsize(0.60)} & 96.6\,{\scriptsize(0.55)} \\
\bottomrule
\end{tabular}
\par\vspace{6pt}
\begin{tabular}{@{}llrrr@{}}
\toprule
Reacher & $t$ & $\tau{=}0.102$ & $\tau{=}0.106$ & $\tau{=}0.111$ \\
 & & {\scriptsize lower end} & {\scriptsize measured} & {\scriptsize upper end} \\
\midrule
\multirow{2}{*}{CEM (LeWM)} & 25 & 98.9\,{\scriptsize(0.94)} & 98.2\,{\scriptsize(0.92)} & 98.8\,{\scriptsize(0.92)} \\
 & 150 & 91.0\,{\scriptsize(0.90)} & 90.9\,{\scriptsize(0.91)} & 90.0\,{\scriptsize(0.90)} \\
\multirow{2}{*}{GC-IDM} & 25 & 93.5\,{\scriptsize(0.65)} & 95.3\,{\scriptsize(0.64)} & 96.0\,{\scriptsize(0.62)} \\
 & 150 & 95.1\,{\scriptsize(0.79)} & 95.3\,{\scriptsize(0.78)} & 95.2\,{\scriptsize(0.76)} \\
\multirow{2}{*}{iCEM} & 25 & 99.2\,{\scriptsize(0.93)} & 98.8\,{\scriptsize(0.93)} & 99.3\,{\scriptsize(0.96)} \\
 & 150 & 92.3\,{\scriptsize(0.89)} & 91.9\,{\scriptsize(0.89)} & 91.5\,{\scriptsize(0.87)} \\
\multirow{2}{*}{MPPI} & 25 & 79.2\,{\scriptsize(0.99)} & 81.0\,{\scriptsize(0.99)} & 80.8\,{\scriptsize(1.00)} \\
 & 150 & 94.1\,{\scriptsize(0.99)} & 92.8\,{\scriptsize(0.99)} & 93.8\,{\scriptsize(0.98)} \\
\multirow{2}{*}{Gradient (AdamW)} & 25 & 95.7\,{\scriptsize(0.98)} & 96.5\,{\scriptsize(0.94)} & 96.4\,{\scriptsize(0.94)} \\
 & 150 & 92.1\,{\scriptsize(0.96)} & 93.3\,{\scriptsize(0.96)} & 93.0\,{\scriptsize(0.95)} \\
\bottomrule
\end{tabular}
\par\vspace{6pt}
\begin{tabular}{@{}llrrrr@{}}
\toprule
Cube & $t$ & $\tau{=}0.759$ & $\tau{=}0.794$ & $\tau{=}0.826$ & $\tau{=}0.967$ \\
 & & {\scriptsize lower end} & {\scriptsize measured} & {\scriptsize upper end} & {\scriptsize block only} \\
\midrule
\multirow{2}{*}{CEM (LeWM)} & 25 & 66.4\,{\scriptsize(0.76)} & 66.4\,{\scriptsize(0.77)} & 66.3\,{\scriptsize(0.75)} & 66.1\,{\scriptsize(0.75)} \\
 & 150 & 26.3\,{\scriptsize(0.54)} & 26.1\,{\scriptsize(0.53)} & 26.1\,{\scriptsize(0.52)} & 25.1\,{\scriptsize(0.49)} \\
\multirow{2}{*}{GC-IDM} & 25 & 76.2\,{\scriptsize(0.56)} & 76.7\,{\scriptsize(0.55)} & 77.0\,{\scriptsize(0.55)} & 76.2\,{\scriptsize(0.56)} \\
 & 150 & 45.7\,{\scriptsize(0.54)} & 45.5\,{\scriptsize(0.53)} & 45.3\,{\scriptsize(0.52)} & 45.4\,{\scriptsize(0.51)} \\
\multirow{2}{*}{iCEM} & 25 & 62.6\,{\scriptsize(0.73)} & 62.5\,{\scriptsize(0.74)} & 62.4\,{\scriptsize(0.72)} & 62.7\,{\scriptsize(0.70)} \\
 & 150 & 24.2\,{\scriptsize(0.50)} & 24.4\,{\scriptsize(0.48)} & 24.9\,{\scriptsize(0.47)} & 24.8\,{\scriptsize(0.45)} \\
\multirow{2}{*}{MPPI} & 25 & 41.9\,{\scriptsize(0.77)} & 41.8\,{\scriptsize(0.76)} & 41.8\,{\scriptsize(0.77)} & 42.3\,{\scriptsize(0.75)} \\
 & 150 & 15.0\,{\scriptsize(0.58)} & 15.4\,{\scriptsize(0.56)} & 14.4\,{\scriptsize(0.55)} & 15.1\,{\scriptsize(0.51)} \\
\multirow{2}{*}{Gradient (AdamW)} & 25 & 61.2\,{\scriptsize(0.76)} & 61.5\,{\scriptsize(0.78)} & 61.5\,{\scriptsize(0.78)} & 61.6\,{\scriptsize(0.77)} \\
 & 150 & 24.6\,{\scriptsize(0.53)} & 24.4\,{\scriptsize(0.53)} & 24.0\,{\scriptsize(0.52)} & 22.9\,{\scriptsize(0.48)} \\
\bottomrule
\end{tabular}
\par\vspace{6pt}
\begin{tabular}{@{}llrrr@{}}
\toprule
Two-Room & $t$ & $\tau_{\mathrm{r}}{=}1.160$ & $\tau_{\mathrm{r}}{=}1.323$ & $\tau_{\mathrm{r}}{=}1.364$ \\
 & & {\scriptsize same episode} & {\scriptsize measured} & {\scriptsize agent only} \\
\midrule
\multirow{2}{*}{CEM (LeWM)} & 25 & 76.0\,{\scriptsize(0.94)} & 75.2\,{\scriptsize(0.95)} & 75.2\,{\scriptsize(0.95)} \\
 & 75 & 60.9\,{\scriptsize(0.88)} & 64.1\,{\scriptsize(0.88)} & 60.4\,{\scriptsize(0.89)} \\
\multirow{2}{*}{GC-IDM} & 25 & 100.0\,{\scriptsize(1.00)} & 100.0\,{\scriptsize(1.00)} & 100.0\,{\scriptsize(1.00)} \\
 & 75 & 100.0\,{\scriptsize(1.00)} & 100.0\,{\scriptsize(1.00)} & 100.0\,{\scriptsize(1.00)} \\
\multirow{2}{*}{iCEM} & 25 & 86.1\,{\scriptsize(0.93)} & 85.7\,{\scriptsize(0.93)} & 85.7\,{\scriptsize(0.93)} \\
 & 75 & 76.8\,{\scriptsize(0.86)} & 76.4\,{\scriptsize(0.87)} & 74.2\,{\scriptsize(0.88)} \\
\multirow{2}{*}{MPPI} & 25 & 53.3\,{\scriptsize(0.88)} & 52.5\,{\scriptsize(0.88)} & 52.5\,{\scriptsize(0.88)} \\
 & 75 & 30.9\,{\scriptsize(0.86)} & 35.5\,{\scriptsize(0.86)} & 35.9\,{\scriptsize(0.87)} \\
\multirow{2}{*}{Gradient (AdamW)} & 25 & 81.8\,{\scriptsize(0.94)} & 82.0\,{\scriptsize(0.94)} & 82.0\,{\scriptsize(0.94)} \\
 & 75 & 65.2\,{\scriptsize(0.85)} & 60.0\,{\scriptsize(0.86)} & 61.1\,{\scriptsize(0.86)} \\
\bottomrule
\end{tabular}
\end{table}

\clearpage
\section{The two ends of the range}
\label{app:range}
\Cref{tab:range} reports every configuration at the shortest and the longest goal distance of each environment;
\Cref{fig:env-distance}(b) plots its PushT and Reacher columns for the vanilla executor and the full layer, and
\Cref{sec:results-range} discusses the short and the long horizon. \Cref{tab:long} splits the goal distances into short
($t{\le}50$) and long ($t{\ge}75$); its long-range result, that the same seventeen pairs rise beyond two pooled standard
errors, holds equally over $t{>}25$, the distances beyond the vanilla executor's twenty-five-step lookahead.
\begin{table}[h]
  \caption{\textbf{The two ends of the range.} Success rate (\%) at the shortest and the longest goal
  distance of each environment, for every executor and configuration. The full row is green
  where it beats the vanilla executor by more than two pooled standard errors and red where
  it loses by more; bold marks the best configuration in each block and column. All
  distances, with standard errors, are in \Cref{app:full}.}
  \label{tab:range}
  \centering
  \footnotesize\setlength{\tabcolsep}{2.2pt}
\begin{tabular}{@{}llrrrrrrrr@{}}
\toprule
Executor & Configuration & \multicolumn{2}{c}{PushT} & \multicolumn{2}{c}{Reacher} & \multicolumn{2}{c}{Cube} & \multicolumn{2}{c}{Two-Room} \\
\cmidrule(lr){3-4}\cmidrule(lr){5-6}\cmidrule(lr){7-8}\cmidrule(lr){9-10}
 & & $t{=}25$ & $t{=}150$ & $t{=}25$ & $t{=}150$ & $t{=}25$ & $t{=}150$ & $t{=}25$ & $t{=}75$ \\
\midrule
\multirow{5}{*}{CEM (LeWM)} & vanilla & 96.4 & 3.3 & 95.7 & 69.6 & 60.7 & 20.3 & \textbf{78.3} & 42.2 \\
 & + drafter (every-step) & 99.2 & 95.8 & 65.2 & 92.7 & 59.2 & 26.0 & 67.4 & 56.5 \\
 & + drafter, blind chain & 98.5 & 94.9 & 50.5 & 86.2 & \textbf{69.4} & \textbf{32.4} & 65.4 & 47.7 \\
 & + drafter, accept rule & 98.8 & \textbf{97.7} & 62.8 & \textbf{93.1} & 66.0 & 26.8 & 68.2 & 53.9 \\
 & \textbf{\method{} (full)} & \cellcolor{winbg}\textbf{99.4} & \cellcolor{winbg}97.1 & \cellcolor{winbg}\textbf{98.2} & \cellcolor{winbg}90.9 & \cellcolor{winbg}66.4 & \cellcolor{winbg}26.1 & 75.2 & \cellcolor{winbg}\textbf{64.1} \\
\midrule
\multirow{5}{*}{GC-IDM} & vanilla & \textbf{100.0} & 62.7 & \textbf{100.0} & \textbf{97.7} & 71.5 & 31.6 & \textbf{100.0} & \textbf{100.0} \\
 & + drafter (every-step) & 99.3 & 94.9 & 80.6 & 95.3 & 74.9 & \textbf{51.2} & 99.4 & \textbf{100.0} \\
 & + drafter, blind chain & 99.2 & \textbf{95.7} & 54.1 & 93.2 & 80.7 & 51.1 & 97.8 & 96.7 \\
 & + drafter, accept rule & 99.4 & 94.0 & 60.7 & 94.6 & \textbf{81.4} & 49.5 & 98.8 & 98.6 \\
 & \textbf{\method{} (full)} & \cellcolor{losebg}99.8 & \cellcolor{winbg}94.2 & \cellcolor{losebg}95.3 & \cellcolor{losebg}95.3 & \cellcolor{winbg}76.7 & \cellcolor{winbg}45.5 & \textbf{100.0} & \textbf{100.0} \\
\midrule
\multirow{5}{*}{iCEM} & vanilla & 97.6 & 1.8 & 97.4 & 74.1 & 61.3 & 20.4 & 80.5 & 40.4 \\
 & + drafter (every-step) & 99.0 & 92.1 & 61.5 & 93.1 & 65.8 & 28.4 & 79.7 & \textbf{81.8} \\
 & + drafter, blind chain & \textbf{99.0} & 92.6 & 42.8 & 86.9 & \textbf{68.0} & \textbf{31.4} & 70.5 & 73.6 \\
 & + drafter, accept rule & \textbf{99.0} & \textbf{93.9} & 53.0 & \textbf{93.1} & 67.2 & 28.6 & 76.2 & 79.9 \\
 & \textbf{\method{} (full)} & 97.4 & \cellcolor{winbg}93.1 & \cellcolor{winbg}\textbf{98.8} & \cellcolor{winbg}91.9 & 62.5 & \cellcolor{winbg}24.4 & \cellcolor{winbg}\textbf{85.7} & \cellcolor{winbg}76.4 \\
\midrule
\multirow{5}{*}{MPPI} & vanilla & 91.5 & 4.2 & 81.0 & 81.5 & \textbf{41.8} & 11.3 & 50.2 & 33.0 \\
 & + drafter (every-step) & 97.6 & 94.8 & 54.2 & 91.7 & 30.4 & 11.7 & 46.7 & 24.2 \\
 & + drafter, blind chain & 96.4 & 87.1 & 47.8 & 89.2 & 32.4 & 14.1 & 45.9 & 21.5 \\
 & + drafter, accept rule & \textbf{97.7} & \textbf{94.9} & 52.4 & 92.5 & 32.3 & 14.9 & 47.5 & 23.8 \\
 & \textbf{\method{} (full)} & \cellcolor{winbg}97.1 & \cellcolor{winbg}94.4 & \textbf{81.0} & \cellcolor{winbg}\textbf{92.8} & \textbf{41.8} & \cellcolor{winbg}\textbf{15.4} & \textbf{52.5} & \textbf{35.5} \\
\midrule
\multirow{5}{*}{Gradient (AdamW)} & vanilla & 98.1 & 8.8 & \textbf{97.2} & 89.3 & 60.7 & 26.9 & \textbf{84.2} & 43.9 \\
 & + drafter (every-step) & 98.8 & \textbf{96.9} & 66.8 & 93.3 & 49.0 & 24.5 & 72.1 & \textbf{64.3} \\
 & + drafter, blind chain & 98.5 & 95.7 & 52.2 & 89.7 & 56.7 & \textbf{28.0} & 71.9 & 53.3 \\
 & + drafter, accept rule & 98.7 & 96.8 & 63.6 & \textbf{93.5} & 55.0 & 26.3 & 72.7 & 60.0 \\
 & \textbf{\method{} (full)} & \cellcolor{winbg}\textbf{99.2} & \cellcolor{winbg}\textbf{96.9} & 96.5 & \cellcolor{winbg}93.3 & \textbf{61.5} & 24.4 & 82.0 & \cellcolor{winbg}60.0 \\
\bottomrule
\end{tabular}
\end{table}

\section{What limits the lift}
\label{app:bounded}
\subsection{Short-range competence and the lift}
The layer turns one long problem into several short ones, so its lift tracks what the executor can do at short
range. At $t{=}25$ the vanilla search executors solve $91\%$--$98\%$ of PushT and $81\%$--$97\%$ of Reacher episodes but only
$42\%$--$61\%$ of Cube episodes, and under the full layer at the longest distance they reach $93\%$--$97\%$, $91\%$--$93\%$ and
$15\%$--$26\%$ (\Cref{tab:range}). GC-IDM, the strongest short-range executor on Cube, receives the largest lift there, and
on Two-Room the smallest lift goes to MPPI, the weakest executor there at short range. This evidence is correlational.

\subsection{Cutting the executor's search budget}
\Cref{tab:competence} cuts the search budget of CEM and iCEM on PushT and of CEM on Reacher from $300$ samples and $30$
iterations to two samples and one iteration, with the drafter, the episodes and the seeds unchanged. Success under
every-step drafting at $t{=}150$ follows the ten-step planner's success at $t{=}25$ level by level. On PushT the
dependence is steep: over CEM a loss of $20$ points at short range costs $77$ at long range, and at the level that
matches Cube's search executors ($60.9\%$ at $t{=}25$) every-step drafting solves under $1\%$ of the episodes at
$t{=}150$. On Reacher it is shallower, $26.5\%$ at $t{=}150$ where the planner solves $13.4\%$ at $t{=}25$. The
intervention weakens the executors of two other environments, not Cube's own, so its bearing on Cube is an inference.

\begin{table}[h]
  \caption{\textbf{The executor's search budget cut with everything else held fixed.} Success rate (\%) of the vanilla ten-step planner
  at $t{=}25$ and of every-step drafting over the same planner at $t{=}150$ (the two columns of each group), with the drafter, the populations and the seeds
  unchanged. Mean over eight evaluation seeds with its standard error.}
  \label{tab:competence}
  \centering\footnotesize\setlength{\tabcolsep}{3.5pt}
\begin{tabular}{@{}lrrrrrr@{}}
\toprule
Search budget & \multicolumn{2}{c}{PushT, CEM} & \multicolumn{2}{c}{PushT, iCEM} & \multicolumn{2}{c}{Reacher, CEM} \\
\cmidrule(lr){2-3}\cmidrule(lr){4-5}\cmidrule(lr){6-7}
samples $\times$ iterations & $t{=}25$ & $t{=}150$ & $t{=}25$ & $t{=}150$ & $t{=}25$ & $t{=}150$ \\
\midrule
$300 \times 30$ (served) & 95.8\,{\scriptsize$\pm$0.5} & 95.8\,{\scriptsize$\pm$0.6} & 91.2\,{\scriptsize$\pm$0.1} & 92.1\,{\scriptsize$\pm$0.4} & 95.7\,{\scriptsize$\pm$0.3} & 92.7\,{\scriptsize$\pm$0.7} \\
$100 \times 10$ & 94.1\,{\scriptsize$\pm$0.2} & 96.6\,{\scriptsize$\pm$0.4} & 89.8\,{\scriptsize$\pm$0.2} & 90.7\,{\scriptsize$\pm$0.5} & 94.9\,{\scriptsize$\pm$0.3} & 93.1\,{\scriptsize$\pm$0.3} \\
$30 \times 5$ & 88.0\,{\scriptsize$\pm$0.5} & 94.1\,{\scriptsize$\pm$0.2} & 86.6\,{\scriptsize$\pm$0.2} & 88.6\,{\scriptsize$\pm$0.7} & 94.9\,{\scriptsize$\pm$0.3} & 93.4\,{\scriptsize$\pm$0.5} \\
$10 \times 3$ & 81.4\,{\scriptsize$\pm$0.8} & 74.3\,{\scriptsize$\pm$0.5} & 80.6\,{\scriptsize$\pm$0.6} & 62.3\,{\scriptsize$\pm$0.8} & 87.9\,{\scriptsize$\pm$0.5} & 90.9\,{\scriptsize$\pm$0.7} \\
$10 \times 1$ & 75.4\,{\scriptsize$\pm$0.4} & 18.8\,{\scriptsize$\pm$0.8} & 72.8\,{\scriptsize$\pm$0.2} & 12.8\,{\scriptsize$\pm$0.6} & 73.6\,{\scriptsize$\pm$1.1} & 83.6\,{\scriptsize$\pm$0.7} \\
$5 \times 1$ & 66.9\,{\scriptsize$\pm$0.4} & 3.8\,{\scriptsize$\pm$0.2} & 65.7\,{\scriptsize$\pm$0.5} & 3.1\,{\scriptsize$\pm$0.2} & 47.1\,{\scriptsize$\pm$1.3} & 59.6\,{\scriptsize$\pm$1.1} \\
$2 \times 1$ & 60.9\,{\scriptsize$\pm$0.4} & 0.8\,{\scriptsize$\pm$0.3} & 59.3\,{\scriptsize$\pm$0.3} & 0.2\,{\scriptsize$\pm$0.1} & 13.4\,{\scriptsize$\pm$0.9} & 26.5\,{\scriptsize$\pm$1.3} \\
\bottomrule
\end{tabular}
\end{table}

\subsection{Demonstration frames as subgoals}
\Cref{tab:oracle} replaces the drafter by frames of the demonstration that produced the goal, spaced $S{=}10$ steps
apart, served either on a fixed schedule or under the accept rule. Neither is an upper bound on the layer: scheduled
frames run ahead of a lagging executor and trail the drafter by $12$ to $37$ points at PushT $t{=}150$, and frames under
the accept rule stall whenever the executor reaches the region by another path, since nothing re-drafts them from the
achieved state. Two readings survive. On Reacher at $t{=}100$ and $t{=}150$ scheduled frames reach $98\%$--$100\%$ against
the drafter's $92\%$--$95\%$, so the drafter leaves success on the table there. On Cube at $t{=}150$ they stay below
$46\%$, so better subgoals alone would not bring Cube near PushT or Reacher.

\begin{table}[h]
  \caption{\textbf{Demonstration frames as subgoals.} Success rate (\%) of each search executor when vanilla, under every-step
  drafting, and when the drafter is replaced by frames of the demonstration that produced the goal, served either on a fixed
  schedule or under the accept rule. Mean over eight evaluation seeds. Neither demonstration row is an upper bound (see the
  text).}
  \label{tab:oracle}
  \centering\footnotesize\setlength{\tabcolsep}{2.2pt}
\begin{tabular}{@{}llrrrrrrrrr@{}}
\toprule
Executor & Subgoals & \multicolumn{3}{c}{PushT} & \multicolumn{3}{c}{Reacher} & \multicolumn{3}{c}{Cube} \\
\cmidrule(lr){3-5}\cmidrule(lr){6-8}\cmidrule(lr){9-11}
 & & $t{=}50$ & $t{=}100$ & $t{=}150$ & $t{=}50$ & $t{=}100$ & $t{=}150$ & $t{=}50$ & $t{=}100$ & $t{=}150$ \\
\midrule
\multirow{4}{*}{CEM} & none (vanilla) & 50.6 & 13.7 & 3.3 & 93.3 & 81.3 & 69.6 & 38.4 & 35.1 & 20.3 \\
 & drafter, every-step & 95.3 & 94.0 & 95.8 & 88.3 & 95.2 & 92.7 & 43.4 & 36.6 & 26.0 \\
 & demonstration, on schedule & 97.3 & 91.1 & 83.8 & 99.2 & 99.8 & 100.0 & 64.2 & 40.3 & 44.2 \\
 & demonstration, accept rule & 69.6 & 45.5 & 31.5 & 42.5 & 26.0 & 25.2 & 41.3 & 29.9 & 15.7 \\
\midrule
\multirow{4}{*}{iCEM} & none (vanilla) & 47.0 & 11.9 & 1.8 & 96.8 & 82.4 & 74.1 & 40.4 & 34.3 & 20.4 \\
 & drafter, every-step & 92.3 & 88.0 & 92.1 & 83.8 & 93.3 & 93.1 & 46.5 & 35.8 & 28.4 \\
 & demonstration, on schedule & 96.3 & 90.2 & 73.0 & 98.2 & 98.6 & 100.0 & 54.6 & 30.7 & 39.5 \\
 & demonstration, accept rule & 72.6 & 40.8 & 26.1 & 66.1 & 58.3 & 57.7 & 34.0 & 24.7 & 14.0 \\
\midrule
\multirow{4}{*}{MPPI} & none (vanilla) & 51.3 & 12.5 & 4.2 & 90.4 & 83.0 & 81.5 & 25.3 & 20.7 & 11.3 \\
 & drafter, every-step & 93.5 & 94.3 & 94.8 & 76.0 & 93.0 & 91.7 & 25.7 & 18.5 & 11.7 \\
 & demonstration, on schedule & 89.9 & 73.8 & 57.7 & 90.1 & 98.2 & 99.6 & 24.1 & 18.6 & 13.3 \\
 & demonstration, accept rule & 60.2 & 31.8 & 18.4 & 16.0 & 10.6 & 11.6 & 22.4 & 18.4 & 10.2 \\
\midrule
\multirow{4}{*}{Gradient} & none (vanilla) & 72.4 & 21.9 & 8.8 & 94.1 & 92.8 & 89.3 & 36.0 & 35.8 & 26.9 \\
 & drafter, every-step & 95.9 & 94.8 & 96.9 & 88.1 & 95.3 & 93.3 & 41.7 & 33.0 & 24.5 \\
 & demonstration, on schedule & 96.6 & 89.0 & 81.2 & 98.5 & 99.9 & 100.0 & 56.2 & 40.0 & 45.8 \\
 & demonstration, accept rule & 69.0 & 38.2 & 25.1 & 20.0 & 12.1 & 12.4 & 35.9 & 32.4 & 20.8 \\
\bottomrule
\end{tabular}
\end{table}

\section{Beyond \texorpdfstring{$t{=}150$}{t = 150}}
\label{app:beyond}
\begin{figure}[t]
\centering
\begin{tikzpicture}
\begin{groupplot}[
  group style={group size=5 by 1, horizontal sep=0.28cm,
               ylabels at=edge left, yticklabels at=edge left},
  scale only axis, width=2.28cm, height=2.2cm,
  xmin=25, xmax=200, enlarge x limits={abs=12},
  ymin=0, ymax=100, enlarge y limits={upper, abs=3},
  xtick={25,50,75,100,150,200}, xticklabels={25,{},{},100,{},200},
  ytick={0,25,50,75,100},
  ylabel={success (\%)},
  axis line style={black!40},
  ymajorgrids, grid style={black!10},
  tick label style={font=\footnotesize},
  label style={font=\small},
  title style={font=\small, yshift=-2pt},
  every axis plot/.append style={thick, mark size=1.8pt},
  error bars/error bar style={line width=0.4pt},
  error bars/error mark options={rotate=90, mark size=0.9pt, line width=0.4pt},
  legend columns=2,
  legend style={draw=black!25, font=\footnotesize, inner ysep=1.5pt, nodes={inner ysep=1pt},
                /tikz/every even column/.append style={column sep=0.8em}},
  legend image code/.code={\draw[#1, mark repeat=2, mark phase=2]
                            plot coordinates {(0cm,0cm) (0.2cm,0cm) (0.4cm,0cm)};},
]
\nextgroupplot[title={CEM}]
\addplot[armNeutral, solid, mark=*, error bars/.cd, y dir=both, y explicit]
  coordinates {
    (25,96.38) +- (0,0.27)
    (50,50.59) +- (0,0.37)
    (75,19.92) +- (0,0.33)
    (100,13.72) +- (0,0.54)
    (150,3.27) +- (0,0.17)
  };
\addplot[armNeutral, solid, mark=*, mark options={fill=white}, forget plot, error bars/.cd, y dir=both, y explicit]
  coordinates {
    (150,3.27) +- (0,0.17)
    (175,3.11) +- (0,0.42)
    (200,2.00) +- (0,1.00)
  };
\addplot[armOurs, solid, mark=*, error bars/.cd, y dir=both, y explicit]
  coordinates {
    (25,99.37) +- (0,0.15)
    (50,93.06) +- (0,0.82)
    (75,94.87) +- (0,0.49)
    (100,93.80) +- (0,0.52)
    (150,97.07) +- (0,0.50)
  };
\addplot[armOurs, solid, mark=*, mark options={fill=white}, forget plot, error bars/.cd, y dir=both, y explicit]
  coordinates {
    (150,97.07) +- (0,0.50)
    (175,96.95) +- (0,0.38)
    (200,99.00) +- (0,0.53)
  };
\addplot[armNeutral, dashed, mark=triangle*, mark options={solid}, error bars/.cd, y dir=both, y explicit]
  coordinates {
    (25,95.70) +- (0,0.26)
    (50,93.26) +- (0,0.42)
    (100,81.35) +- (0,0.43)
    (150,69.63) +- (0,0.48)
  };
\addplot[armNeutral, dashed, mark=triangle*, mark options={solid, fill=white}, forget plot, error bars/.cd, y dir=both, y explicit]
  coordinates {
    (150,69.63) +- (0,0.48)
    (175,68.56) +- (0,0.41)
    (195,66.31) +- (0,0.50)
  };
\addplot[armOurs, dashed, mark=triangle*, mark options={solid}, error bars/.cd, y dir=both, y explicit]
  coordinates {
    (25,98.15) +- (0,0.42)
    (50,97.56) +- (0,0.27)
    (100,94.04) +- (0,0.49)
    (150,90.92) +- (0,0.61)
  };
\addplot[armOurs, dashed, mark=triangle*, mark options={solid, fill=white}, forget plot, error bars/.cd, y dir=both, y explicit]
  coordinates {
    (150,90.92) +- (0,0.61)
    (175,91.02) +- (0,0.63)
    (195,86.62) +- (0,0.56)
  };
\nextgroupplot[title={GC-IDM}]
\addplot[armNeutral, solid, mark=*, error bars/.cd, y dir=both, y explicit]
  coordinates {
    (25,100.00) +- (0,0.00)
    (50,97.32) +- (0,0.12)
    (75,92.19) +- (0,0.18)
    (100,91.07) +- (0,0.20)
    (150,62.74) +- (0,0.25)
  };
\addplot[armOurs, solid, mark=*, error bars/.cd, y dir=both, y explicit]
  coordinates {
    (25,99.85) +- (0,0.07)
    (50,96.09) +- (0,0.42)
    (75,94.92) +- (0,0.28)
    (100,95.55) +- (0,0.30)
    (150,94.19) +- (0,0.28)
  };
\addplot[armNeutral, dashed, mark=triangle*, mark options={solid}, error bars/.cd, y dir=both, y explicit]
  coordinates {
    (25,100.00) +- (0,0.00)
    (50,99.22) +- (0,0.00)
    (100,96.88) +- (0,0.00)
    (150,97.66) +- (0,0.00)
  };
\addplot[armOurs, dashed, mark=triangle*, mark options={solid}, error bars/.cd, y dir=both, y explicit]
  coordinates {
    (25,95.31) +- (0,0.42)
    (50,93.55) +- (0,0.62)
    (100,95.02) +- (0,0.42)
    (150,95.31) +- (0,0.49)
  };
\nextgroupplot[title={iCEM}, xlabel={goal distance $t$}, legend to name=leg:sr-distance]
\addplot[armNeutral, solid, mark=*, error bars/.cd, y dir=both, y explicit]
  coordinates {
    (25,97.56) +- (0,0.18)
    (50,47.02) +- (0,0.51)
    (75,19.48) +- (0,0.39)
    (100,11.92) +- (0,0.33)
    (150,1.80) +- (0,0.10)
  };
\addlegendentry{PushT, vanilla}
\addplot[armNeutral, solid, mark=*, mark options={fill=white}, forget plot, error bars/.cd, y dir=both, y explicit]
  coordinates {
    (150,1.80) +- (0,0.10)
    (175,0.83) +- (0,0.19)
    (200,0.00) +- (0,0.00)
  };
\addplot[armOurs, solid, mark=*, error bars/.cd, y dir=both, y explicit]
  coordinates {
    (25,97.41) +- (0,0.21)
    (50,89.65) +- (0,0.82)
    (75,91.02) +- (0,0.52)
    (100,90.38) +- (0,0.37)
    (150,93.12) +- (0,0.41)
  };
\addlegendentry{PushT, + \method{}}
\addplot[armOurs, solid, mark=*, mark options={fill=white}, forget plot, error bars/.cd, y dir=both, y explicit]
  coordinates {
    (150,93.12) +- (0,0.41)
    (175,96.64) +- (0,0.39)
    (200,98.25) +- (0,0.70)
  };
\addplot[armNeutral, dashed, mark=triangle*, mark options={solid}, error bars/.cd, y dir=both, y explicit]
  coordinates {
    (25,97.37) +- (0,0.14)
    (50,96.78) +- (0,0.23)
    (100,82.42) +- (0,0.21)
    (150,74.12) +- (0,0.40)
  };
\addlegendentry{Reacher, vanilla}
\addplot[armNeutral, dashed, mark=triangle*, mark options={solid, fill=white}, forget plot, error bars/.cd, y dir=both, y explicit]
  coordinates {
    (150,74.12) +- (0,0.40)
    (175,71.39) +- (0,0.51)
    (195,67.29) +- (0,0.34)
  };
\addplot[armOurs, dashed, mark=triangle*, mark options={solid}, error bars/.cd, y dir=both, y explicit]
  coordinates {
    (25,98.83) +- (0,0.26)
    (50,98.24) +- (0,0.24)
    (100,95.90) +- (0,0.41)
    (150,91.89) +- (0,0.63)
  };
\addlegendentry{Reacher, + \method{}}
\addplot[armOurs, dashed, mark=triangle*, mark options={solid, fill=white}, forget plot, error bars/.cd, y dir=both, y explicit]
  coordinates {
    (150,91.89) +- (0,0.63)
    (175,93.55) +- (0,0.59)
    (195,87.99) +- (0,1.07)
  };
\nextgroupplot[title={MPPI}]
\addplot[armNeutral, solid, mark=*, error bars/.cd, y dir=both, y explicit]
  coordinates {
    (25,91.50) +- (0,0.56)
    (50,51.27) +- (0,1.17)
    (75,21.05) +- (0,0.58)
    (100,12.50) +- (0,0.69)
    (150,4.25) +- (0,0.40)
  };
\addplot[armNeutral, solid, mark=*, mark options={fill=white}, forget plot, error bars/.cd, y dir=both, y explicit]
  coordinates {
    (150,4.25) +- (0,0.40)
    (175,3.17) +- (0,0.40)
    (200,3.50) +- (0,1.12)
  };
\addplot[armOurs, solid, mark=*, error bars/.cd, y dir=both, y explicit]
  coordinates {
    (25,97.12) +- (0,0.40)
    (50,92.14) +- (0,0.46)
    (75,92.43) +- (0,0.61)
    (100,94.53) +- (0,0.65)
    (150,94.43) +- (0,0.36)
  };
\addplot[armOurs, solid, mark=*, mark options={fill=white}, forget plot, error bars/.cd, y dir=both, y explicit]
  coordinates {
    (150,94.43) +- (0,0.36)
    (175,96.38) +- (0,0.38)
    (200,93.50) +- (0,0.63)
  };
\addplot[armNeutral, dashed, mark=triangle*, mark options={solid}, error bars/.cd, y dir=both, y explicit]
  coordinates {
    (25,80.96) +- (0,0.81)
    (50,90.43) +- (0,0.69)
    (100,83.01) +- (0,0.72)
    (150,81.45) +- (0,0.75)
  };
\addplot[armNeutral, dashed, mark=triangle*, mark options={solid, fill=white}, forget plot, error bars/.cd, y dir=both, y explicit]
  coordinates {
    (150,81.45) +- (0,0.75)
    (175,83.01) +- (0,0.70)
    (195,79.88) +- (0,1.01)
  };
\addplot[armOurs, dashed, mark=triangle*, mark options={solid}, error bars/.cd, y dir=both, y explicit]
  coordinates {
    (25,81.05) +- (0,1.08)
    (50,93.75) +- (0,1.14)
    (100,96.19) +- (0,0.65)
    (150,92.77) +- (0,0.76)
  };
\addplot[armOurs, dashed, mark=triangle*, mark options={solid, fill=white}, forget plot, error bars/.cd, y dir=both, y explicit]
  coordinates {
    (150,92.77) +- (0,0.76)
    (175,93.36) +- (0,0.55)
    (195,89.74) +- (0,0.48)
  };
\nextgroupplot[title={Gradient}]
\addplot[armNeutral, solid, mark=*, error bars/.cd, y dir=both, y explicit]
  coordinates {
    (25,98.10) +- (0,0.30)
    (50,72.41) +- (0,0.68)
    (75,34.67) +- (0,0.90)
    (100,21.92) +- (0,0.62)
    (150,8.79) +- (0,0.51)
  };
\addplot[armNeutral, solid, mark=*, mark options={fill=white}, forget plot, error bars/.cd, y dir=both, y explicit]
  coordinates {
    (150,8.79) +- (0,0.51)
    (175,9.39) +- (0,0.48)
    (200,7.25) +- (0,1.51)
  };
\addplot[armOurs, solid, mark=*, error bars/.cd, y dir=both, y explicit]
  coordinates {
    (25,99.22) +- (0,0.21)
    (50,94.87) +- (0,0.20)
    (75,95.60) +- (0,0.38)
    (100,95.36) +- (0,0.33)
    (150,96.88) +- (0,0.44)
  };
\addplot[armOurs, solid, mark=*, mark options={fill=white}, forget plot, error bars/.cd, y dir=both, y explicit]
  coordinates {
    (150,96.88) +- (0,0.44)
    (175,96.83) +- (0,0.53)
    (200,98.00) +- (0,0.76)
  };
\addplot[armNeutral, dashed, mark=triangle*, mark options={solid}, error bars/.cd, y dir=both, y explicit]
  coordinates {
    (25,97.17) +- (0,0.69)
    (50,94.14) +- (0,0.44)
    (100,92.77) +- (0,0.62)
    (150,89.26) +- (0,0.72)
  };
\addplot[armNeutral, dashed, mark=triangle*, mark options={solid, fill=white}, forget plot, error bars/.cd, y dir=both, y explicit]
  coordinates {
    (150,89.26) +- (0,0.72)
    (175,87.99) +- (0,0.74)
    (195,84.96) +- (0,0.60)
  };
\addplot[armOurs, dashed, mark=triangle*, mark options={solid}, error bars/.cd, y dir=both, y explicit]
  coordinates {
    (25,96.48) +- (0,0.49)
    (50,98.83) +- (0,0.15)
    (100,96.39) +- (0,0.33)
    (150,93.26) +- (0,0.98)
  };
\addplot[armOurs, dashed, mark=triangle*, mark options={solid, fill=white}, forget plot, error bars/.cd, y dir=both, y explicit]
  coordinates {
    (150,93.26) +- (0,0.98)
    (175,93.36) +- (0,0.96)
    (195,87.79) +- (0,0.83)
  };
\end{groupplot}
\end{tikzpicture}
\par\vspace{2pt}
\ref{leg:sr-distance}
\caption{\textbf{Success against goal distance.} Each point is the mean over eight evaluation seeds with its standard error. On PushT the vanilla executor falls with distance whereas the full layer stays above $89\%$ throughout; beyond two pooled standard errors it falls below the vanilla executor only over GC-IDM, by at most 1.2 points on PushT at $t{=}25$ and $t{=}50$ and by 1.9 to 5.7 points on Reacher at every distance. Hollow markers, beyond $t{=}150$, use held-out populations, smaller on PushT (\Cref{app:beyond}).}
\label{fig:sr-distance}
\end{figure}
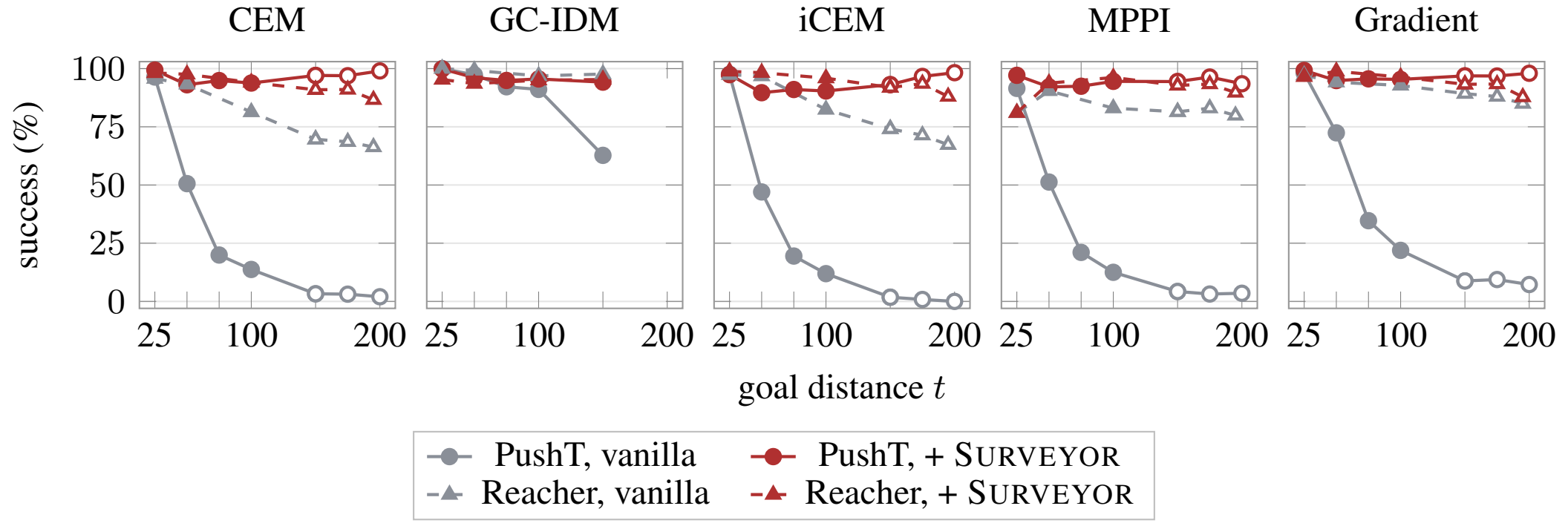

\Cref{tab:beyond} extends the goal distance as far as the data allow: $t{=}200$ on PushT, whose longest demonstration
has $246$ steps, and $t{=}195$ on Reacher and Cube, whose episodes have $201$. The populations are every held-out
episode long enough on PushT ($197$ at $t{=}175$, $50$ at $t{=}200$) and $128$ held-out pairs on Reacher and Cube.
GC-IDM is absent because no checkpoint exists for step budgets of $350$ or more. The lift persists on PushT and
Reacher, whereas on Cube every configuration collapses; \Cref{fig:sr-distance} plots these distances as hollow markers.
\begin{table}[h]
  \caption{\textbf{Beyond $t{=}150$.} Success rate (\%) at each environment's measured tolerance, with the $t{=}150$ cell of the same
  configuration for reference. The vanilla executor is the better of its two horizons per cell.}
  \label{tab:beyond}
  \centering
  \scriptsize
  \setlength{\tabcolsep}{2.5pt}
\begin{tabular}{@{}llrrrrrrrrr@{}}
\toprule
Executor & Configuration & \multicolumn{3}{c}{PushT} & \multicolumn{3}{c}{Reacher} & \multicolumn{3}{c}{Cube} \\
\cmidrule(lr){3-5}\cmidrule(lr){6-8}\cmidrule(lr){9-11}
 & & $t{=}150$ & $t{=}175$ & $t{=}200$ & $t{=}150$ & $t{=}175$ & $t{=}195$ & $t{=}150$ & $t{=}175$ & $t{=}195$ \\
\midrule
\multirow{4}{*}{CEM (LeWM)} & vanilla & 3.3\,{\scriptsize$\pm$0.2} & 3.1\,{\scriptsize$\pm$0.4} & 2.0\,{\scriptsize$\pm$1.0} & 69.6\,{\scriptsize$\pm$0.5} & 68.6\,{\scriptsize$\pm$0.4} & 66.3\,{\scriptsize$\pm$0.5} & 20.3\,{\scriptsize$\pm$0.7} & 2.3\,{\scriptsize$\pm$0.5} & 0.2\,{\scriptsize$\pm$0.1} \\
 & every-step & 95.8\,{\scriptsize$\pm$0.6} & 96.3\,{\scriptsize$\pm$0.5} & 96.5\,{\scriptsize$\pm$1.1} & 92.7\,{\scriptsize$\pm$0.7} & 93.1\,{\scriptsize$\pm$0.7} & 89.1\,{\scriptsize$\pm$0.8} & 26.0\,{\scriptsize$\pm$1.6} & 8.1\,{\scriptsize$\pm$0.5} & 2.7\,{\scriptsize$\pm$0.5} \\
 & accept rule & 97.7\,{\scriptsize$\pm$0.4} & 96.4\,{\scriptsize$\pm$0.4} & 98.5\,{\scriptsize$\pm$0.5} & 93.1\,{\scriptsize$\pm$0.5} & 91.9\,{\scriptsize$\pm$0.5} & 88.8\,{\scriptsize$\pm$0.6} & 26.8\,{\scriptsize$\pm$1.0} & 7.5\,{\scriptsize$\pm$0.8} & 2.5\,{\scriptsize$\pm$0.6} \\
 & \textbf{full layer} & 97.1\,{\scriptsize$\pm$0.5} & 97.0\,{\scriptsize$\pm$0.4} & 99.0\,{\scriptsize$\pm$0.5} & 90.9\,{\scriptsize$\pm$0.6} & 91.0\,{\scriptsize$\pm$0.6} & 86.6\,{\scriptsize$\pm$0.6} & 26.1\,{\scriptsize$\pm$0.8} & 11.4\,{\scriptsize$\pm$1.3} & 1.4\,{\scriptsize$\pm$0.4} \\
\midrule
\multirow{4}{*}{iCEM} & vanilla & 1.8\,{\scriptsize$\pm$0.1} & 0.8\,{\scriptsize$\pm$0.2} & 0.0\,{\scriptsize$\pm$0.0} & 74.1\,{\scriptsize$\pm$0.4} & 71.4\,{\scriptsize$\pm$0.5} & 67.3\,{\scriptsize$\pm$0.3} & 20.4\,{\scriptsize$\pm$0.5} & 2.7\,{\scriptsize$\pm$0.3} & 0.0\,{\scriptsize$\pm$0.0} \\
 & every-step & 92.1\,{\scriptsize$\pm$0.4} & 94.3\,{\scriptsize$\pm$0.8} & 96.2\,{\scriptsize$\pm$1.3} & 93.1\,{\scriptsize$\pm$0.6} & 93.5\,{\scriptsize$\pm$0.6} & 89.9\,{\scriptsize$\pm$0.6} & 28.4\,{\scriptsize$\pm$0.7} & 11.6\,{\scriptsize$\pm$0.9} & 0.3\,{\scriptsize$\pm$0.1} \\
 & accept rule & 93.9\,{\scriptsize$\pm$0.4} & 96.2\,{\scriptsize$\pm$0.4} & 97.2\,{\scriptsize$\pm$0.5} & 93.1\,{\scriptsize$\pm$0.5} & 93.5\,{\scriptsize$\pm$0.5} & 88.4\,{\scriptsize$\pm$0.4} & 28.6\,{\scriptsize$\pm$0.5} & 9.9\,{\scriptsize$\pm$0.8} & 0.5\,{\scriptsize$\pm$0.2} \\
 & \textbf{full layer} & 93.1\,{\scriptsize$\pm$0.4} & 96.6\,{\scriptsize$\pm$0.4} & 98.2\,{\scriptsize$\pm$0.7} & 91.9\,{\scriptsize$\pm$0.6} & 93.5\,{\scriptsize$\pm$0.6} & 88.0\,{\scriptsize$\pm$1.1} & 24.4\,{\scriptsize$\pm$0.8} & 9.4\,{\scriptsize$\pm$0.4} & 0.2\,{\scriptsize$\pm$0.1} \\
\midrule
\multirow{4}{*}{MPPI} & vanilla & 4.2\,{\scriptsize$\pm$0.4} & 3.2\,{\scriptsize$\pm$0.4} & 3.5\,{\scriptsize$\pm$1.1} & 81.5\,{\scriptsize$\pm$0.8} & 83.0\,{\scriptsize$\pm$0.7} & 79.9\,{\scriptsize$\pm$1.0} & 11.3\,{\scriptsize$\pm$0.6} & 1.6\,{\scriptsize$\pm$0.2} & 0.2\,{\scriptsize$\pm$0.1} \\
 & every-step & 94.8\,{\scriptsize$\pm$0.3} & 96.0\,{\scriptsize$\pm$0.5} & 91.2\,{\scriptsize$\pm$1.2} & 91.7\,{\scriptsize$\pm$0.4} & 93.1\,{\scriptsize$\pm$0.6} & 89.2\,{\scriptsize$\pm$0.5} & 11.7\,{\scriptsize$\pm$1.0} & 4.9\,{\scriptsize$\pm$0.8} & 2.7\,{\scriptsize$\pm$0.4} \\
 & accept rule & 94.9\,{\scriptsize$\pm$0.5} & 96.8\,{\scriptsize$\pm$0.5} & 93.8\,{\scriptsize$\pm$0.9} & 92.5\,{\scriptsize$\pm$0.6} & 92.9\,{\scriptsize$\pm$0.5} & 88.8\,{\scriptsize$\pm$0.6} & 14.9\,{\scriptsize$\pm$1.2} & 6.5\,{\scriptsize$\pm$0.3} & 5.0\,{\scriptsize$\pm$0.5} \\
 & \textbf{full layer} & 94.4\,{\scriptsize$\pm$0.4} & 96.4\,{\scriptsize$\pm$0.4} & 93.5\,{\scriptsize$\pm$0.6} & 92.8\,{\scriptsize$\pm$0.8} & 93.4\,{\scriptsize$\pm$0.6} & 89.7\,{\scriptsize$\pm$0.5} & 15.4\,{\scriptsize$\pm$1.2} & 5.5\,{\scriptsize$\pm$0.6} & 2.5\,{\scriptsize$\pm$0.6} \\
\midrule
\multirow{4}{*}{Gradient (AdamW)} & vanilla & 8.8\,{\scriptsize$\pm$0.5} & 9.4\,{\scriptsize$\pm$0.5} & 7.2\,{\scriptsize$\pm$1.5} & 89.3\,{\scriptsize$\pm$0.7} & 88.0\,{\scriptsize$\pm$0.7} & 85.0\,{\scriptsize$\pm$0.6} & 26.9\,{\scriptsize$\pm$1.2} & 3.9\,{\scriptsize$\pm$0.5} & 0.2\,{\scriptsize$\pm$0.1} \\
 & every-step & 96.9\,{\scriptsize$\pm$0.5} & 96.4\,{\scriptsize$\pm$0.3} & 93.0\,{\scriptsize$\pm$1.6} & 93.3\,{\scriptsize$\pm$0.8} & 93.4\,{\scriptsize$\pm$0.3} & 88.3\,{\scriptsize$\pm$0.9} & 24.5\,{\scriptsize$\pm$1.0} & 5.2\,{\scriptsize$\pm$0.4} & 3.2\,{\scriptsize$\pm$0.6} \\
 & accept rule & 96.8\,{\scriptsize$\pm$0.3} & 97.5\,{\scriptsize$\pm$0.2} & 97.5\,{\scriptsize$\pm$0.7} & 93.5\,{\scriptsize$\pm$0.6} & 93.8\,{\scriptsize$\pm$0.4} & 88.2\,{\scriptsize$\pm$0.6} & 26.3\,{\scriptsize$\pm$1.1} & 5.8\,{\scriptsize$\pm$0.6} & 3.1\,{\scriptsize$\pm$0.5} \\
 & \textbf{full layer} & 96.9\,{\scriptsize$\pm$0.4} & 96.8\,{\scriptsize$\pm$0.5} & 98.0\,{\scriptsize$\pm$0.8} & 93.3\,{\scriptsize$\pm$1.0} & 93.4\,{\scriptsize$\pm$1.0} & 87.8\,{\scriptsize$\pm$0.8} & 24.4\,{\scriptsize$\pm$0.4} & 7.4\,{\scriptsize$\pm$0.6} & 1.8\,{\scriptsize$\pm$0.3} \\
\bottomrule
\end{tabular}
\end{table}

\clearpage
\section{Component ablation}
\label{app:ablation}
\Cref{tab:ablation} reports the intermediate configurations that \Cref{tab:main}
omits: every-step drafting, the blind chain and the accept rule, each over every executor,
beside the full layer; \Cref{sec:results-range,sec:results-cost,sec:results-arbiter}
discuss them in turn.
\begin{table}[h]
  \caption{\textbf{Component ablation.} For each executor, the mean / worst success rate (\%)
  over the nine PushT and Reacher settings under every-step drafting, the blind chain, the
  accept rule and the full layer, and the call ratio of each at PushT $t{=}150$; every-step
  drafting is $1.00$ by definition. Per-setting values are in \Cref{app:full}.}
  \label{tab:ablation}
  \centering
  \footnotesize\setlength{\tabcolsep}{2.2pt}
\begin{tabular}{@{}lrrrrrrrr@{}}
\toprule
Executor & \multicolumn{4}{c}{success over PushT + Reacher, mean / worst} & \multicolumn{4}{c}{call ratio at PushT $t{=}150$} \\
\cmidrule(lr){2-5}\cmidrule(lr){6-9}
 & every-step & blind chain & accept rule & full & every-step & blind chain & accept rule & full \\
\midrule
CEM (LeWM) & 91.2 / 65.2 & 85.0 / 50.5 & 90.8 / 62.8 & \textbf{95.4 / 90.9} & 1.00 & 0.35 & 0.58 & \textbf{0.58} \\
GC-IDM & 94.2 / 80.6 & 87.6 / 54.1 & 90.3 / 60.7 & \textbf{95.5 / 93.5} & 1.00 & 0.33 & 0.73 & \textbf{0.73} \\
iCEM & 88.1 / 61.5 & 83.2 / 42.8 & 87.7 / 53.0 & \textbf{94.0 / 89.7} & 1.00 & 0.35 & 0.63 & \textbf{0.64} \\
MPPI & 87.6 / 54.2 & 81.7 / 47.8 & 88.0 / 52.4 & \textbf{92.7 / 81.0} & 1.00 & 0.34 & 0.67 & \textbf{0.67} \\
Gradient (AdamW) & 91.6 / 66.8 & 86.7 / 52.2 & 91.4 / 63.6 & \textbf{96.3 / 93.3} & 1.00 & 0.35 & 0.60 & \textbf{0.60} \\
\bottomrule
\end{tabular}
\end{table}

\clearpage
\section{What the arbiter does}
\label{app:arbiter}
\Cref{tab:arbiter} reports how often the full layer's arbiter routes an episode to the executor at the first boundary
and how often it retires the drafter later. At $t{=}25$ it mostly routes whole episodes: $91\%$ on Reacher, $85\%$ on
Cube, $72\%$ on Two-Room and $63\%$ on PushT. At the longest distances routing falls to $0\%$--$39\%$ and the work shifts to retirement, for
$12\%$--$14\%$ of PushT episodes and about three fifths of Reacher and Two-Room and two thirds of Cube episodes over
the search executors. The Cube losses over GC-IDM at $t{=}50$ and $t{=}75$ (\Cref{sec:results-arbiter}) come from the $57\%$
and $40\%$ of episodes routed to GC-IDM alone there; the supplementary \texttt{arbiter\_activity.csv} lists every
distance.
\begin{table}[h]
  \caption{\textbf{What the arbiter does.} Percentage of episodes that the full layer's arbiter routed to the executor
  alone at the first replanning boundary, and percentage in which it retired the drafter later, at the shortest and the
  longest goal distance; means over eight evaluation seeds. The probe is computed by the shared CEM planner, so the
  routing rate is the same for every search executor and within three points of it for GC-IDM, whose retirement is
  logged as arrival at the goal.}
  \label{tab:arbiter}
  \centering
  \footnotesize\setlength{\tabcolsep}{3.5pt}
\begin{tabular}{@{}llrrrrrrrr@{}}
\toprule
Executor & Arbiter decision & \multicolumn{2}{c}{PushT} & \multicolumn{2}{c}{Reacher} & \multicolumn{2}{c}{Cube} & \multicolumn{2}{c}{Two-Room} \\
\cmidrule(lr){3-4}\cmidrule(lr){5-6}\cmidrule(lr){7-8}\cmidrule(lr){9-10}
 & & $t{=}25$ & $t{=}150$ & $t{=}25$ & $t{=}150$ & $t{=}25$ & $t{=}150$ & $t{=}25$ & $t{=}75$ \\
\midrule
\multirow{2}{*}{CEM (LeWM)} & routed at start & 63 & 0 & 91 & 39 & 85 & 17 & 72 & 34 \\
 & retired later & 16 & 13 & 8 & 61 & 12 & 68 & 19 & 56 \\
\midrule
\multirow{2}{*}{GC-IDM (released code)} & routed at start & 63 & 0 & 91 & 39 & 84 & 15 & 72 & 34 \\
 & retired later & 0 & 0 & 1 & 15 & 9 & 38 & 28 & 66 \\
\midrule
\multirow{2}{*}{iCEM} & routed at start & 63 & 0 & 91 & 39 & 85 & 17 & 72 & 34 \\
 & retired later & 15 & 14 & 8 & 60 & 13 & 65 & 21 & 62 \\
\midrule
\multirow{2}{*}{MPPI} & routed at start & 63 & 0 & 91 & 39 & 85 & 17 & 72 & 34 \\
 & retired later & 16 & 13 & 8 & 61 & 12 & 68 & 19 & 51 \\
\midrule
\multirow{2}{*}{Gradient (AdamW)} & routed at start & 63 & 0 & 91 & 39 & 85 & 17 & 72 & 34 \\
 & retired later & 15 & 12 & 8 & 61 & 13 & 69 & 23 & 58 \\
\bottomrule
\end{tabular}
\end{table}

\section{Cost}
\label{app:cost}
\subsection{Wall-clock and the drafter's share of it}
Wall-clock is the scheduler's elapsed time per episode on one NVIDIA A100, model loading included, averaged over tasks
that cover all eight seeds; successful episodes end early, so a row that succeeds more often can also be faster. Rows
computed on a second cluster were replayed on the first for timing, and a vanilla row is timed at the horizon whose
success it prints.
Under every-step drafting at $t{=}150$, frame encoding and drafting take at most $1.4\%$ of the time spent on drafting
and search, so with this drafter the accept rule's saving in drafter calls is not visible in wall-clock; it would matter
in proportion to a heavier drafter. Reuse can cut drafter evaluations by at most a factor of $N$: with independent
checks that reject with probability $q$, the long-run drafting cost per replanning decision is
$kq/\bigl(1-(1-q)^N\bigr)$ for $q>0$ and $k/N$ at $q=0$. \Cref{tab:cost-pr,tab:cost-ct} list every configuration at
the longest goal distance.
\begin{table}[h]
  \caption{\textbf{Cost of every configuration on PushT and Reacher.} At the longest goal distance
  ($t{=}150$): success rate (SR, \%), call ratio and wall-clock seconds per episode (s/ep) on
  one NVIDIA A100.}
  \label{tab:cost-pr}
  \centering\footnotesize\setlength{\tabcolsep}{4pt}
\begin{tabular}{@{}llrrrrrr@{}}
\toprule
Executor & Configuration & \multicolumn{3}{c}{PushT $t=150$} & \multicolumn{3}{c}{Reacher $t=150$} \\
\cmidrule(lr){3-5}\cmidrule(lr){6-8}
 & & SR & call ratio & s/ep & SR & call ratio & s/ep \\
\midrule
\multirow{7}{*}{CEM (LeWM)} & vanilla & 3.3 & 0 & 14.9 & 69.6 & 0 & 4.1 \\
 & drafter, every-step (S=10) & 95.8 & 1.00 & 7.8 & 92.7 & 1.00 & 3.0 \\
 & drafter, every-step (S=25) & 92.8 & 1.00 & 9.7 & 89.7 & 1.00 & 3.9 \\
 & blind chain (2 waypoints) & 97.2 & 0.51 & 7.9 & 91.4 & 0.52 & 3.5 \\
 & blind chain & 94.9 & 0.35 & 8.4 & 86.2 & 0.36 & 4.1 \\
 & accept rule & 97.7 & 0.58 & 8.1 & 93.1 & 0.81 & 3.5 \\
 & \textbf{full (accept rule + arbiter)} & 97.1 & 0.58 & 12.1 & 90.9 & 0.91 & 3.2 \\
\midrule
\multirow{5}{*}{GC-IDM} & vanilla & 62.7 & 0 & 2.1 & 97.7 & 0 & 1.6 \\
 & drafter, every-step & 94.9 & 1.00 & 1.3 & 95.3 & 1.00 & 1.1 \\
 & blind chain & 95.7 & 0.33 & 1.3 & 93.2 & 0.33 & 1.2 \\
 & accept rule & 94.0 & 0.73 & 1.5 & 94.6 & 0.79 & 1.4 \\
 & \textbf{full (accept rule + arbiter)} & 94.2 & 0.73 & 2.1 & 95.3 & 0.78 & 1.8 \\
\midrule
\multirow{6}{*}{iCEM} & vanilla & 1.8 & 0 & 16.0 & 74.1 & 0 & 3.7 \\
 & drafter, every-step & 92.1 & 1.00 & 8.9 & 93.1 & 1.00 & 3.0 \\
 & blind chain (2 waypoints) & 95.0 & 0.51 & 8.5 & 91.7 & 0.52 & 3.5 \\
 & blind chain & 92.6 & 0.35 & 8.7 & 86.9 & 0.36 & 4.1 \\
 & accept rule & 93.9 & 0.63 & 8.8 & 93.1 & 0.76 & 3.6 \\
 & \textbf{full (accept rule + arbiter)} & 93.1 & 0.64 & 13.1 & 91.9 & 0.89 & 2.9 \\
\midrule
\multirow{6}{*}{MPPI} & vanilla & 4.2 & 0 & 15.8 & 81.5 & 0 & 4.6 \\
 & drafter, every-step & 94.8 & 1.00 & 8.0 & 91.7 & 1.00 & 3.4 \\
 & blind chain (2 waypoints) & 93.6 & 0.51 & 8.4 & 91.0 & 0.52 & 3.7 \\
 & blind chain & 87.1 & 0.34 & 9.3 & 89.2 & 0.35 & 4.2 \\
 & accept rule & 94.9 & 0.67 & 8.5 & 92.5 & 0.97 & 3.6 \\
 & \textbf{full (accept rule + arbiter)} & 94.4 & 0.67 & 12.4 & 92.8 & 0.99 & 3.6 \\
\midrule
\multirow{6}{*}{Gradient (AdamW)} & vanilla & 8.8 & 0 & 50.4 & 89.3 & 0 & 9.5 \\
 & drafter, every-step & 96.9 & 1.00 & 41.8 & 93.3 & 1.00 & 14.1 \\
 & blind chain (2 waypoints) & 98.0 & 0.51 & 43.4 & 92.9 & 0.52 & 16.9 \\
 & blind chain & 95.7 & 0.35 & 45.3 & 89.7 & 0.36 & 19.9 \\
 & accept rule & 96.8 & 0.60 & 43.0 & 93.5 & 0.91 & 14.0 \\
 & \textbf{full (accept rule + arbiter)} & 96.9 & 0.60 & 46.3 & 93.3 & 0.96 & 10.3 \\
\bottomrule
\end{tabular}
\end{table}

\begin{table}[h]
  \caption{\textbf{Cost of every configuration on Cube and Two-Room.} At the longest goal distance ($t{=}150$ and
  $t{=}75$): success rate (SR, \%), call ratio and wall-clock seconds per episode
  (s/ep) on one NVIDIA A100.}
  \label{tab:cost-ct}
  \centering\footnotesize\setlength{\tabcolsep}{4pt}
\begin{tabular}{@{}llrrrrrr@{}}
\toprule
Executor & Configuration & \multicolumn{3}{c}{Cube $t=150$} & \multicolumn{3}{c}{Two-Room $t=75$} \\
\cmidrule(lr){3-5}\cmidrule(lr){6-8}
 & & SR & call ratio & s/ep & SR & call ratio & s/ep \\
\midrule
\multirow{5}{*}{CEM (LeWM)} & vanilla & 20.3 & 0 & 9.5 & 42.2 & 0 & 7.0 \\
 & drafter, every-step (S=10) & 26.0 & 1.00 & 7.7 & 56.5 & 1.00 & 7.2 \\
 & blind chain & 32.4 & 0.34 & 7.2 & 47.7 & 0.34 & 7.7 \\
 & accept rule & 26.8 & 0.49 & 11.1 & 53.9 & 0.88 & 7.7 \\
 & \textbf{full (accept rule + arbiter)} & 26.1 & 0.53 & 12.8 & 64.1 & 0.88 & 9.1 \\
\midrule
\multirow{5}{*}{GC-IDM} & vanilla & 31.6 & 0 & 2.6 & 100.0 & 0 & 0.7 \\
 & drafter, every-step & 51.2 & 1.00 & 2.3 & 100.0 & 1.00 & 0.6 \\
 & blind chain & 51.1 & 0.33 & 2.3 & 96.7 & 0.33 & 1.0 \\
 & accept rule & 49.5 & 0.48 & 2.8 & 98.6 & 0.57 & 1.7 \\
 & \textbf{full (accept rule + arbiter)} & 45.5 & 0.53 & 2.9 & 100.0 & 1.00 & 2.5 \\
\midrule
\multirow{5}{*}{iCEM} & vanilla & 20.4 & 0 & 8.5 & 40.4 & 0 & 7.0 \\
 & drafter, every-step & 28.4 & 1.00 & 7.5 & 81.8 & 1.00 & 5.8 \\
 & blind chain & 31.4 & 0.34 & 7.3 & 73.6 & 0.36 & 6.8 \\
 & accept rule & 28.6 & 0.48 & 10.6 & 79.9 & 0.84 & 6.5 \\
 & \textbf{full (accept rule + arbiter)} & 24.4 & 0.48 & 13.0 & 76.4 & 0.87 & 8.0 \\
\midrule
\multirow{5}{*}{MPPI} & vanilla & 11.3 & 0 & 12.9 & 33.0 & 0 & 8.1 \\
 & drafter, every-step & 11.7 & 1.00 & 10.1 & 24.2 & 1.00 & 8.5 \\
 & blind chain & 14.1 & 0.34 & 10.0 & 21.5 & 0.34 & 8.5 \\
 & accept rule & 14.9 & 0.51 & 12.3 & 23.8 & 0.85 & 8.9 \\
 & \textbf{full (accept rule + arbiter)} & 15.4 & 0.56 & 14.1 & 35.5 & 0.86 & 11.4 \\
\midrule
\multirow{5}{*}{Gradient (AdamW)} & vanilla & 26.9 & 0 & 23.3 & 43.9 & 0 & 25.6 \\
 & drafter, every-step & 24.5 & 1.00 & 35.0 & 64.3 & 1.00 & 25.2 \\
 & blind chain & 28.0 & 0.34 & 32.6 & 53.3 & 0.35 & 27.1 \\
 & accept rule & 26.3 & 0.48 & 35.1 & 60.0 & 0.85 & 25.6 \\
 & \textbf{full (accept rule + arbiter)} & 24.4 & 0.53 & 37.0 & 60.0 & 0.86 & 25.6 \\
\bottomrule
\end{tabular}
\end{table}

\subsection{Cost per solved episode}
\Cref{tab:costbenefit} divides the seconds per episode by the success rate at the longest goal distance. The layer
lowers the cost per solved episode in thirteen of the twenty pairs: by $12$ to $63$ times over the search executors on
PushT, by about a third over CEM, iCEM and MPPI on Reacher, and in five of the ten Cube and Two-Room pairs. Against
every-step drafting it takes longer per episode in eighteen of the twenty pairs, because the probe costs more than the
accept rule's saving in drafter calls returns; what the probe buys is the short-range success of
\Cref{sec:results-arbiter}.

\begin{table}[h]
  \caption{\textbf{Cost per solved episode at the longest goal distance.} Each executor $X$, vanilla and under the full layer ($X$ + \method{}), in
  each environment: success rate (SR, \%), wall-clock seconds per episode (s/ep) and seconds per solved episode (s/solved,
  the seconds per episode divided by the success rate) on one NVIDIA A100. Bold marks the lower cost per solved episode of
  each pair.}
  \label{tab:costbenefit}
  \centering\footnotesize\setlength{\tabcolsep}{2.6pt}
\begin{tabular}{@{}lrrrrrrrrrrrr@{}}
\toprule
Executor & \multicolumn{3}{c}{PushT $t{=}150$} & \multicolumn{3}{c}{Reacher $t{=}150$} & \multicolumn{3}{c}{Cube $t{=}150$} & \multicolumn{3}{c}{Two-Room $t{=}75$} \\
\cmidrule(lr){2-4}\cmidrule(lr){5-7}\cmidrule(lr){8-10}\cmidrule(lr){11-13}
 & SR & s/ep & s/solved & SR & s/ep & s/solved & SR & s/ep & s/solved & SR & s/ep & s/solved \\
\midrule
CEM & 3.3 & 14.9 & 457 & 69.6 & 4.1 & 5.9 & 20.3 & 9.5 & \textbf{46.7} & 42.2 & 7.0 & 16.6 \\
CEM + \method{} & 97.1 & 12.1 & \textbf{12.5} & 90.9 & 3.2 & \textbf{3.5} & 26.1 & 12.8 & 48.9 & 64.1 & 9.1 & \textbf{14.2} \\
\midrule
GC-IDM & 62.7 & 2.1 & 3.3 & 97.7 & 1.6 & \textbf{1.6} & 31.6 & 2.6 & 8.1 & 100.0 & 0.7 & \textbf{0.7} \\
GC-IDM + \method{} & 94.2 & 2.1 & \textbf{2.2} & 95.3 & 1.8 & 1.9 & 45.5 & 2.9 & \textbf{6.5} & 100.0 & 2.5 & 2.5 \\
\midrule
iCEM & 1.8 & 16.0 & 888 & 74.1 & 3.7 & 4.9 & 20.4 & 8.5 & \textbf{41.9} & 40.4 & 7.0 & 17.3 \\
iCEM + \method{} & 93.1 & 13.1 & \textbf{14.1} & 91.9 & 2.9 & \textbf{3.2} & 24.4 & 13.0 & 53.2 & 76.4 & 8.0 & \textbf{10.5} \\
\midrule
MPPI & 4.2 & 15.8 & 371 & 81.5 & 4.6 & 5.7 & 11.3 & 12.9 & 114 & 33.0 & 8.1 & \textbf{24.6} \\
MPPI + \method{} & 94.4 & 12.4 & \textbf{13.1} & 92.8 & 3.6 & \textbf{3.9} & 15.4 & 14.1 & \textbf{91.1} & 35.5 & 11.4 & 31.9 \\
\midrule
Gradient & 8.8 & 50.4 & 573 & 89.3 & 9.5 & \textbf{10.6} & 26.9 & 23.3 & \textbf{86.5} & 43.9 & 25.6 & 58.3 \\
Gradient + \method{} & 96.9 & 46.3 & \textbf{47.8} & 93.3 & 10.3 & 11.0 & 24.4 & 37.0 & 152 & 60.0 & 25.6 & \textbf{42.6} \\
\bottomrule
\end{tabular}
\end{table}

\Cref{tab:costbenefit-short} repeats the comparison at $t{=}25$. The layer is then the cheaper of the two in four of
the twenty pairs: over the search executors it costs $0.7$ to $1.4$ times the vanilla executor per solved episode on
PushT, Reacher and Cube, and $1.1$ to $3.3$ times on Two-Room; over GC-IDM, the cheapest executor, $1.5$ to $4.2$ times. At Reacher $t{=}25$ every-step drafting costs $1.3$ to $2.1$ times as much per
solved episode as the full layer over every search executor.

\begin{table}[h]
  \caption{\textbf{Cost per solved episode at the shortest goal distance.} Each executor $X$, vanilla and under the full layer ($X$ + \method{}), in
  each environment: success rate (SR, \%), wall-clock seconds per episode (s/ep) and seconds per solved episode (s/solved)
  on one NVIDIA A100. Bold marks the lower cost per solved episode of each pair.}
  \label{tab:costbenefit-short}
  \centering\footnotesize\setlength{\tabcolsep}{2.3pt}
\begin{tabular}{@{}lrrrrrrrrrrrr@{}}
\toprule
Executor & \multicolumn{3}{c}{PushT $t{=}25$} & \multicolumn{3}{c}{Reacher $t{=}25$} & \multicolumn{3}{c}{Cube $t{=}25$} & \multicolumn{3}{c}{Two-Room $t{=}25$} \\
\cmidrule(lr){2-4}\cmidrule(lr){5-7}\cmidrule(lr){8-10}\cmidrule(lr){11-13}
 & SR & s/ep & s/solved & SR & s/ep & s/solved & SR & s/ep & s/solved & SR & s/ep & s/solved \\
\midrule
CEM & 96.4 & 1.8 & 1.8 & 95.7 & 1.0 & \textbf{1.0} & 60.7 & 3.3 & 5.4 & 78.3 & 1.2 & \textbf{1.5} \\
CEM + \method{} & 99.4 & 1.3 & \textbf{1.4} & 98.2 & 1.4 & 1.4 & 66.4 & 3.2 & \textbf{4.8} & 75.2 & 3.8 & 5.0 \\
\midrule
GC-IDM & 100.0 & 0.4 & \textbf{0.4} & 100.0 & 0.7 & \textbf{0.7} & 71.5 & 1.6 & \textbf{2.2} & 100.0 & 0.4 & \textbf{0.4} \\
GC-IDM + \method{} & 99.8 & 0.7 & 0.7 & 95.3 & 1.1 & 1.2 & 76.7 & 2.5 & 3.3 & 100.0 & 1.8 & 1.8 \\
\midrule
iCEM & 97.6 & 1.6 & 1.7 & 97.4 & 1.2 & \textbf{1.3} & 61.3 & 2.7 & \textbf{4.4} & 80.5 & 2.1 & \textbf{2.6} \\
iCEM + \method{} & 97.4 & 1.4 & \textbf{1.5} & 98.8 & 1.4 & 1.4 & 62.5 & 3.3 & 5.3 & 85.7 & 4.2 & 4.8 \\
\midrule
MPPI & 91.5 & 1.1 & \textbf{1.2} & 81.0 & 1.6 & \textbf{2.0} & 41.8 & 3.2 & \textbf{7.7} & 50.2 & 2.5 & \textbf{5.0} \\
MPPI + \method{} & 97.1 & 1.4 & 1.5 & 81.0 & 1.7 & 2.1 & 41.8 & 3.4 & 8.1 & 52.5 & 3.9 & 7.5 \\
\midrule
Gradient & 98.1 & 5.5 & 5.6 & 97.2 & 4.1 & \textbf{4.2} & 60.7 & 5.8 & \textbf{9.6} & 84.2 & 7.7 & \textbf{9.1} \\
Gradient + \method{} & 99.2 & 4.7 & \textbf{4.7} & 96.5 & 4.3 & 4.5 & 61.5 & 6.3 & 10.2 & 82.0 & 8.5 & 10.3 \\
\bottomrule
\end{tabular}
\end{table}

\section{Arbiter variants}
\label{app:variants}
\subsection{Probe planner and retirement tolerance}
The arbiter has two settings: which planner computes the probe, and the retirement tolerance. \Cref{tab:main} uses the
CEM probe and $\tau_{\mathrm{r}}=\tau$; the indented rows of \Cref{app:full} compute the probe with the block's own
executor (``executor as probe''), retire at $\tau_{\mathrm{r}}{=}0.10$, or both. Over CEM the stricter tolerance repairs
PushT $t{=}50$ ($93.1\%$ to $96.1\%$) and moves no Reacher setting by more than $1.4$ points. Over iCEM every variant
raises the mean over PushT and Reacher, from $94.0\%$ to $95.3\%$--$95.6\%$, and the combination is no better than either
setting alone. Over GC-IDM its own probe fails to route the short Reacher episodes ($64.3\%$ against $95.3\%$ at
$t{=}25$), whereas on Cube the combined setting recovers the losses of \Cref{sec:results-arbiter}. No variant is
best on every executor and the two settings do not add, so the main text deploys one uniform setting: choosing the
best variant per executor from these closed-loop results would be selection on the test cells.

\subsection{Two controls}
Over CEM and iCEM, ``every-step under the arbiter'' keeps the arbiter and replaces the accept rule by every-step
drafting. It equals the full layer on Reacher within $1.7$ points and trails it on PushT beyond $t{=}25$, by $0.8$ to
$1.9$ points over CEM and $2.4$ to $4.3$ over iCEM, so under the arbiter the accept rule is not only a saving in drafter
calls. ``Plan-free router'' replaces the probe by the latent distance between the current state and the goal, read
against the same tolerance. It almost never routes: its rows equal the accept-rule rows within two pooled standard
errors, reading $63.0\%$ and $52.5\%$ at Reacher $t{=}25$ where the probe reads $98.2\%$ and $98.8\%$. The plan is
what makes routing possible.

\subsection{Pre-registered predictions}
Every battery behind these rows was pre-registered with predictions and falsifiers, first run at the tolerance of the
earlier version of our experiments (\Cref{app:constants}) and re-run at the measured tolerances; five of the re-runs'
six predictions held, the exception concerning the GC-IDM reimplementation (\Cref{app:gcidm-ours}). Of the fifteen
predictions on the arbiter variants, five held, three were falsified and seven failed without their falsifiers firing,
among them that the two settings add. The falsified three are that a matched probe costs MPPI at least $5$ points at
Reacher $t{=}25$ (it gains $1.7$), that GC-IDM's own probe restores Reacher, and that it costs nothing at Cube
$t{=}150$ (it costs $5.2$ points). The pre-registered rule provided that each executor would then deploy its winning
single setting; we depart from it and deploy one uniform setting, for the reason given above. Of the two predictions on
the controls, the one on every-step drafting under the arbiter held and the one on the plan-free router failed.
The Two-Room re-runs at the arbiter's LeWM-space tolerance registered three predictions. Two held: the executor-as-probe
rows stay within three points of the CEM probe in ten of twelve cells, and both alternative tolerances still route most
$t{=}25$ episodes. The third, that no cell moves by more than five points between tolerances, failed by $0.2$ points
without its falsifier (ten points) firing.

\section{Our GC-IDM reimplementation}
\label{app:gcidm-ours}
\Cref{tab:main} uses the authors' released GC-IDM code; \Cref{tab:gcidm-ours} repeats every configuration over our
own reimplementation as a replication check. The two agree within three points on every PushT, Reacher and Two-Room
setting. On Cube the reimplementation is the stronger executor, vanilla by $2.2$ to $20.5$ points and under the full
layer by up to $16$, a gap that does not depend on the tolerance.
\begin{table}[h]
  \caption{\textbf{All configurations over our GC-IDM reimplementation.} Success rate (\%) by goal distance
  $t$, mean over eight evaluation seeds with its standard error.}
  \label{tab:gcidm-ours}
  \centering\footnotesize\setlength{\tabcolsep}{4pt}
\begin{tabular}{@{}llrrrrr@{}}
\toprule
PushT & Configuration & $t=25$ & $t=50$ & $t=75$ & $t=100$ & $t=150$ \\
\midrule
\multirow{5}{*}{GC-IDM (ours)} & vanilla & 99.0\,{\scriptsize$\pm$0.1} & 96.6\,{\scriptsize$\pm$0.1} & 94.6\,{\scriptsize$\pm$0.1} & 93.8\,{\scriptsize$\pm$0.1} & 61.1\,{\scriptsize$\pm$0.3} \\
 & drafter, every-step & 99.3\,{\scriptsize$\pm$0.1} & 97.5\,{\scriptsize$\pm$0.2} & 95.9\,{\scriptsize$\pm$0.3} & 95.7\,{\scriptsize$\pm$0.3} & 93.0\,{\scriptsize$\pm$0.6} \\
 & blind chain & 99.3\,{\scriptsize$\pm$0.1} & 97.0\,{\scriptsize$\pm$0.2} & 96.1\,{\scriptsize$\pm$0.3} & 96.3\,{\scriptsize$\pm$0.3} & 92.9\,{\scriptsize$\pm$0.6} \\
 & accept rule & 99.4\,{\scriptsize$\pm$0.1} & 97.8\,{\scriptsize$\pm$0.2} & 96.3\,{\scriptsize$\pm$0.4} & 96.9\,{\scriptsize$\pm$0.2} & 93.8\,{\scriptsize$\pm$0.4} \\
 & \textbf{full (accept rule + arbiter)} & \textbf{99.6\,{\scriptsize$\pm$0.0}} & \textbf{97.7\,{\scriptsize$\pm$0.3}} & \textbf{96.8\,{\scriptsize$\pm$0.4}} & \textbf{96.0\,{\scriptsize$\pm$0.3}} & \textbf{93.1\,{\scriptsize$\pm$0.6}} \\
\bottomrule
\end{tabular}
\par\vspace{6pt}
\begin{tabular}{@{}llrrrr@{}}
\toprule
Reacher & Configuration & $t=25$ & $t=50$ & $t=100$ & $t=150$ \\
\midrule
\multirow{5}{*}{GC-IDM (ours)} & vanilla & 100.0\,{\scriptsize$\pm$0.0} & 99.2\,{\scriptsize$\pm$0.0} & 96.1\,{\scriptsize$\pm$0.0} & 96.1\,{\scriptsize$\pm$0.0} \\
 & drafter, every-step & 79.8\,{\scriptsize$\pm$1.8} & 95.8\,{\scriptsize$\pm$0.5} & 96.4\,{\scriptsize$\pm$0.2} & 95.6\,{\scriptsize$\pm$0.2} \\
 & blind chain & 53.7\,{\scriptsize$\pm$1.1} & 70.8\,{\scriptsize$\pm$1.7} & 89.3\,{\scriptsize$\pm$0.9} & 93.8\,{\scriptsize$\pm$0.4} \\
 & accept rule & 60.2\,{\scriptsize$\pm$1.6} & 85.2\,{\scriptsize$\pm$0.9} & 94.1\,{\scriptsize$\pm$0.6} & 94.5\,{\scriptsize$\pm$0.4} \\
 & \textbf{full (accept rule + arbiter)} & \textbf{95.3\,{\scriptsize$\pm$0.4}} & \textbf{93.5\,{\scriptsize$\pm$0.8}} & \textbf{95.1\,{\scriptsize$\pm$0.6}} & \textbf{95.6\,{\scriptsize$\pm$0.4}} \\
\bottomrule
\end{tabular}
\par\vspace{6pt}
\begin{tabular}{@{}llrrrrr@{}}
\toprule
Cube & Configuration & $t=25$ & $t=50$ & $t=75$ & $t=100$ & $t=150$ \\
\midrule
\multirow{5}{*}{GC-IDM (ours)} & vanilla & 73.7\,{\scriptsize$\pm$0.2} & 61.9\,{\scriptsize$\pm$0.3} & 58.3\,{\scriptsize$\pm$0.3} & 70.4\,{\scriptsize$\pm$0.3} & 38.5\,{\scriptsize$\pm$0.7} \\
 & drafter, every-step & 79.1\,{\scriptsize$\pm$0.9} & 71.1\,{\scriptsize$\pm$1.1} & 63.3\,{\scriptsize$\pm$0.9} & 73.0\,{\scriptsize$\pm$0.4} & 50.0\,{\scriptsize$\pm$0.8} \\
 & blind chain & 85.8\,{\scriptsize$\pm$0.3} & 86.0\,{\scriptsize$\pm$0.6} & 66.4\,{\scriptsize$\pm$1.1} & 74.8\,{\scriptsize$\pm$0.6} & 53.7\,{\scriptsize$\pm$0.6} \\
 & accept rule & 83.4\,{\scriptsize$\pm$0.4} & 76.8\,{\scriptsize$\pm$1.4} & 63.9\,{\scriptsize$\pm$0.5} & 73.2\,{\scriptsize$\pm$0.5} & 50.0\,{\scriptsize$\pm$0.3} \\
 & \textbf{full (accept rule + arbiter)} & \textbf{77.5\,{\scriptsize$\pm$0.5}} & \textbf{68.8\,{\scriptsize$\pm$0.8}} & \textbf{63.9\,{\scriptsize$\pm$0.6}} & \textbf{75.0\,{\scriptsize$\pm$0.3}} & \textbf{48.7\,{\scriptsize$\pm$1.0}} \\
\bottomrule
\end{tabular}
\par\vspace{6pt}
\begin{tabular}{@{}llrrr@{}}
\toprule
Two-Room & Configuration & $t=25$ & $t=50$ & $t=75$ \\
\midrule
\multirow{5}{*}{GC-IDM (ours)} & vanilla & 100.0\,{\scriptsize$\pm$0.0} & 99.8\,{\scriptsize$\pm$0.2} & 100.0\,{\scriptsize$\pm$0.0} \\
 & drafter, every-step & 99.6\,{\scriptsize$\pm$0.4} & 99.8\,{\scriptsize$\pm$0.2} & 100.0\,{\scriptsize$\pm$0.0} \\
 & blind chain & 97.8\,{\scriptsize$\pm$0.7} & 97.5\,{\scriptsize$\pm$0.6} & 96.9\,{\scriptsize$\pm$0.7} \\
 & accept rule & 97.7\,{\scriptsize$\pm$0.5} & 97.3\,{\scriptsize$\pm$1.0} & 99.4\,{\scriptsize$\pm$0.6} \\
 & \textbf{full (accept rule + arbiter)} & \textbf{99.2\,{\scriptsize$\pm$0.3}} & \textbf{98.8\,{\scriptsize$\pm$0.4}} & \textbf{100.0\,{\scriptsize$\pm$0.0}} \\
\bottomrule
\end{tabular}
\end{table}

\section{LeFlow}
\label{app:leflow}
LeFlow \citep{huang2026leflowgenerativelatentflow} amortizes planning into a rectified-flow latent path; we serve the
authors' public code, trained on the frozen LeWM at their defaults, with each drafted waypoint handed to it as its
target. \Cref{tab:leflow} shows that the layer lowers success against the better of LeFlow's two horizons at every
distance but Cube $t{=}150$, a tie. At PushT $t{=}150$ only the blind chain helps, $68.9\%$ against $24.4\%$, while
every-step drafting and the accept rule stay below $12\%$. At the ten-step horizon between subgoals, vanilla LeFlow already loses $11.5$ to $56.8$ points at $t{=}25$
against its twenty-five-step horizon, so this block is reported here rather than in \Cref{tab:main}.
\begin{table}[h]
  \caption{\textbf{All configurations over LeFlow.} Success rate (\%) by goal distance $t$, mean over eight
  evaluation seeds with its standard error. Vanilla LeFlow is shown at both of its horizons.}
  \label{tab:leflow}
  \centering\footnotesize\setlength{\tabcolsep}{4pt}
\begin{tabular}{@{}llrrrrr@{}}
\toprule
PushT & Configuration & $t=25$ & $t=50$ & $t=75$ & $t=100$ & $t=150$ \\
\midrule
\multirow{6}{*}{LeFlow} & vanilla (twenty-five-step horizon) & 99.6\,{\scriptsize$\pm$0.1} & 83.3\,{\scriptsize$\pm$0.5} & 49.8\,{\scriptsize$\pm$0.6} & 31.4\,{\scriptsize$\pm$0.6} & 5.6\,{\scriptsize$\pm$0.4} \\
 & vanilla (ten-step horizon) & 88.1\,{\scriptsize$\pm$0.3} & 88.3\,{\scriptsize$\pm$0.7} & 66.8\,{\scriptsize$\pm$0.8} & 47.7\,{\scriptsize$\pm$0.5} & 24.4\,{\scriptsize$\pm$0.9} \\
 & drafter, every-step & 61.9\,{\scriptsize$\pm$0.6} & 26.6\,{\scriptsize$\pm$0.4} & 20.5\,{\scriptsize$\pm$0.7} & 14.9\,{\scriptsize$\pm$0.5} & 8.9\,{\scriptsize$\pm$0.4} \\
 & blind chain & 78.0\,{\scriptsize$\pm$0.7} & 65.8\,{\scriptsize$\pm$0.8} & 68.0\,{\scriptsize$\pm$1.2} & 66.0\,{\scriptsize$\pm$0.8} & 68.9\,{\scriptsize$\pm$0.3} \\
 & accept rule & 61.8\,{\scriptsize$\pm$0.5} & 26.3\,{\scriptsize$\pm$0.7} & 19.9\,{\scriptsize$\pm$0.5} & 14.8\,{\scriptsize$\pm$0.8} & 11.2\,{\scriptsize$\pm$0.3} \\
 & \textbf{full (accept rule + arbiter)} & \textbf{74.0\,{\scriptsize$\pm$0.3}} & \textbf{26.9\,{\scriptsize$\pm$0.5}} & \textbf{20.7\,{\scriptsize$\pm$0.6}} & \textbf{15.0\,{\scriptsize$\pm$0.6}} & \textbf{10.7\,{\scriptsize$\pm$0.8}} \\
\bottomrule
\end{tabular}
\par\vspace{6pt}
\begin{tabular}{@{}llrrrr@{}}
\toprule
Reacher & Configuration & $t=25$ & $t=50$ & $t=100$ & $t=150$ \\
\midrule
\multirow{6}{*}{LeFlow} & vanilla (twenty-five-step horizon) & 88.3\,{\scriptsize$\pm$1.0} & 98.6\,{\scriptsize$\pm$0.2} & 91.1\,{\scriptsize$\pm$0.4} & 80.6\,{\scriptsize$\pm$0.5} \\
 & vanilla (ten-step horizon) & 31.5\,{\scriptsize$\pm$1.5} & 46.5\,{\scriptsize$\pm$1.6} & 68.3\,{\scriptsize$\pm$1.5} & 68.4\,{\scriptsize$\pm$0.9} \\
 & drafter, every-step & 19.4\,{\scriptsize$\pm$0.9} & 31.2\,{\scriptsize$\pm$1.0} & 50.1\,{\scriptsize$\pm$1.0} & 60.6\,{\scriptsize$\pm$1.2} \\
 & blind chain & 20.9\,{\scriptsize$\pm$1.4} & 27.1\,{\scriptsize$\pm$1.6} & 41.0\,{\scriptsize$\pm$0.9} & 55.0\,{\scriptsize$\pm$1.0} \\
 & accept rule & 22.3\,{\scriptsize$\pm$1.3} & 33.0\,{\scriptsize$\pm$1.3} & 49.1\,{\scriptsize$\pm$1.9} & 57.7\,{\scriptsize$\pm$1.4} \\
 & \textbf{full (accept rule + arbiter)} & \textbf{30.6\,{\scriptsize$\pm$0.6}} & \textbf{40.4\,{\scriptsize$\pm$1.1}} & \textbf{56.6\,{\scriptsize$\pm$1.1}} & \textbf{63.7\,{\scriptsize$\pm$0.6}} \\
\bottomrule
\end{tabular}
\par\vspace{6pt}
\begin{tabular}{@{}llrrrrr@{}}
\toprule
Cube & Configuration & $t=25$ & $t=50$ & $t=75$ & $t=100$ & $t=150$ \\
\midrule
\multirow{6}{*}{LeFlow} & vanilla (twenty-five-step horizon) & 100.0\,{\scriptsize$\pm$0.0} & 68.8\,{\scriptsize$\pm$0.4} & 56.6\,{\scriptsize$\pm$0.1} & 73.4\,{\scriptsize$\pm$0.3} & 36.5\,{\scriptsize$\pm$0.2} \\
 & vanilla (ten-step horizon) & 66.7\,{\scriptsize$\pm$0.6} & 58.4\,{\scriptsize$\pm$0.5} & 38.0\,{\scriptsize$\pm$0.7} & 20.3\,{\scriptsize$\pm$0.5} & 38.5\,{\scriptsize$\pm$0.5} \\
 & drafter, every-step & 26.6\,{\scriptsize$\pm$0.9} & 23.1\,{\scriptsize$\pm$0.8} & 29.7\,{\scriptsize$\pm$1.1} & 15.1\,{\scriptsize$\pm$0.6} & 26.7\,{\scriptsize$\pm$0.8} \\
 & blind chain & 45.9\,{\scriptsize$\pm$1.1} & 51.4\,{\scriptsize$\pm$1.3} & 58.7\,{\scriptsize$\pm$0.6} & 64.8\,{\scriptsize$\pm$1.0} & 60.4\,{\scriptsize$\pm$1.1} \\
 & accept rule & 33.2\,{\scriptsize$\pm$0.8} & 31.1\,{\scriptsize$\pm$1.1} & 36.0\,{\scriptsize$\pm$0.6} & 27.2\,{\scriptsize$\pm$0.5} & 39.1\,{\scriptsize$\pm$1.0} \\
 & \textbf{full (accept rule + arbiter)} & \textbf{64.9\,{\scriptsize$\pm$0.8}} & \textbf{54.7\,{\scriptsize$\pm$0.7}} & \textbf{41.0\,{\scriptsize$\pm$0.8}} & \textbf{25.3\,{\scriptsize$\pm$0.4}} & \textbf{39.5\,{\scriptsize$\pm$0.9}} \\
\bottomrule
\end{tabular}
\par\vspace{6pt}
\begin{tabular}{@{}llrrr@{}}
\toprule
Two-Room & Configuration & $t=25$ & $t=50$ & $t=75$ \\
\midrule
\multirow{6}{*}{LeFlow} & vanilla (twenty-five-step horizon) & 98.8\,{\scriptsize$\pm$0.4} & 93.8\,{\scriptsize$\pm$1.3} & 88.7\,{\scriptsize$\pm$1.3} \\
 & vanilla (ten-step horizon) & 85.9\,{\scriptsize$\pm$1.2} & 94.1\,{\scriptsize$\pm$1.1} & 96.3\,{\scriptsize$\pm$0.7} \\
 & drafter, every-step & 71.5\,{\scriptsize$\pm$1.9} & 81.4\,{\scriptsize$\pm$1.5} & 93.5\,{\scriptsize$\pm$1.0} \\
 & blind chain & 65.2\,{\scriptsize$\pm$2.0} & 69.3\,{\scriptsize$\pm$1.8} & 79.3\,{\scriptsize$\pm$1.8} \\
 & accept rule & 69.0\,{\scriptsize$\pm$2.2} & 81.6\,{\scriptsize$\pm$2.3} & 90.6\,{\scriptsize$\pm$0.7} \\
 & \textbf{full (accept rule + arbiter)} & \textbf{76.8\,{\scriptsize$\pm$1.5}} & \textbf{85.9\,{\scriptsize$\pm$2.0}} & \textbf{94.1\,{\scriptsize$\pm$1.3}} \\
\bottomrule
\end{tabular}
\end{table}

\section{Hi-LeWM at its own protocol}
\label{app:hilewm}
We ran the released code and checkpoints of Hi-LeWM \citep{caselli2026mind} at their own protocol ($50$ episodes per
cell, step budget $2d$, seeds 42 to 44) on PushT and Cube. On PushT their flat LeWM baseline reaches $89.3\%$, $44.7\%$
and $17.3\%$ at $d=25$, $50$ and $75$ (their paper reports $94.0\%$, $52.7\%$ and $18.0\%$), and no hierarchical
configuration exceeds it at $d=25$ or $50$; at $d=75$ the best reads $20.0\%$, one pooled standard error above flat. On
Cube one hierarchical configuration leads flat by $3$ to $5$ points at every distance. Our flat CEM row at PushT
$t{=}75$ ($19.9\%$) matches their flat baseline, which places the full layer's $94.9\%$ there on a comparable protocol.

\section{Further related work}
\label{app:related}
DDIM \citep{ddim} and
consistency samplers \citep{consistency} cheapen single drafter calls, which compounds with
the accept rule's call savings; TRM \citep{trm} and SCALE \citep{hu2026scale} repair latent
metrics at training time, whereas we leave the metric frozen and calibrate a test on it.
DSpark \citep{dspark} schedules commitment
with a learned confidence head, whereas our accept rule has no learned parameters; action-chunking critics meet the same trust question one level down, over \emph{actions}
\citep{bid,rtc,dcdp}.
ARC-Bench \citep{zhang2026arcbench} shows that
frequent closed-loop replanning masks ranking failures of frozen JEPA planners; the layer
leaves the executor's replanning schedule untouched and economizes drafter calls only.
Among further concurrent work on the same family of benchmarks, INTACT
\citep{sun2026intact} amortizes goal-reaching into a search-free executor, IMWM
\citep{gao2026imwm} gates an action prior by an estimate of its reliability, which asks a
cousin of the arbiter's question, EV-WM \citep{wang2026evwm} and ProWorld
\citep{liu2026proworld} pair a world model with an imagination-based check of the plan, and
VLWM \citep{vlwm} evaluates Two-Room under a third protocol that we do not import, a
sensitivity that \citet{singh2026protocol} documents independently; LEAP \citep{pham2026leap}
and Traj-LeWM \citep{huang2026trajlewm} are a further executor and a further cost over the
same checkpoints.
\end{document}